\pdfoutput=1
\PassOptionsToPackage{numbers,sort,compress}{natbib}
\documentclass[11pt, copyright, gdm]{google}

\usepackage{array}
\usepackage{xspace}
\usepackage{xurl}
\usepackage{multirow}
\usepackage{float}
\usepackage{tikz}
\usetikzlibrary{decorations.markings,decorations.pathreplacing,arrows.meta,positioning}
\usepackage{listings}
\usepackage{nameref}
\usepackage{xstring}
\usepackage[numbers,sort,compress]{natbib}

\hypersetup{
  colorlinks=true,
  linkcolor=blue!60!black,
  citecolor=green!45!black,
  urlcolor=blue!60!black,
  linktoc=all,
}

\setlist{itemsep=1pt,topsep=2pt,parsep=0pt}
\allowdisplaybreaks
\theoremstyle{plain}
\newtheorem{lemma}{Supplementary Lemma}
\newtheorem{theorem}{Theorem}

\makeatletter
\newcommand{\mpara}[2]{\paragraph{#1.}\def\@currentlabelname{#1}\label{#2}}
\renewcommand*\l@subsection{\@dottedtocline{2}{1.5em}{3.6em}}
\makeatother

\newcommand{\XrefSupFig}{fig:signal-detail,}
\newcommand{\XrefSupTab}{tab:what-we-prove,tab:wordram-params,tab:benchmark-params,tab:benchmark-regimes,tab:sess-terms,tab:composed-transitions,tab:events,tab:queries,}
\AtBeginDocument{%
  \let\origautoref\autoref
  \DeclareRobustCommand*{\autoref}[1]{%
    \IfBeginWith{#1}{sec:}{%
      \IfStrEqCase{#1}{%
        {sec:signal}{Section~\ref{#1}}%
        {sec:intro}{Section~\ref{#1}}%
        {sec:results}{Section~\ref{#1}}%
        {sec:conclusion}{Section~\ref{#1}}%
        {sec:methods}{Methods}}%
        [Methods section ``\nameref{#1}'']}{%
    \IfBeginWith{#1}{app:}{Supplementary Section~\ref{#1}}{%
    \IfBeginWith{#1}{lem:}{Supplementary Lemma~\ref{#1}}{%
    \IfSubStr{\XrefSupFig}{#1,}{Supplementary Fig.~\ref{#1}}{%
    \IfSubStr{\XrefSupTab}{#1,}{Supplementary Table~\ref{#1}}{%
    \IfBeginWith{#1}{fig:}{Fig.~\ref{#1}}{%
    \IfBeginWith{#1}{tab:}{Table~\ref{#1}}{%
      \origautoref{#1}}}}}}}}}}

\newcommand{\libsignal}{\texttt{libsignal}\xspace}
\newcommand{\signalcli}{\ensuremath{\mathit{Asm}}\xspace}

\newcommand{\Adv}{\mathsf{Adv}}
\newcommand{\advC}{\Adv^{\mathrm{comp}}}
\newcommand{\advB}{\Adv^{\mathrm{bin}}}
\newcommand{\KI}{\mathsf{KI}}
\newcommand{\eps}{\varepsilon}
\newcommand{\Nid}{N_{\mathrm{id}}}
\newcommand{\Ndh}{N_{\mathrm{dh}}}
\newcommand{\Nspk}{N_{\mathrm{spk}}}
\newcommand{\Nsend}{N_{\mathrm{send}}}
\newcommand{\Nopk}{N_{\mathrm{opk}}}
\newcommand{\Nsendopk}{N_{\mathrm{send,opk}}}
\newcommand{\qst}{q_{\mathrm{start}}}
\newcommand{\qon}{q_{\mathrm{on}}}
\newcommand{\Nacc}{N_{\mathrm{acc}}}
\newcommand{\AV}{\textrm{AlphaProof Code}\xspace}

\newcommand{\locProofs}{4.0~million\xspace}
\newcommand{\locTrusted}{15{,}000\xspace}
\newcommand{\locSemantics}{15{,}000\xspace}

\uselogo{}
\title{Formally Verifying Signal's Security at the Machine-Code Level}
\author[1]{Swarat Chaudhuri}
\author[1]{Andrew Ferraiuolo}
\author[1]{Anton Kovsharov}
\author[1]{Tej Chajed}
\author[2]{Sam Schlesinger}
\author[2]{Karn Seth}
\author[2]{Jonathan Katz}
\author[1]{Charles Sutton}
\author[1]{Pushmeet Kohli}
\affil[1]{Google DeepMind}
\affil[2]{Google}
\correspondingauthor{swarat@google.com, pushmeet@google.com}

\begin{abstract}
Formal verification is an approach to software correctness in which one mathematically proves that a program satisfies a logical specification. While the method provides rigorous guarantees, it has historically been difficult to scale to real-world software. Here we show that advances in AI-based mathematical reasoning can help overcome this barrier. We introduce \AV, a framework in which humans and AI agents collaborate on writing mathematical specifications in the Lean proof assistant, and autonomous agents write machine-checked proofs.
We used \AV to verify key security properties of the compiled machine code of \libsignal, the reference implementation of the Signal messaging protocol. The proofs comprise about \locProofs lines of Lean and rest on about \locTrusted lines of human-vetted, Signal-specific specifications, alongside a reusable \locSemantics-line formalization of Arm machine-code semantics. These are the first security proofs for the unmodified compiled code of a widely deployed cryptographic implementation, and show that contemporary AI agents can verify real-world software down to machine code.
\end{abstract}

\begin{document}
\addtocontents{toc}{\protect\setcounter{tocdepth}{-1}}

\maketitle

\section{Introduction}
\label{sec:intro}

Ensuring that the software that powers our world is correct and secure is among the longest-standing challenges in computing~\cite{turing1949checking}. Today, assurance primarily comes from testing, bug finding, and code review. AI can make these methods more effective~\cite{projectzero2024bigsleep,anthropic2026mythos,openai2025aardvark}, but even then they can only reveal bugs, not establish absence of all bugs~\cite{dijkstra1972humble}. An alternative is \emph{formal verification}~\cite{floyd1967assigning,hoare1969axiomatic,hoare2003verifying}, in which one mathematically specifies a software system's correctness and security requirements and then proves that the system satisfies them. Such a proof rules out every bug or attack that would violate the specification.

For all its potential benefits, formal verification is notoriously difficult. 
The proof of the seL4 microkernel---perhaps the biggest success story in the field---took eleven person-years~\cite{klein2009sel4}; the \mbox{CompCert} verified C compiler~\cite{leroy2009compcert} took six. 
Moreover, in those examples, the source code of the system was written specifically with verification in mind. Verification of pre-existing industrial-strength code, such as a library as compiled by an optimizing compiler, is even harder, as the verifier cannot modify the code to streamline or simplify the proof.

Here we show that contemporary AI agents can formally verify the security of pre-existing production software down to its machine code. We present \AV (Fig.~\ref{fig:workflow}), a framework in which a human user and AI agents collaboratively write Lean~\cite{moura2021lean4} specifications and then, once the user has vetted those specifications, a team of autonomous agents proves that the machine code satisfies them. We used the framework to verify key correctness and security properties of a compiler-generated machine-code implementation of \libsignal, the reference implementation of the Signal cryptographic protocol~\cite{libsignal,marlinspike2013ratcheting}. Our results are a major milestone towards a grand challenge launched in April 2026~\cite{signalshot}.

Our target, Signal, is the de facto global standard for end-to-end encrypted messaging. In addition to the standalone Signal application, variants of the protocol are deployed in WhatsApp, Meta's Messenger app and Google Messages. The protocol includes an \emph{initial  handshake}~\cite{pqxdh-spec} between two communicating parties to establish a shared key, and a \emph{ratchet} protocol~\cite{dodis2025triple} for updating that key that limits the damage in case keys are compromised. Both pieces have recently been expanded to protect against future adversaries with access to a quantum computer. Our proofs establish security requirements including forward secrecy, post-compromise security, and message confidentiality and authenticity against classical attackers, and guarantee that recorded conversations remain secret even against future quantum attackers (Table~\ref{tab:properties}).

There is a long line of work on formal verification of cryptographic protocols~\cite{dolev1983security,blanchet2008cryptoverif,barthe2011easycrypt,schmidt2012dh,arquint2023sound}, including Signal~\cite{cohngordon2020signal,bhargavan2024pqxdh,fg24,cheval2026doubleratchet}. However, these efforts target abstract protocol models or (re)implementations modified to simplify verification, rather than compiled machine code. 
By contrast, we give the first proofs of protocol-level security properties for a widely deployed, unmodified implementation of a cryptographic protocol. More generally, our work shows that AI can verify machine code against rich specifications encompassing computational security definitions. 

Our machine-checked proofs amount to about \locProofs lines of Lean. The statements and definitions a human reviewer must read and trust consist of about \locTrusted lines of Signal-specific code, plus about \locSemantics lines of infrastructure definitions such as the formal semantics of machine code. The project took about 20 person-weeks of human effort, spent on directing agents and on writing and reviewing specifications; no author wrote proof code.

To check that our specifications catch real mistakes, we reintroduced four previously fixed \libsignal vulnerabilities~\cite{cheval2026doubleratchet,blanchet2026cv2fstar} and also evaluated 17 synthetic and 46 independently written realistic bugs injected into \libsignal. We proved in Lean that the resulting in-scope buggy executables violate our specifications. 
Our Lean development, with all specifications and proofs, is available at \url{https://github.com/google-deepmind/code-verification}.

Two broad lessons emerge from our work. First, formally verifying unmodified machine code at scale---out of reach even a few months ago---is now practical. Agents can also help discover new, reusable proof techniques that simplify subsequent verification efforts. Second, the main bottleneck in formal verification has shifted from proofs to specifications, requiring new ways to ensure that a specification captures human intent. 

\section{AlphaProof Code}
\label{sec:method}

Specifications and proofs in \AV are written in Lean~\cite{moura2021lean4}, a programming language and proof assistant in which definitions, theorem statements and proofs are all written as code, and a small trusted program called the \emph{kernel} checks 
every proof step by step. 

Because Lean proofs are machine-checked, the reliability of \AV's results does not depend on the proving agents but on the correctness of the specification. AI can reduce the cost of writing and checking specifications, but deciding what a specification should say requires human judgment. In \AV, therefore, human authors decide what to prove, resolve ambiguities, weigh security trade-offs, and approve specifications, while AI agents refine specifications under human direction. Agents then attempt to prove that the machine code satisfies the approved specifications.

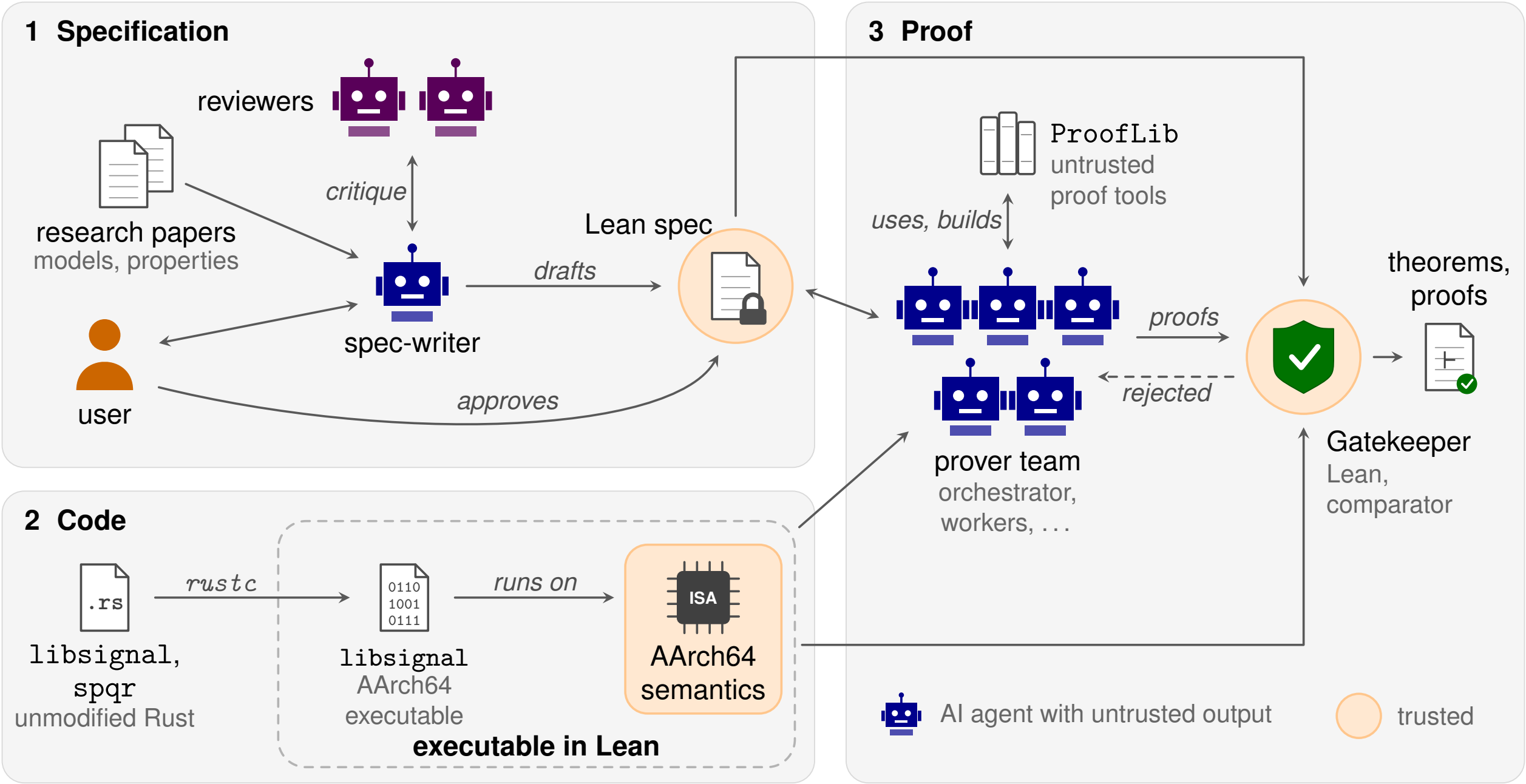
\begin{figure}[!t]
\centering
\colorlet{agentc}{blue!55!black}
\colorlet{reviewc}{violet!70!black}
\colorlet{userc}{orange!80!black}
\colorlet{trustc}{orange!18}
\colorlet{panelc}{black!4}
{\renewcommand{\sfdefault}{phv}\sffamily%
\resizebox{\linewidth}{!}{%
\begin{tikzpicture}[>=stealth, line cap=round, line join=round,
  every node/.style={font=\small},
  ilab/.style={font=\small, align=center, inner sep=1pt},
  isub/.style={font=\footnotesize\color{black!60}, align=center, inner sep=1pt},
  flow/.style={->, thick, black!65, shorten <=4pt, shorten >=4pt},
  elbl/.style={font=\footnotesize\itshape, black!70, inner sep=2pt},
  panel/.style={fill=panelc, draw=black!15, rounded corners=8pt},
  ptitle/.style={font=\small\bfseries, anchor=north west},
  icuser/.pic={
    \fill[userc] (0,0.28) circle (0.2);
    \fill[userc] (-0.36,-0.42) .. controls (-0.36,0.06) and (0.36,0.06) .. (0.36,-0.42) -- cycle;},
  icrobot/.pic={
    \draw[thick, #1] (0,0.3) -- (0,0.45); \fill[#1] (0,0.48) circle (0.06);
    \fill[#1] (-0.36,-0.25) rectangle (0.36,0.3);
    \fill[white] (-0.15,0.06) circle (0.07) (0.15,0.06) circle (0.07);
    \fill[white] (-0.14,-0.16) rectangle (0.14,-0.11);
    \fill[#1] (-0.46,-0.12) rectangle (-0.38,0.12) (0.38,-0.12) rectangle (0.46,0.12);
    \fill[#1!70] (-0.26,-0.32) rectangle (0.26,-0.45);},
  icdoc/.pic={
    \filldraw[fill=white, draw=black!70, thick]
      (-0.3,-0.42) -- (-0.3,0.42) -- (0.14,0.42) -- (0.3,0.26) -- (0.3,-0.42) -- cycle;
    \draw[black!70, thick] (0.14,0.42) -- (0.14,0.26) -- (0.3,0.26);
    \foreach \y in {0.12,-0.02,-0.16,-0.3} \draw[black!40] (-0.18,\y) -- (0.18,\y);},
  icpapers/.pic={
    \begin{scope}[shift={(0.16,0.12)}] \pic{icdoc}; \end{scope}
    \begin{scope}[shift={(-0.16,-0.08)}] \pic{icdoc}; \end{scope}},
  iccode/.pic={
    \pic{icdoc};
    \fill[white] (-0.22,-0.36) rectangle (0.22,0.18);
    \node[font=\scriptsize\ttfamily\bfseries, black!75] at (0,-0.08) {.rs};},
  icbinary/.pic={
    \pic{icdoc};
    \fill[white] (-0.24,-0.38) rectangle (0.24,0.2);
    \node[font=\fontsize{5}{6}\selectfont\ttfamily, black!75, align=center, inner sep=0, text width=0.5cm]
      at (0,-0.08) {0110\\1001\\0111};},
  icchip/.pic={
    \foreach \t in {-0.24,-0.08,0.08,0.24} {
      \draw[thick, black!70] (\t,0.32) -- (\t,0.45) (\t,-0.32) -- (\t,-0.45)
                             (0.32,\t) -- (0.45,\t) (-0.32,\t) -- (-0.45,\t);}
    \filldraw[fill=black!75, draw=black!75, rounded corners=2pt] (-0.33,-0.33) rectangle (0.33,0.33);
    \node[font=\tiny\sffamily\bfseries, white] at (0,0) {ISA};},
  iclock/.pic={
    \draw[line width=1.6pt, black!70] (-0.11,0) -- (-0.11,0.1) arc (180:0:0.11) -- (0.11,0);
    \fill[black!70, rounded corners=1pt] (-0.17,-0.17) rectangle (0.17,0.03);},
  icshield/.pic={
    \filldraw[fill=green!45!black, draw=green!35!black]
      (0,0.46) .. controls (0.2,0.36) .. (0.38,0.36) -- (0.38,0)
      .. controls (0.38,-0.25) .. (0,-0.46) .. controls (-0.38,-0.25) .. (-0.38,0)
      -- (-0.38,0.36) .. controls (-0.2,0.36) .. cycle;
    \draw[white, line width=2pt] (-0.15,0) -- (-0.03,-0.13) -- (0.18,0.13);},
  icthm/.pic={
    \pic{icdoc};
    \node[font=\large, black!75] at (0,-0.04) {$\vdash$};
    \fill[green!45!black] (0.22,-0.34) circle (0.13);
    \draw[white, thick] (0.16,-0.34) -- (0.21,-0.39) -- (0.29,-0.29);},
  iclib/.pic={
    \filldraw[fill=white, draw=black!70, thick, rounded corners=0.8pt] (-0.34,-0.38) rectangle (-0.13,0.34);
    \draw[black!45] (-0.30,0.18) -- (-0.17,0.18) (-0.30,-0.22) -- (-0.17,-0.22);
    \filldraw[fill=white, draw=black!70, thick, rounded corners=0.8pt] (-0.11,-0.38) rectangle (0.11,0.40);
    \draw[black!45] (-0.07,0.22) -- (0.07,0.22) (-0.07,-0.22) -- (0.07,-0.22);
    \filldraw[fill=white, draw=black!70, thick, rounded corners=0.8pt] (0.13,-0.38) rectangle (0.34,0.28);
    \draw[black!45] (0.17,0.12) -- (0.30,0.12) (0.17,-0.22) -- (0.30,-0.22);},
  halo/.style={fill=trustc, draw=orange!45, thick},
]
  \fill[panel] (-0.9,0.9) rectangle (9.4,6.8);
  \node[ptitle] at (-0.75,6.7) {1\,\, Specification};
  \fill[panel] (-0.9,-3.1) rectangle (9.4,0.6);
  \node[ptitle] at (-0.75,0.5) {2\,\, Code};
  \fill[panel] (9.8,-3.1) rectangle (18.4,6.8);
  \node[ptitle] at (9.95,6.7) {3\,\, Proof};

  \pic at (0.8,4.7) {icpapers};
  \node[ilab] at (0.8,3.85) {research papers};
  \node[isub] at (0.8,3.5) {models, properties};
  \pic at (0.4,2.3) {icuser};
  \node[ilab] at (0.4,1.55) {user};

  \pic at (4.3,3.2) {icrobot=agentc};
  \node[ilab] at (4.3,2.45) {spec-writer};

  \pic at (3.75,5.55) {icrobot=reviewc};
  \pic at (4.85,5.55) {icrobot=reviewc};
  \node[ilab, anchor=east] at (3.1,5.55) {reviewers};

  \fill[halo] (8.4,3.2) circle (0.72);
  \pic at (8.4,3.2) {icdoc};
  \pic at (8.62,2.88) {iclock};
  \node[ilab, anchor=south east, align=right] at (8.15,3.75) {Lean spec};

  \draw[flow] (1.3,4.55) -- (3.75,3.5);
  \draw[flow, <->] (0.95,2.45) -- (3.75,3.0);
  \draw[flow, <->] (4.3,3.75) -- (4.3,5.0) node[elbl, midway, left] {critique};
  \draw[flow] (4.85,3.2) -- (7.6,3.2) node[elbl, midway, above] {drafts};
  \draw[flow] (0.95,1.95) .. controls (4.0,1.2) and (7.6,1.3) .. (8.25,2.45)
    node[elbl, pos=0.5, above] {approves};

  \pic at (0.4,-0.75) {iccode};
  \node[ilab] at (0.4,-1.72) {\texttt{libsignal},\\ \texttt{spqr}};
  \node[isub] at (0.4,-2.27) {unmodified Rust};
  \draw[black!30, dashed, thick, rounded corners=10pt] (2.6,0.22) rectangle (9.15,-2.9);
  \node[ilab, font=\small\bfseries] at (5.875,-2.63) {executable in Lean};
  \pic at (4.2,-0.75) {icbinary};
  \node[ilab, font=\footnotesize] at (4.2,-1.55) {\libsignal{}};
  \node[isub] at (4.2,-2.05) {AArch64\\ executable};
  \fill[halo, rounded corners=8pt] (7.0,-0.08) rectangle (8.98,-2.22);
  \pic at (7.99,-0.75) {icchip};
  \node[ilab] at (7.99,-1.70) {AArch64\\ semantics};

  \draw[flow] (0.9,-0.75) -- (3.65,-0.75) node[elbl, pos=0.35, above] {\texttt{rustc}};
  \draw[flow] (4.7,-0.75) -- (7.0,-0.75) node[elbl, midway, above] {runs on};

  \pic at (11.85,5.0) {iclib};
  \node[ilab, anchor=south west] at (12.35,4.98) {\texttt{ProofLib}};
  \node[isub, anchor=north west, align=left] at (12.35,4.90) {untrusted\\proof tools};

  \pic at (10.9,2.9) {icrobot=agentc};
  \pic at (11.85,2.9) {icrobot=agentc};
  \pic at (12.8,2.9) {icrobot=agentc};
  \pic at (11.375,1.75) {icrobot=agentc};
  \pic at (12.325,1.75) {icrobot=agentc};
  \node[ilab] at (11.85,0.95) {prover team};
  \node[isub, anchor=north] at (11.85,0.75) {orchestrator,\\ workers, \dots};

  \fill[halo] (15.6,2.3) circle (0.72);
  \pic at (15.6,2.3) {icshield};
  \node[ilab, anchor=west] at (15.85,1.2) {Gatekeeper};
  \node[isub, anchor=north west, align=left] at (15.85,0.98) {Lean,\\ comparator};

  \pic at (17.45,2.3) {icthm};
  \node[ilab, anchor=south] at (17.45,2.85) {theorems,\\ proofs};

  \draw[flow, <->] (9.15,3.2) -- (10.35,2.75);
  \draw[flow] (9.1,0.05) -- (10.7,1.45);
  \draw[flow, <->] (11.85,3.52) -- (11.85,4.52) node[elbl, midway, left] {uses, builds};
  \draw[flow] (13.35,2.55) -- (14.8,2.55) node[elbl, midway, above] {proofs};
  \draw[flow, dashed] (14.85,2.05) -- (12.85,2.05) node[elbl, midway, below] {rejected};
  \draw[flow] (16.35,2.3) -- (17.0,2.3);
  \draw[flow] (8.4,3.95) -- (8.4,6.1) --
    (15.6,6.1) -- (15.6,3.05);
  \draw[flow] (9.1,-1.35) -- (15.6,-1.35) -- (15.6,1.55);

  \pic[scale=0.55] at (10.5,-2.25) {icrobot=agentc};
  \node[isub, anchor=west] at (10.95,-2.25) {AI agent with untrusted output};
  \fill[halo] (16.3,-2.25) circle (0.28);
  \node[isub, anchor=west] at (16.75,-2.25) {trusted};
\end{tikzpicture}}}
\caption{\textbf{The \AV workflow.} (1) A specification-writer agent works
with the user to turn models and properties from the literature into a Lean
specification. Reviewer agents critique and test each draft, and the user
approves the result. (2) The unmodified Rust library is wrapped in a small
command-line harness and compiled with the standard compiler, and the resulting
executable is loaded into Lean together with a semantics of AArch64. (3) A team
of prover agents establishes that the executable satisfies the specification, assisted by \texttt{ProofLib}, an untrusted library of proof tools that agents also help build. 
If the specification is vacuous or otherwise incorrect, the provers can propose amendments, which are approved based on the user-set policy or explicit user judgment. A gatekeeper agent accepts a proof only if
Lean's kernel checks it and the \texttt{comparator} tool confirms that it
proves exactly a held-out copy of the specification. 
Items highlighted in orange
are the ones a reader must trust. 
In addition, the proofs trust Lean's kernel, and translating the theorems into real-world security guarantees relies on the assumed security of the underlying cryptographic primitives.}
\label{fig:workflow}
\end{figure}

\AV works in three stages (Fig.~\ref{fig:workflow}): an AI agent writes a specification under the user's guidance; the code is compiled and given a formal semantics; and a team of AI agents proves the code satisfies the specification, with every proof checked by a gatekeeper agent. All agents are general-purpose coding agents whose behavior is defined by \emph{skills}, i.e., natural-language documents that describe an agent's task, the sources it should consult and the checks it must perform.

\paragraph{Specification writing.} A \emph{specification} in \AV consists of Lean theorem statements together with every definition they depend on, such as models of the environment in which the code runs and of the attacker. The specification is \emph{trusted}, meaning that a flaw in it could weaken the guarantee, which Lean does not prevent. By contrast, the multi-million-line proofs produced by agents are \emph{untrusted}, since Lean's kernel rejects any logical error in them.

A specification-writer agent drafts the specification under the user's guidance, building on the existing research literature when possible. Reviewer agents evaluate each draft for faithfulness to its sources and for strength.
They also \emph{test} specifications: as in vacuity detection in model checking~\cite{beer1997vacuity}, they prove that each theorem's hypotheses are jointly satisfiable and met by concrete executions, and as in mutation testing~\cite{demillo1978hints}, they inject natural bugs into the code and prove that the theorem fails for the mutated executable. Once the user approves the final specification, its \texttt{git} commit becomes the baseline against which the gatekeeper checks proofs.

\paragraph{Program semantics.}
Any code-verification effort needs a mathematical model, or \emph{semantics},
of how code executes. Ours covers machine-code executables
for 64-bit Arm processors (AArch64) running under Linux. It takes an executable
as a list of bytes and relates its inputs (command-line arguments, standard
input, and files) to its possible outcomes (exit code, standard
output, and the updated files). For the theorems to apply to real executions, the
semantics must be \emph{sound}: every behavior of the real hardware and
operating system must correspond to a possible run. 
This soundness property cannot be proved without verifying the hardware and Linux, which is outside our scope. We therefore keep the trusted definitions small (around \locSemantics lines of Lean) and test our model's instruction execution in lockstep against an Arm emulator and a reference model derived from Arm's official specification~\cite{arm2026a64isa,armstrong2019sail}. 
To test program loading and Linux system calls, we also run complete executables on both our Lean model and a standard Linux emulator, confirming that their outputs and updated files match byte for byte.

\paragraph{Proof library.} 
The semantics describe the effect of each instruction, which is too fine-grained
for code with hundreds of thousands of instructions. To make proofs
tractable for agents, \AV pairs the semantics with \texttt{ProofLib}, a library of rule-based proof tools. At its core is a \emph{program logic} in the style of separation logic~\cite{reynolds2002separation}. Program logics assign 
contracts---statements of assumptions and guarantees---to functions in a codebase. The contracts in our separation logic
spell out the part of memory that a function is allowed to touch, are proved
once for each function, and are reused at every call. On top of this logic, \texttt{ProofLib}
automates the routine parts of machine-code proofs: stepping through
instruction sequences, translating compiled functions into a simpler form and
solving bit-level arithmetic and memory obligations. 

Like the proofs themselves, none of \texttt{ProofLib} needs to be trusted: Lean's kernel checks every reasoning rule, translation and solver output against the semantics. This allowed us to use agents extensively while building \texttt{ProofLib}. In particular, we compared competing library designs built by agents in parallel and tested alternative proof syntaxes on prover agents before settling on the version used in our final proofs.

\paragraph{Verifying software libraries.}
Libraries such as \libsignal are not executable on their own. To verify a library, we wrap it (unmodified) in a
small command-line harness written as an ordinary Rust program and state theorems about complete runs of the
resulting executable. Each run performs one operation, and all state that
persists between runs lives in files. This gives specifications a simple,
auditable interface. Theorems speak of command lines, files and exit codes
rather than source-language functions and in-memory objects. The environment,
including any attacker, acts only between runs, and every scenario a theorem
covers can be replayed from a shell.

\paragraph{Proof synthesis.}
Once a specification is approved, a team of AI agents decomposes and proves that the code satisfies it. The team operates without human intervention and has specialized roles for planning, sub-goal proving, build management, and integrating finished lemmas into shared libraries. Before committing effort to a sub-goal, agents first try to refute it so that time is not wasted trying to prove false statements.

Agents under pressure to prove a theorem can sometimes weaken it~\cite{zhong2025impossiblebench}, for instance by altering an underlying definition so the theorem holds trivially~\cite{zhong2025impossiblebench,paglieri2026swarm}. \AV therefore never relies on an agent's report that a goal is done. At the start of a campaign, a \emph{gatekeeper} copies the approved specification into a directory that no other agent can write to, and accepts a proof only if the \texttt{comparator} tool~\cite{comparator} confirms that the proved statement and every definition it depends on are identical to the held-out copy, that the proof uses only Lean's standard axioms, and that Lean's kernel accepts the proof as valid.

Because even a vetted specification can misstate benign details of how the real
code behaves, proving agents may propose small \emph{amendments} to the specification. These are first sent to an
independent \emph{critic} agent responsible for assuring quality of the specification. 
The critic is instructed to reject any proposal that is not strictly true of the code
or that would weaken the security guarantee. Humans then review the small, necessary amendments the critic has approved. The held-out specification can change only through these accepted amendments.

\section{Results}
\label{sec:results}

We used \AV to prove several key security properties of the compiled machine code of \libsignal (Table~\ref{tab:properties}; Supplementary Table~\ref{tab:what-we-prove}).
The proofs cover both the \emph{computational} model~\cite{goldwasser1984probabilistic} of cryptographic protocol security, which bounds the success probability of efficient attackers under assumptions about the hardness of the underlying cryptographic primitives, and the \emph{symbolic} model~\cite{dolev1983security}, which separates protocol logic from low-level mathematics by making standard, idealized assumptions about those primitives.

\subsection{The Signal Protocol}
\label{sec:signal}

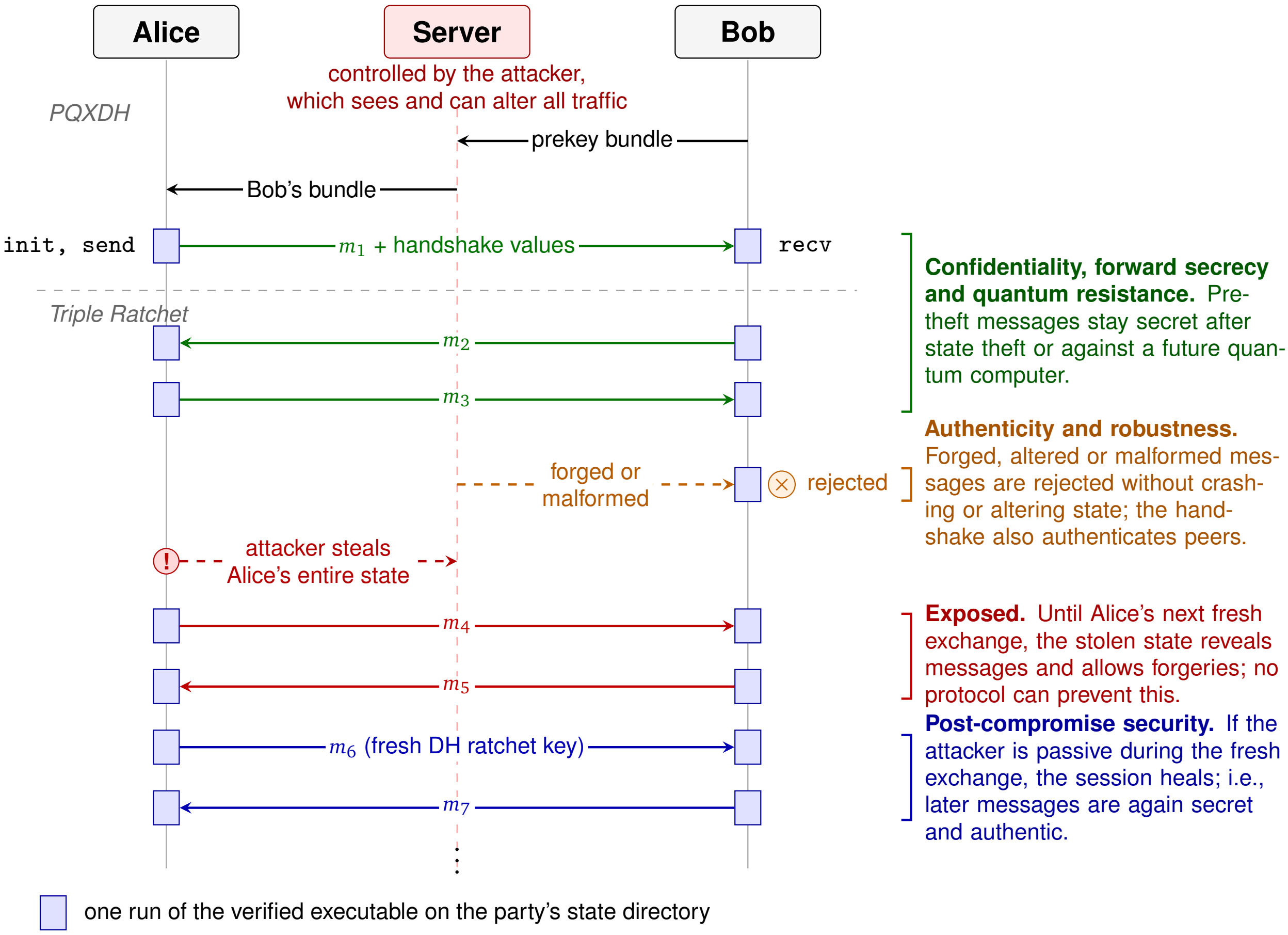
\begin{figure}[tbp]
\centering
{\renewcommand{\sfdefault}{phv}\sffamily%
\resizebox{\linewidth}{!}{%
\begin{tikzpicture}[>=stealth, x=1cm, y=1cm,
  party/.style={draw, rounded corners=2pt, fill=gray!8, minimum width=1.8cm,
    minimum height=0.65cm, font=\small\bfseries, align=center},
  run/.style={draw=blue!60!black, fill=blue!12, minimum width=0.32cm,
    minimum height=0.42cm, inner sep=0pt},
  lab/.style={font=\scriptsize, fill=white, inner sep=1.2pt, align=center},
  note/.style={font=\scriptsize, align=left, text width=4.45cm, inner sep=1pt},
  phase/.style={font=\scriptsize\itshape, text=black!60},
  fs/.style={->, thick, green!45!black},
  auth/.style={->, thick, dashed, orange!75!black},
  bad/.style={->, thick, red!75!black},
  pcs/.style={->, thick, blue!70!black}]
  \node[party] (A) at (0,0) {Alice};
  \node[party, fill=red!10, draw=red!60!black] (S) at (3.6,0) {Server};
  \node[party] (B) at (7.2,0) {Bob};
  \node[font=\scriptsize, text=red!60!black, align=center] at (3.6,-0.68)
    {controlled by the attacker,\\ which sees and can alter all traffic};
  \foreach \x in {0,7.2} \draw[black!35] (\x,-0.35) -- (\x,-10.35);
  \draw[red!40, dashed] (3.6,-0.95) -- (3.6,-10.35);
  \draw[->, thick] (7.2,-1.35) -- node[lab] {prekey bundle} (3.6,-1.35);
  \draw[->, thick] (3.6,-1.95) -- node[lab] {Bob's bundle} (0,-1.95);
  \node[run] (a1) at (0,-2.65) {}; \node[font=\scriptsize\ttfamily, anchor=east] at (-0.25,-2.65) {init, send};
  \node[run] (b1) at (7.2,-2.65) {}; \node[font=\scriptsize\ttfamily, anchor=west] at (7.45,-2.65) {recv};
  \draw[fs] (a1.east) -- node[lab] {$m_1$ + handshake values} (b1.west);
  \draw[black!40, dashed] (-1.6,-3.2) -- (8.55,-3.2);
  \node[phase, anchor=south west] at (-1.6,-1.25) {PQXDH};
  \node[phase, anchor=north west] at (-1.6,-3.25) {Triple Ratchet};
  \node[run] (b2) at (7.2,-3.85) {}; \node[run] (a2) at (0,-3.85) {};
  \draw[fs] (b2.west) -- node[lab] {$m_2$} (a2.east);
  \node[run] (a3) at (0,-4.55) {}; \node[run] (b3) at (7.2,-4.55) {};
  \draw[fs] (a3.east) -- node[lab] {$m_3$} (b3.west);
  \node[run] (brej) at (7.2,-5.6) {};
  \draw[auth] (3.6,-5.6) -- node[lab, text=orange!70!black] {forged or\\malformed} (brej.west);
  \node[draw=orange!75!black, fill=orange!12, circle, inner sep=0.8pt,
    font=\scriptsize\bfseries, text=orange!75!black] (X) at (7.62,-5.6) {$\times$};
  \node[font=\scriptsize, text=orange!70!black, anchor=west] at (7.80,-5.6) {rejected};
  \node[draw=red!70!black, fill=red!15, circle, inner sep=1pt,
    font=\scriptsize\bfseries, text=red!70!black] (T) at (0,-6.55) {!};
  \draw[->, red!70!black, dashed, thick] (T.east) -- node[lab, text=red!70!black]
    {attacker steals\\Alice's entire state} (3.6,-6.55);
  \node[run] (a4) at (0,-7.35) {}; \node[run] (b4) at (7.2,-7.35) {};
  \draw[bad] (a4.east) -- node[lab] {$m_4$} (b4.west);
  \node[run] (b5) at (7.2,-8.1) {}; \node[run] (a5) at (0,-8.1) {};
  \draw[bad] (b5.west) -- node[lab] {$m_5$} (a5.east);
  \node[run] (a6) at (0,-8.85) {}; \node[run] (b6) at (7.2,-8.85) {};
  \draw[pcs] (a6.east) -- node[lab] {$m_6$ (fresh DH ratchet key)} (b6.west);
  \node[run] (b7) at (7.2,-9.6) {}; \node[run] (a7) at (0,-9.6) {};
  \draw[pcs] (b7.west) -- node[lab] {$m_7$} (a7.east);
  \node[font=\small] at (3.6,-10.15) {$\vdots$};
  \draw[green!45!black, thick] (9.1,-2.5) -- ++(0.12,0) |- (9.1,-4.7);
  \node[note, anchor=west, text=green!35!black] at (9.35,-3.6)
    {\textbf{Confidentiality, forward secrecy and quantum resistance.}
     Pre-theft messages stay secret after state theft or against
     a future quantum computer.};
  \draw[orange!75!black, thick] (9.1,-5.4) -- ++(0.12,0) |- (9.1,-5.8);
  \node[note, anchor=west, text=orange!65!black] at (9.35,-5.6)
    {\textbf{Authenticity and robustness.} Forged, altered or malformed
     messages are rejected without crashing or altering state; the handshake
     also authenticates peers.};
  \draw[red!75!black, thick] (9.1,-7.2) -- ++(0.12,0) |- (9.1,-8.25);
  \node[note, anchor=west, text=red!65!black] at (9.35,-7.72)
    {\textbf{Exposed.} Until Alice's next fresh exchange, the stolen state
     reveals messages and allows forgeries; no protocol can prevent this.};
  \draw[blue!70!black, thick] (9.1,-8.7) -- ++(0.12,0) |- (9.1,-9.75);
  \node[note, anchor=west, text=blue!60!black] at (9.35,-9.22)
    {\textbf{Post-compromise security.} If the attacker is passive during
     the fresh exchange, the session heals; i.e., later messages are again secret
     and authentic.};
  \node[run] at (-1.4,-10.9) {};
  \node[font=\scriptsize, anchor=west] at (-1.15,-10.9)
    {one run of the verified executable on the party's
     state directory};
\end{tikzpicture}}}
\caption{\textbf{A Signal session and the core security properties we prove.}
Bob publishes a prekey bundle through the server; Alice fetches it, completes
the PQXDH handshake on her own and sends her first message together with the
handshake values. After that, the parties exchange Triple Ratchet messages, each
under a fresh key. The attacker controls the server and the network, may inject
forged or malformed messages, and in this example steals Alice's entire state at some point.
Our theorems are about the runs of the compiled \libsignal code (blue boxes) and
hold for every way in which the attacker can schedule, alter, or inject messages and steal state,
not just for the scenario depicted here (Table~\ref{tab:properties} lists the exact scope of
each property in the computational and symbolic models). Supplementary
Fig.~\ref{fig:signal-detail} gives the notation and the key schedule.}
\label{fig:signal}
\end{figure}

Signal allows two users, Alice and Bob, to start a conversation and exchange
messages even when one of them is offline. A server stores and relays encrypted messages
but is not trusted for confidentiality or authenticity. A session has two
phases (Fig.~\ref{fig:signal}). First, a \emph{handshake}
(PQXDH~\cite{pqxdh-spec}) establishes an initial shared secret by combining
classical Diffie--Hellman (DH) key exchanges with a post-quantum key exchange
(based on a key-encapsulation mechanism, or KEM). Second, a \emph{ratchet} (the Triple
Ratchet~\cite{dodis2025triple}) is used to derive a fresh key for every message. Each key
is computed from the previous key by a one-way function and then deleted, so
stealing a party's current state exposes no earlier messages (\emph{forward
secrecy}). Every reply also mixes in a fresh DH exchange, locking out an
adversary who stole the state once a fresh exchange completes without active
interference (\emph{post-compromise security}). A third layer (SPQR~\cite{spqr}) periodically performs 
fresh post-quantum key exchanges.

We wrap the unmodified one-to-one session code of \libsignal
in a small command-line harness and verify the resulting executable, which
contains about 246,000 AArch64 instructions. Each run generates keys, starts a
session, or encrypts or decrypts one message. All persistent state lives in a
party's directory, so reading that directory corresponds to a complete state compromise. No routine is assumed correct: the proofs cover every executed
instruction, including the cryptographic primitives, memory allocator,
formatting, input-output and Rust's runtime abort (``panic'') paths.

The implementation does much more than the protocol sketched above, and this
complexity opens up the possibility of subtle bugs. For example, \libsignal
manages a large, continually updated session state, stores keys for messages
that arrive out of order and splits SPQR's large post-quantum key-exchange
messages into chunks spread across ordinary messages. Because our theorems
are about the compiled executable, they cover all of this machinery.

Our security proofs in both the computational and symbolic models rest on a
shared set of machine-code theorems, proved once, showing that on every run with
inputs within stated size limits, the executable behaves exactly as a Lean model
of \libsignal prescribes: no run results in a fault, exhausts memory, or fails to terminate
(except possibly for a pseudorandom-number sampling loop accounted for in our bounds).

\begin{table}[tbp]
\centering\small
\renewcommand{\arraystretch}{1.15}
\begin{tabularx}{\linewidth}{@{}>{\bfseries\raggedright\arraybackslash}p{0.18\linewidth}>{\raggedright\arraybackslash}Xcc@{}}
\toprule
\textnormal{\textbf{Property}} & \textbf{What it means for Alice and Bob} & \textbf{Computational} & \textbf{Symbolic} \\
\midrule
Confidentiality
& Only Alice and Bob can read their messages. An attacker that controls the
  network and the Signal server learns nothing about those messages.
& \checkmark & \checkmark \\
\addlinespace
Authenticity
& If Bob accepts a message as coming from Alice, then Alice sent exactly
  that message to Bob (and vice versa). The attacker can neither forge nor modify messages.
& \checkmark & Handshake\textsuperscript{a} \\
\addlinespace
Forward secrecy
& If the attacker steals Alice's phone, including every key stored on it, they
  still cannot read messages Alice sent or received before then.
& \checkmark\textsuperscript{b} & \checkmark\textsuperscript{b} \\
\addlinespace
Post-compromise security
& After such a theft, the conversation heals: once Alice and Bob exchange new
  messages while the attacker stays passive, the attacker can no longer read
  later messages\textsuperscript{c}.
& \checkmark\textsuperscript{b} & \checkmark\textsuperscript{b} \\
\addlinespace
Peer authentication
& The attacker cannot impersonate Bob to Alice, even if it has stolen Alice's identity key (and vice versa). 
& --\textsuperscript{d} & \checkmark \\
\addlinespace
Harvest-now, decrypt-later resistance
& Messages sent now remain secret against an attacker who later
  obtains a quantum computer that breaks Diffie--Hellman.
& \checkmark\textsuperscript{e} & Handshake\textsuperscript{a} \\
\addlinespace
Post-quantum post-compromise security 
& After a theft, the conversation heals even against a quantum attacker.
& -- & -- \\
\addlinespace
Robustness
& No input, however malformed, makes \libsignal crash, hang or corrupt
  a party's stored state\textsuperscript{f}.
& \checkmark & \checkmark \\
\bottomrule
\end{tabularx}
\caption{\textbf{List of verified properties.} The last two
  columns show whether the property is proved for the \libsignal executable in
  the computational and symbolic models. Both models consider an attacker that
  controls the network and the server and may steal long-term keys, prekeys,
  or a party's entire state. \textsuperscript{a}Proved for the handshake
  (Table~\ref{tab:theorems}), not for each message.
  \textsuperscript{b}Subject to restrictions on when state may be stolen and
  on replayed handshakes. \textsuperscript{c}In the computational
  model, it also cannot forge them. \textsuperscript{d}Not stated as a
  separate theorem; authenticity covers messages in promoted sessions.
  \textsuperscript{e}Proved for the handshake and pre-compromise messages in a
  companion theorem that reveals all classical Diffie--Hellman secrets without
  idealizing key derivation as a random function, relying only on Kyber1024 and
  symmetric primitives. \textsuperscript{f}For inputs within stated size
  limits, outside a rare probabilistic event accounted for in our
  bounds; shown once for the executable and used by both proofs.}
\label{tab:properties}
\end{table}

\subsection{Computational Security}
\label{sec:comp-results}

Our main result is in the computational model, the standard setting of modern
cryptography. Messages are bit strings, and security is defined by a
\emph{game}~\cite{shoup2004sequences,bellare2006codebased} between an attacker $A$
and a \emph{challenger} holding the state of every honest party. The attacker interacts with the challenger through a fixed set of allowed actions (modeled using \emph{oracles}): the attacker can register parties,
run handshakes, promote them into conversations, have parties send messages of
its choice, deliver, drop, reorder or modify messages, and steal a party's
long-term keys or entire state at any time. Our game combines the PQXDH game of
Fiedler and G\"unther~\cite{fg24} with the secure-messaging game of Alwen,
Coretti and Dodis~\cite{alwen2019doubleratchet}. Starting from empty
party directories, every key generation, handshake, send, and receive in the
game corresponds to one run of the compiled executable on the party's directory.

The game captures the first four properties of Table~\ref{tab:properties} immediately. For confidentiality, the attacker submits two messages of equal length,
the challenger flips a secret coin and has the sender encrypt one of them, and
the attacker wins if it guesses which was encrypted.
Trivial wins (such as guessing the message encrypted under a key stolen by the attacker) are excluded, but because the attacker may steal state before or after seeing an encrypted message, the game simultaneously captures forward secrecy and post-compromise
security.
For
authenticity, the attacker also wins if a receiver accepts a forged or modified
message, with trivial wins again excluded.
Finally, the attacker wins if correctness of a run ever fails.
The attacker's
\emph{advantage} $\advB(A)$ is twice the difference between its winning probability and the trivial winning probability of~$1/2$; 
the system is secure if the advantage is sufficiently small.

We cannot hope to prove that no attacker can achieve large advantage, since an unbounded attacker
could break the underlying cryptography by brute force. Instead, we model attackers as
programs on a standard abstract computer (a word-RAM machine extended with oracle calls~\cite{bellare1997concrete,hagerup1998wordram}) with bounded running time, program size, and number of oracle calls. 
Our theorem then bounds $\advB(A)$ by
\emph{primitive insecurities}, i.e., the maximum advantage any
comparably bounded attacker can achieve against an individual cryptographic
primitive, such as elliptic-curve DH key exchange (Curve25519), digital
signatures (XEdDSA), post-quantum key encapsulation (Kyber1024), or
authenticated encryption. The cryptographic \emph{reductions} that turn a protocol
attacker into an attacker on a primitive, and that are used to derive the aforementioned bound, live entirely inside the untrusted
Lean proofs, as compilers over word-RAM programs.

Our main computational security theorem applies directly to \libsignal's actual
cryptographic operations.
For every resource-bounded word-RAM attacker $A$ respecting explicit
finite budgets on parties, handshake keys, handshakes, conversations and message
lengths, the theorem bounds its advantage as
\[
  \advB(A) \;\le\; 2\,\mathsf{InSec}_{\KI} \;+\; \sum_{k<\qst}\mathsf{Sess}_k
    \;+\; 2\,\Nsend\Nspk\,\delta_{\mathrm{kem}} \;+\; 2\,\eps_{\mathrm{mlkem}}(A)
    \;+\; 2\,\eps_{\mathrm{ntt}}(A).
\]
Reading left to right, the first term, $2\,\mathsf{InSec}_{\KI}$, is the price
of the handshake: roughly, the advantage of an adversary (at scaled resource budgets derived from $A$) in distinguishing the session key of an uncompromised
handshake from a random key (i.e., \emph{key indistinguishability}~\cite{fg24}). The second term sums, over all
$\qst$ conversations, a closed-form bound $\mathsf{Sess}_k$ on the probability of violating security of a conversation
using a truly random key, combining eight primitive insecurities and
statistical terms. The remaining three terms account for rare failure events in lattice-based cryptography. Because Kyber1024 and ML-KEM-768 add small random noise, there is a tiny chance that the two parties fail to recover the same shared secret. This gives the handshake mismatch probability $\delta_{\mathrm{kem}}$ (proved in Lean to be at most $2^{-112}$ plus a small noise-distribution term), across $\Nsend$ handshakes and $\Nspk$ handshake keys, and the analogous mismatch probability $\eps_{\mathrm{mlkem}}(A)$ in SPQR's post-quantum ratchet. The final term, $\eps_{\mathrm{ntt}}(A)$, accounts for failure of a random-sampling loop to terminate. (The last two terms depend on $A$ because our game allows an attacker to influence the randomness used by the parties.)

A second version of the theorem bounds
$\mathsf{InSec}_{\KI}$ by terms related to  unforgeability of the signature scheme XEdDSA,
collision resistance of Kyber1024, and the standard Gap-DH assumption, under the standard idealization that the
handshake key-derivation function (HKDF) behaves like a truly random function
(i.e., a \emph{random oracle}~\cite{bellare1993random}).

We also prove a companion post-quantum theorem on the same compiled
executable. In this game, the attacker is given all  Curve25519
Diffie--Hellman secrets, as if it had a quantum computer capable of computing discrete logarithms. Even then (and even without
idealizing HKDF as a random function), confidentiality of the
handshake and pre-compromise messages can be reduced to security of post-quantum key
encapsulation (Kyber1024), key derivation, and symmetric message encryption.

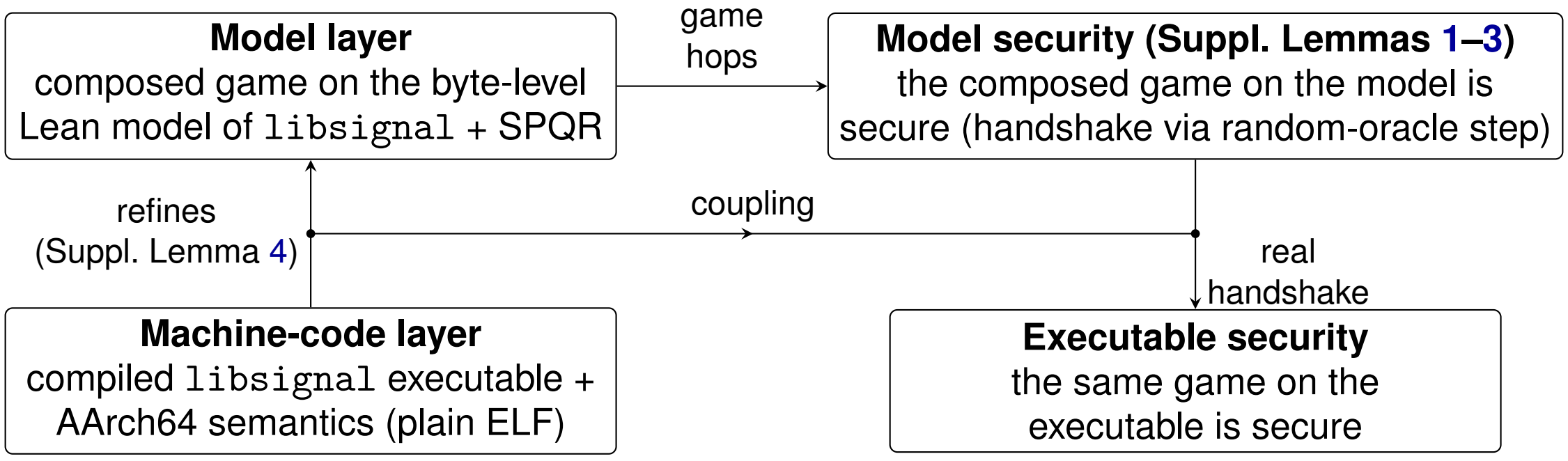
\begin{figure}[tbp]
\centering
{\renewcommand{\sfdefault}{phv}\sffamily%
\begin{tikzpicture}[
  >=stealth, every node/.style={font=\small},
  box/.style={draw, rounded corners=2pt, align=center, minimum width=5.8cm,
    minimum height=1.35cm, inner sep=3pt},
  edge/.style={font=\footnotesize, inner sep=3pt, align=center},
  midarrow/.style={postaction={decorate}, decoration={markings,
    mark=at position 0.5 with {\arrow{>}}}}]
  \node[box] (model) at (0,2.8)
    {\textbf{Model layer}\\ composed game on the byte-level\\
     Lean model of \libsignal{} + SPQR};
  \node[box] (thm) at (8.4,2.8)
    {\textbf{Model security (Suppl.\ Lemmas~\ref{lem:pqxdh}--\ref{lem:comp})}\\ the composed game on the model is\\
     secure (handshake via random-oracle step)};
  \node[box] (hw) at (0,0)
    {\textbf{Machine-code layer}\\ compiled \libsignal executable +\\
     AArch64 semantics (plain ELF)};
  \node[box] (bin) at (8.4,0)
    {\textbf{Executable security} \\ the same game on the \\ executable is secure};
  \draw[->] (model) -- node[edge, above] {game\\hops} (thm);
  \draw[->] (hw) -- coordinate (r) node[edge, left] {refines\\(Suppl.\ Lemma~\ref{lem:refine})} (model);
  \coordinate (j) at (thm.south |- r);
  \draw (thm) -- (j);
  \draw[midarrow] (r) -- node[edge, above] {coupling} (j);
  \draw[->] (j) -- node[edge, right] {real\\handshake} (bin);
  \fill (r) circle (1.2pt) (j) circle (1.2pt);
\end{tikzpicture}}
\caption{\textbf{Overview of our computational proof.} Supplementary
  Lemma~\ref{lem:refine} establishes that every run of the compiled executable
  matches the byte-level Lean model (outside a divergent sampling seed), and a
  coupling lifts this to the game. Supplementary Lemmas~\ref{lem:session}
  and~\ref{lem:comp} bound the model game by handshake key indistinguishability
  and single-session security. For the second version of the theorem, Supplementary Lemma~\ref{lem:pqxdh}
  bounds handshake key indistinguishability when the handshake key-derivation
  function is idealized as a random function (a random oracle).}
\label{fig:compoverview}
\end{figure}

The proofs separate machine-code reasoning from cryptography
(Fig.~\ref{fig:compoverview}). Using \texttt{ProofLib}, we first prove that every run of the compiled executable reproduces a byte-level Lean model of \libsignal. We then prove security by replacing handshake keys with independent random keys via a hybrid argument, and analyzing each conversation following the proof of Alwen et al.~\cite{alwen2019doubleratchet}. A coupling argument lifts the bound back to the executable.

\subsection{Symbolic Security}
\label{sec:sym-results}

The symbolic (Dolev--Yao) model~\cite{dolev1983security} is a widely used alternative to the computational security model. 
This model treats cryptographic primitives as idealized building blocks---for example, assuming hashes never collide and ciphertexts reveal nothing without the key. By doing so, it focuses proofs on protocol logic and state management, where real-world failures such as mishandled handshakes, retained keys and confused peer identities may occur. Most symbolic verification stops at abstract protocol designs and gives no guarantee about deployed software. Here, we prove ten symbolic security properties, including peer authentication, directly for the compiled \libsignal executable, letting us compare the proof difficulty and guarantees of the computational and symbolic models on the same codebase.

\begin{figure}[tbp]
\centering
{\renewcommand{\sfdefault}{phv}\sffamily%
\begin{tikzpicture}[
  >=stealth, every node/.style={font=\small},
  box/.style={draw, rounded corners=2pt, align=center, minimum width=5.35cm,
    minimum height=1.35cm, inner sep=3pt},
  edge/.style={font=\footnotesize, inner sep=3pt},
  stepnum/.style={circle, draw, fill=white, inner sep=0.6pt,
    minimum size=3.6mm, font=\scriptsize\bfseries},
  midarrow/.style={postaction={decorate}, decoration={markings,
    mark=at position 0.5 with {\arrow{>}}}}]
  \node[box] (model) at (0,2.8)
    {\textbf{Symbolic layer}\\ PQXDH + Triple Ratchet\\
     in DyLean + Dolev--Yao attacker};
  \node[box] (thm) at (8.4,2.8)
    {\textbf{Security theorems}\\ ratchet and PQXDH theorems\\
     hold for every model trace};
  \node[box] (hw) at (0,0)
    {\textbf{Machine-code layer}\\ trusted events of CLI runs +\\
     \texttt{libsignal-cli} binary + AArch64 semantics};
  \node[box] (bin) at (8.4,0)
    {\textbf{Guarantee for the binary}\\ the same theorems hold for\\
     every collision-free machine-code trace};
  \draw[->] (model) -- node[edge, above] {prove} (thm);
  \draw[->] (hw) -- coordinate (r) node[edge, left] (refl) {refines} (model);
  \coordinate (j) at (thm.south |- r);
  \draw (thm) -- (j);
  \draw[midarrow] (r) -- node[edge, above] (presl) {preservation} (j);
  \draw[->] (j) -- (bin);
  \fill (r) circle (1.2pt) (j) circle (1.2pt);
  \node[stepnum] at (model.north west) {1};
  \node[stepnum] at (thm.north west) {2};
  \node[stepnum] at (hw.north west) {3};
  \node[stepnum, anchor=east] at (refl.west) {4};
  \node[stepnum, anchor=east] at (presl.west) {5};
\end{tikzpicture}}
\caption{\textbf{Overview of our symbolic proof.} Refinement shows
  that every machine-code trace of the compiled binary is explained by a model
  trace, up to collisions, so preservation carries the model's theorems
  (Table~\ref{tab:theorems}) over to the binary. Circled numbers match the
  steps listed in Methods.}
\label{fig:symoverview}
\end{figure}
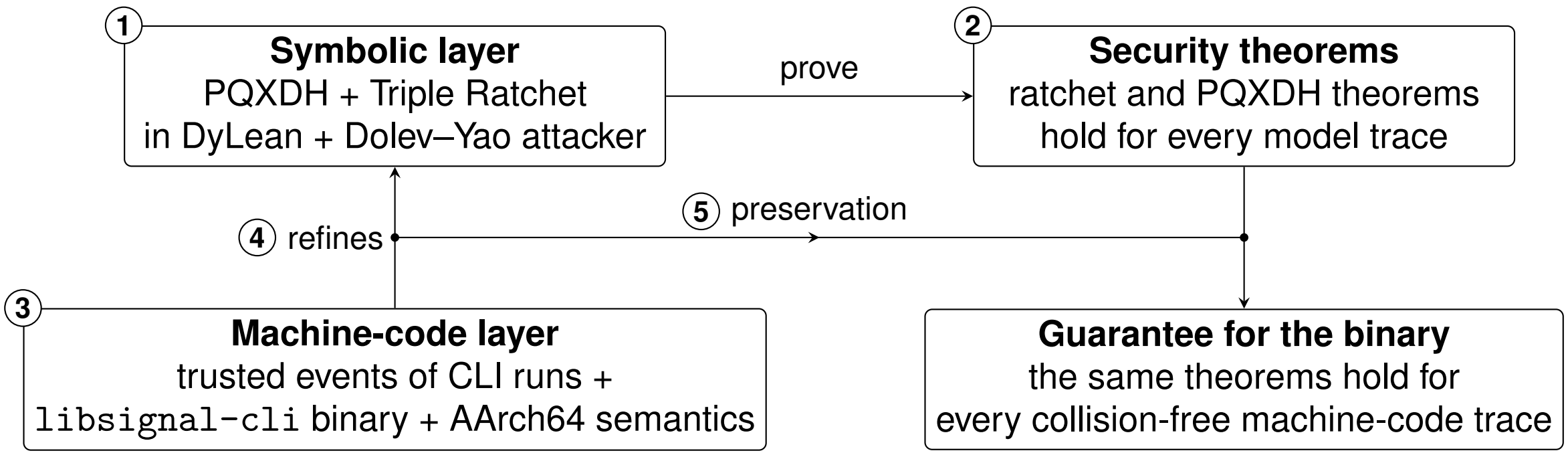

Using DyLean~\cite{wallez2026dylean}, a Lean framework for symbolic
cryptography, we adapted and unified the published
ProVerif~\cite{blanchet2016proverif} analyses of Bhargavan et
al.~\cite{bhargavan2024pqxdh} and Cheval, Jacomme and
Richards~\cite{cheval2026doubleratchet}, neither of which modeled the full
composition of PQXDH with the Triple Ratchet, into a single Lean model
compatible with our machine-code semantics.
Our agents first proved that this composite model satisfies ten security properties (Table~\ref{tab:theorems}).
Starting from fresh key generation, they then proved that the compiled
executable runs cleanly without crashing or hanging (outside a rare
non-terminating sampling loop) and refines the model \emph{up to collisions}:
every machine-code trace matches a trace of the symbolic model, excluding only
traces with cryptographic collisions in line with the model's
idealized assumptions.
Hence the ten properties hold on every collision-free trace of the executable (Fig.~\ref{fig:symoverview}). In particular, they guarantee that handshake keys stay secret even if a future quantum attacker breaks Diffie--Hellman on recorded traffic. This mirrors our companion post-quantum computational theorem. However, as in the prior analyses it builds on, the symbolic proof does not show post-quantum post-compromise security. 

\begin{table}[tbp]
\centering\scriptsize
\setlength{\tabcolsep}{4pt}
\renewcommand{\arraystretch}{1.08}
\begin{tabularx}{\linewidth}{@{}>{\raggedright\arraybackslash}p{0.135\linewidth}>{\raggedright\arraybackslash}p{0.34\linewidth}>{\raggedright\arraybackslash}p{0.105\linewidth}>{\raggedright\arraybackslash}X@{}}
\toprule
\textbf{Theorem} & \textbf{Statement (informal)} & \textbf{Source} & \textbf{Key differences from the source} \\
\midrule
Forward secrecy
& If the attacker knows the key of a message sent or received in the trace,
  then that key, a chain key it was derived from, or a root key that derived
  its chain was compromised.
& \cite[Fig.~3, App.~A]{cheval2026doubleratchet}
& As in Cheval et al.~\cite{cheval2026doubleratchet}, the attacker chooses the
SPQR keys, so we show only that the Triple Ratchet is no weaker than the Double
Ratchet. Their PQXDH composition allows one session and forbids one-time
prekeys, handshake compromises, and ratchet DH-key exposure; we compose with
our full PQXDH model. A key counts as compromised if leaked from session state,
if it is an honest ratchet DH secret when DH is broken, or if it is an initial
root or chain key whose deriving handshakes all fall under an initiator or
responder secrecy compromise case (below). Replayed prekey messages can still
break forward secrecy. \\
\midrule
Post-compromise security
& After a DH ratchet step between two honest DH secrets, a message key derived
  from it is secret unless a key at or after that step was compromised, or an
  earlier root key together with one of the two DH secrets were compromised.
& \cite[Fig.~4, App.~A]{cheval2026doubleratchet}
& As for forward secrecy. \\
\midrule
Initiator secrecy
& Alice's handshake key is secret unless (1--2)~Bob's identity key was
  compromised before the handshake, or at any time together with Bob's signed
  prekey and either his Kyber prekey or a KEM break; or (3--4)~DH was broken
  before the handshake, or at any time together with Bob's Kyber prekey or a
  KEM break.
& \cite[Thm.~7]{bhargavan2024pqxdh}
& We compose PQXDH with the Triple Ratchet instead of an abstract authenticated-encryption (AEAD) scheme. The
  single key $\mathit{SK}$ of Bhargavan et al.~\cite{bhargavan2024pqxdh}
  becomes \libsignal's three HKDF outputs (root, chain, and SPQR keys), and
  secrecy holds for each output separately unless that output is leaked from
  session state. \\
\midrule
Responder secrecy
& Bob's handshake key is secret except in the paper's seven compromise cases,
  which also involve Alice's identity key and Bob's one-time prekey.
& \cite[Thm.~9]{bhargavan2024pqxdh}
& Same as initiator secrecy. In addition, Bob accepts by verifying the MAC on
  Alice's first Triple Ratchet message (which includes an SPQR header and
  SPQR-salted message keys) rather than an abstract AEAD tag. \\
\midrule
Authentication
& If Bob accepts a handshake as coming from Alice, then Alice completed an
  earlier handshake using the same prekeys with some peer (not necessarily
  Bob), unless Alice's identity key or Bob's signed prekey was compromised, or
  DH broken, beforehand.
& \cite[Thm.~8]{bhargavan2024pqxdh}
& Key confirmation uses Alice's first Triple Ratchet message, as in responder
  secrecy. Kyber prekey agreement comes from binding the public key into the
  KEM shared secret rather than the associated data (PQXDH Revision~2). X25519
  prekeys agree only up to non-canonical re-encoding, which yields the same DH
  secrets; the server can re-encode unsigned one-time prekeys and, if Bob's
  identity key is compromised, re-sign his signed prekey. \\
\midrule
Five PQXDH Theorem~1 corollaries
& (1)~Peer authentication; (2)~handshake forward secrecy (later identity-key
  compromises reveal nothing); (3)~key-compromise impersonation (KCI) resistance (compromising Bob's identity key
  does not let the attacker impersonate Alice to him); (4)~session independence
  (other sessions' leaked prekeys reveal nothing); and (5)~harvest-now-decrypt-later
  resistance (a later DH break, without a KEM break or compromises of the
  session's identity keys or prekeys, reveals nothing).
& \cite[Thm.~1, App.~A]{bhargavan2024pqxdh}
& We state and prove these as five separate theorems rather than informal
  consequences of Theorems~7--9 (peer authentication and KCI restate
  Theorem~8). As in initiator secrecy, the three secrecy corollaries allow a
  handshake output to be known if it was leaked from session state. \\
\bottomrule
\end{tabularx}
\caption{\textbf{Security theorems proved for the composed symbolic model.}
  Each theorem holds on every reachable trace; the final row groups five
  corollaries corresponding to Theorem~1 of Bhargavan et al.~\cite{bhargavan2024pqxdh},
  giving ten theorems in total. The Source column uses each cited paper's own
  numbering. Note that Bhargavan et al.~\cite{bhargavan2024pqxdh} swap the
  initiator and responder labels relative to ours: our initiator secrecy is
  their responder secrecy (Theorem~7), and our responder secrecy is their
  initiator secrecy (Theorem~9). Supplementary Table~\ref{tab:queries} gives
  the formal statements of all ten theorems.}
\label{tab:theorems}
\end{table}

\subsection{Finding Historical and Injected Bugs}

A formal proof guarantees that code satisfies a specification, not that the specification rules out every bug of interest. Testing specifications for \emph{fidelity}, i.e., whether they reject known flaws in software, is therefore essential. We tested our specifications against three suites of buggy \libsignal executables.
In each case, we compiled the patched Rust source into an AArch64 executable using the same build recipe as the verified executable and checked that our specifications reject it.

First, we reintroduced four historical \libsignal vulnerabilities by reverting their fixes. These bugs include a \emph{weak-state} bug, which retains an unconfirmed session's handshake secret after falling back to an older session~\cite{cheval2026doubleratchet}; a \emph{small-subgroup} bug, which accepts a mangled Diffie--Hellman key to create a duplicate session with the same shared secret~\cite{cheval2026doubleratchet};  
and two \emph{identity-confusion} bugs in which the recipient or sender address is omitted from the authenticated message fields~\cite{blanchet2026cv2fstar}. Second, we constructed 17 targeted synthetic bugs probing every part of the specification, including skipping message authentication checks, leaking keys in message headers, leaving the post-quantum key exchange out of the initial shared key, failing to erase old ratchet keys or single-use handshake keys from disk, allowing message replay and printing secrets before aborting. Third, to avoid testing only bugs we thought to look for, we evaluated an independently written suite of 46 realistic bugs modeled on 15 real \libsignal security fixes from 2024--2026, created without consulting our specifications (Table~\ref{tab:natural-mutants}).

Testing our computational security theorem requires care because its guarantee is conditional: if the primitive-insecurity terms on the right-hand side were large, the bound would hold trivially even for a broken program. Because no one knows how to prove unconditionally that those cryptographic primitives are hard to break, we cannot disprove the theorem directly on a buggy executable. 

Instead, we validated the specification in two ways on compiled buggy executables. First, exhibiting an efficient attacker with large advantage shows that the theorem is either false or vacuous. For the skipped-authentication bug, we constructed an explicit word-RAM attacker (running in at most $2^{64}$ steps with a $2^{32}$-bit program size across three sessions) and proved in Lean that it achieves advantage above $1/4$. Second, because the machine-code half of our proof asserts without cryptographic assumptions that every executable run matches our Lean model byte-for-byte, we refuted this refinement theorem directly across all 42 in-scope buggy executables (all 4 historical vulnerabilities, all 17 synthetic bugs and 21 realistic bugs), avoiding the need to mechanize a separate game-level adversary for each. In the independently written suite, our computational specification catches and refutes 21 of the 23 triggerable functional bugs~(91\%), including 9 outside the symbolic model's scope (Table~\ref{tab:natural-mutants}).

We then tested our symbolic security theorem, which can be refuted directly on compiled executables (since it claims security unconditionally when the primitives are idealized). Every bug within the symbolic model's scope (all 4 historical vulnerabilities, all 17 targeted synthetic bugs and 12 of the realistic bugs, or 33 executables in total) has a complete Lean disproof showing that the symbolic theorem fails on the compiled buggy executable, verified by executing its machine code step by step inside Lean's proof checker. All 12 realistic bugs refuted by the symbolic theorem are also refuted by computational refinement, while the remaining 9 caught realistic bugs are caught only by computational refinement, giving an overall catch rate of 21/23~(91\%) triggerable functional bugs. 
The remaining realistic bugs fall outside our verified setting since they rely on, e.g., execution-timing leaks, older archived sessions, errors undone when our wrapper discards failed runs, uncalled library functions, and code added in later \libsignal versions (Table~\ref{tab:natural-mutants}).
Across the three test suites, we found about a dozen places where the symbolic specification had over-abstracted details of the Rust implementation (such as a hardcoded device identifier) and tightened the specification to close them.

\begin{table}[tbp]
\centering\small
\renewcommand{\arraystretch}{1.15}
\begin{tabularx}{\linewidth}{@{}>{\raggedright\arraybackslash}p{0.28\linewidth} r >{\raggedright\arraybackslash}X@{}}
\toprule
\textbf{Category} & \textbf{Count} & \textbf{Details} \\
\midrule
In-scope symbolic refutations & 12 & Kernel-refuted directly against Theorem~\ref{thm:sym} (with no unproven gaps); all 12 also kernel-refuted by computational refinement (Supplementary Lemma~\ref{lem:refine}). \\
Specification gap exposed & 1 & Duplicate sender device identifier masked because both setups hardcoded \texttt{device = 1} for Alice and Bob (subsequently fixed in the symbolic specification). \\
Caught by computational refinement only & 9 & Kernel-refuted against Supplementary Lemma~\ref{lem:refine} (with no unproven gaps): 4 SPQR state/key-mixing bugs, 2 unexpected runtime aborts (\texttt{SIGABRT}), 3 bundle/state precondition bugs. \\
Single-session boundary & 1 & Requires archived prior sessions, outside the single-session scope of both theorems. \\
Timing side-channels & 2 & CBC decryption before MAC and non-constant-time MAC comparison; identical I/O and exit codes. \\
Neutralized by CLI wrapper & 10 & 3 rolled back because \texttt{libsignal-cli} skips disk commit on error; 7 unreachable under CLI invariants. \\
Uncalled library APIs & 5 & Library entry points never called by \texttt{libsignal-cli} (for example, QR fingerprints and in-memory stores). \\
Later \libsignal additions & 6 & Session-management code added in \libsignal v0.106--v0.108, absent from verified v0.105.4 baseline. \\
\midrule
\textbf{Total} & \textbf{46} & 25 CLI-reachable (21 of 23 non-side-channel kernel-refuted by computational refinement, including all 12 refuted by Theorem~\ref{thm:sym}). \\
\bottomrule
\end{tabularx}
\caption{\textbf{Breakdown of the 46 realistic bugs.} Each bug is a Rust patch modeled on one of 15 \libsignal security vulnerabilities fixed in 2024--2026 and written without consulting our Lean specifications.}
\label{tab:natural-mutants}
\end{table}

\subsection{Verification Effort and Proof Structure}

We proved our initial symbolic and computational headline theorems over a period of four
weeks, using agent teams directed by five researchers working in parallel. Those initial
proofs totaled about 6.5~million lines on a smaller executable (about
140{,}000 instructions) that left several cryptographic and runtime
subroutines unverified. A larger group then strengthened the specifications, verified
the entire compiler-generated executable, and enhanced the
bug-injection suite, with agents continually re-proving updated theorems. 

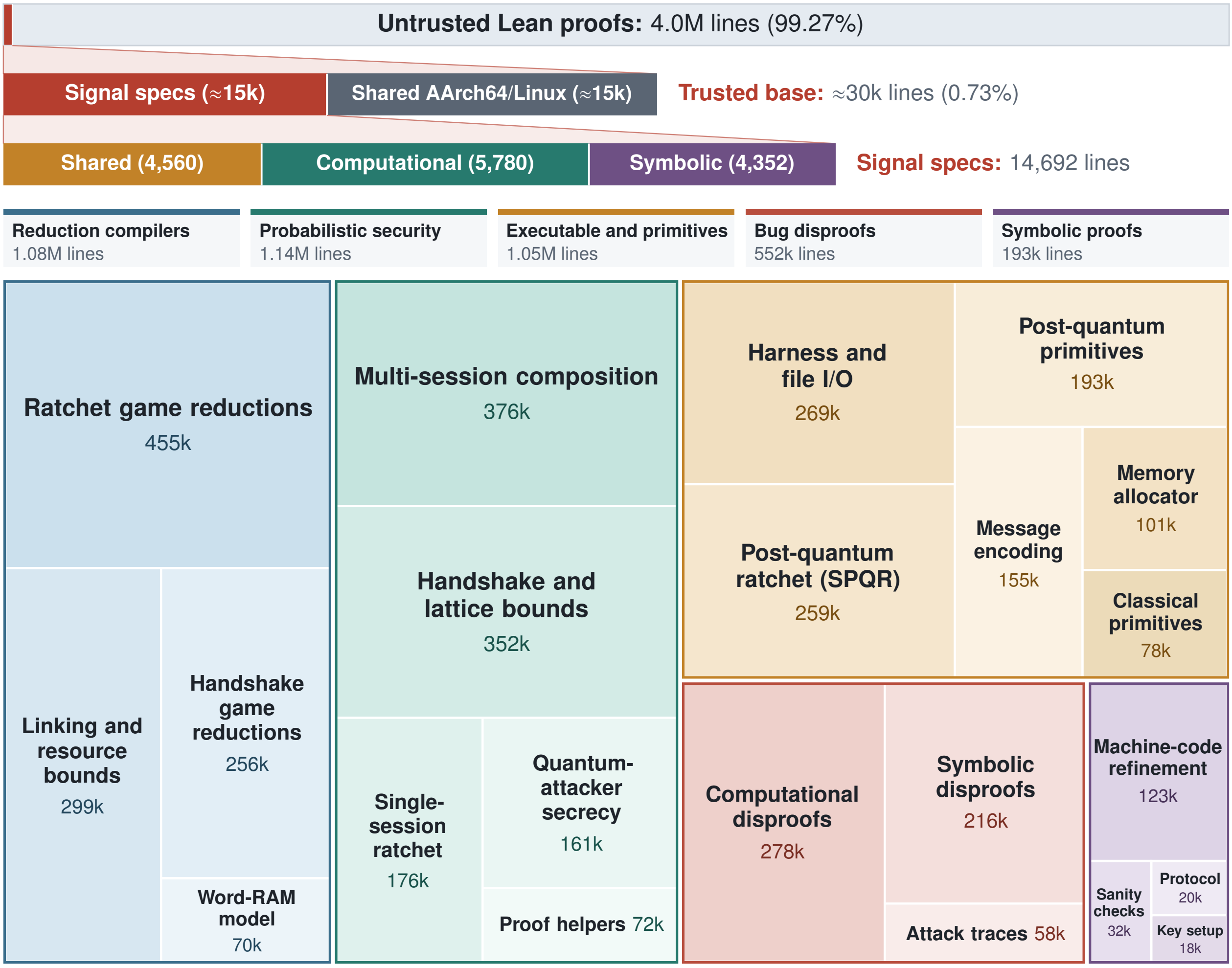
\begin{figure}[tbp]
\centering
\resizebox{\linewidth}{!}{{%
\renewcommand{\sfdefault}{phv}%
\sffamily%
\definecolor{inkDark}{HTML}{1E232A}%
\definecolor{inkMuted}{HTML}{5A6573}%
\definecolor{neutralBg}{HTML}{F5F7F9}%
\definecolor{neutralLine}{HTML}{CBD2DA}%
\definecolor{proofBarFill}{HTML}{E5EBF1}%
\definecolor{tcbRed}{HTML}{B53E2F}%
\definecolor{tcbOrange}{HTML}{CC7A28}%
\definecolor{domBlue}{HTML}{3B6E8C}%
\definecolor{domBlueDark}{HTML}{22465C}%
\definecolor{blueT1}{HTML}{CBE0ED}%
\definecolor{blueT2}{HTML}{D7E7F1}%
\definecolor{blueT3}{HTML}{E2EEF6}%
\definecolor{blueT4}{HTML}{ECF4F9}%
\definecolor{domTeal}{HTML}{277A6E}%
\definecolor{domTealDark}{HTML}{18524A}%
\definecolor{tealT1}{HTML}{C5E4DE}%
\definecolor{tealT2}{HTML}{D3EBE6}%
\definecolor{tealT3}{HTML}{DFF1ED}%
\definecolor{tealT4}{HTML}{EAF6F3}%
\definecolor{tealT5}{HTML}{F2FAF8}%
\definecolor{domOchre}{HTML}{C28228}%
\definecolor{domOchreDark}{HTML}{784E11}%
\definecolor{ochreT1}{HTML}{F1DFC0}%
\definecolor{ochreT2}{HTML}{F5E6CD}%
\definecolor{ochreT3}{HTML}{F8EDD9}%
\definecolor{ochreT4}{HTML}{FBF2E3}%
\definecolor{ochreT5}{HTML}{F3E2C5}%
\definecolor{ochreT6}{HTML}{ECDBB9}%
\definecolor{domCoral}{HTML}{B84E3E}%
\definecolor{domCoralDark}{HTML}{7A2E23}%
\definecolor{coralT1}{HTML}{EED0CB}%
\definecolor{coralT2}{HTML}{F4DFDC}%
\definecolor{coralT3}{HTML}{F9ECEA}%
\definecolor{domPlum}{HTML}{6E5084}%
\definecolor{domPlumDark}{HTML}{463057}%
\definecolor{plumT1}{HTML}{DDD3E6}%
\definecolor{plumT2}{HTML}{E7DFEE}%
\definecolor{plumT3}{HTML}{EFEAF4}%
\definecolor{plumT4}{HTML}{E3DAE9}%
\begin{tikzpicture}[x=1cm, y=1cm, line cap=butt, line join=miter]

  \fill[tcbRed] (0,19.1600) rectangle (0.1210,19.7200);
  \fill[proofBarFill] (0.1210,19.1600) rectangle (16.5000,19.7200);
  \draw[neutralLine, line width=0.55pt] (0,19.1600) rectangle (16.5000,19.7200);
  \draw[white, line width=0.5pt] (0.1210,19.1600) -- (0.1210,19.7200);
  \node[anchor=center, text=inkDark, font=\sffamily\fontsize{9.2}{10.0}\selectfont, inner sep=0pt]
    at (8.3105,19.4400)
    {\textbf{Untrusted Lean proofs:} 4.0M lines (99.27\%)};

  \fill[tcbRed!12] (0,19.1600) -- (0.1210,19.1600) -- (8.8000,18.7800) -- (0,18.7800) -- cycle;
  \draw[tcbRed!65, line width=0.45pt] (0,19.1600) -- (0,18.7800);
  \draw[tcbRed!65, line width=0.45pt] (0.1210,19.1600) -- (8.8000,18.7800);

  \fill[tcbRed] (0,18.2200) rectangle (4.3549,18.7800);
  \fill[inkMuted] (4.3549,18.2200) rectangle (8.8000,18.7800);
  \draw[white, line width=0.7pt] (4.3549,18.2200) -- (4.3549,18.7800);
  \node[text=white, font=\sffamily\bfseries\fontsize{8.2}{9.0}\selectfont, inner sep=0pt]
    at (2.1775,18.5000) {Signal specs ($\approx$15k)};
  \node[text=white, font=\sffamily\bfseries\fontsize{7.7}{8.6}\selectfont, inner sep=0pt]
    at (6.5775,18.5000) {Shared AArch64/Linux ($\approx$15k)};
  \node[anchor=west, text=inkMuted, font=\sffamily\fontsize{8.6}{9.4}\selectfont, inner sep=0pt]
    at (9.0800,18.5000)
    {\textcolor{tcbRed}{\textbf{Trusted base:}} $\approx$30k lines (0.73\%)};

  \fill[tcbRed!10] (0,18.2200) -- (4.3549,18.2200) -- (11.2000,17.8400) -- (0,17.8400) -- cycle;
  \draw[tcbRed!65, line width=0.45pt] (0,18.2200) -- (0,17.8400);
  \draw[tcbRed!65, line width=0.45pt] (4.3549,18.2200) -- (11.2000,17.8400);

  \fill[domOchre]  (0.0000,17.2800) rectangle (3.4762,17.8400);
  \fill[domTeal]   (3.4762,17.2800) rectangle (7.8824,17.8400);
  \fill[domPlum]   (7.8824,17.2800) rectangle (11.2000,17.8400);
  \draw[white, line width=0.7pt] (3.4762,17.2800) -- (3.4762,17.8400);
  \draw[white, line width=0.7pt] (7.8824,17.2800) -- (7.8824,17.8400);
  \node[text=white, font=\sffamily\bfseries\fontsize{8.0}{8.8}\selectfont, inner sep=0pt]
    at (1.7381,17.5600) {Shared (4,560)};
  \node[text=white, font=\sffamily\bfseries\fontsize{8.0}{8.8}\selectfont, inner sep=0pt]
    at (5.6793,17.5600) {Computational (5,780)};
  \node[text=white, font=\sffamily\bfseries\fontsize{8.0}{8.8}\selectfont, inner sep=0pt]
    at (9.5412,17.5600) {Symbolic (4,352)};
  \node[anchor=west, text=inkMuted, font=\sffamily\fontsize{8.6}{9.4}\selectfont, inner sep=0pt]
    at (11.4800,17.5600)
    {\textcolor{tcbRed}{\textbf{Signal specs:}} 14{,}692 lines};

  \fill[neutralBg] (0.0000,16.1800) rectangle (3.1800,16.9600);
  \fill[domBlue]   (0.0000,16.8800) rectangle (3.1800,16.9600);
  \node[anchor=west, text=inkDark, font=\sffamily\bfseries\fontsize{6.9}{7.8}\selectfont, inner sep=0pt]
    at (0.1100,16.6500) {Reduction compilers};
  \node[anchor=west, text=inkMuted, font=\sffamily\fontsize{6.9}{7.7}\selectfont, inner sep=0pt]
    at (0.1100,16.3600) {1.08M lines};

  \fill[neutralBg] (3.3300,16.1800) rectangle (6.5100,16.9600);
  \fill[domTeal]   (3.3300,16.8800) rectangle (6.5100,16.9600);
  \node[anchor=west, text=inkDark, font=\sffamily\bfseries\fontsize{6.9}{7.8}\selectfont, inner sep=0pt]
    at (3.4400,16.6500) {Probabilistic security};
  \node[anchor=west, text=inkMuted, font=\sffamily\fontsize{6.9}{7.7}\selectfont, inner sep=0pt]
    at (3.4400,16.3600) {1.14M lines};

  \fill[neutralBg] (6.6600,16.1800) rectangle (9.8400,16.9600);
  \fill[domOchre]  (6.6600,16.8800) rectangle (9.8400,16.9600);
  \node[anchor=west, text=inkDark, font=\sffamily\bfseries\fontsize{6.9}{7.8}\selectfont, inner sep=0pt]
    at (6.7600,16.6500) {Executable and primitives};
  \node[anchor=west, text=inkMuted, font=\sffamily\fontsize{6.9}{7.7}\selectfont, inner sep=0pt]
    at (6.7600,16.3600) {1.05M lines};

  \fill[neutralBg] (9.9900,16.1800) rectangle (13.1700,16.9600);
  \fill[domCoral]  (9.9900,16.8800) rectangle (13.1700,16.9600);
  \node[anchor=west, text=inkDark, font=\sffamily\bfseries\fontsize{6.9}{7.8}\selectfont, inner sep=0pt]
    at (10.1000,16.6500) {Bug disproofs};
  \node[anchor=west, text=inkMuted, font=\sffamily\fontsize{6.9}{7.7}\selectfont, inner sep=0pt]
    at (10.1000,16.3600) {552k lines};

  \fill[neutralBg] (13.3200,16.1800) rectangle (16.5000,16.9600);
  \fill[domPlum]   (13.3200,16.8800) rectangle (16.5000,16.9600);
  \node[anchor=west, text=inkDark, font=\sffamily\bfseries\fontsize{6.9}{7.8}\selectfont, inner sep=0pt]
    at (13.4300,16.6500) {Symbolic proofs};
  \node[anchor=west, text=inkMuted, font=\sffamily\fontsize{6.9}{7.7}\selectfont, inner sep=0pt]
    at (13.4300,16.3600) {193k lines};

  \filldraw[fill=blueT1, draw=white, line width=0.85pt] (0.0000,12.1238) rectangle (4.4378,16.0000);
  \node[align=center, text=inkDark, font=\sffamily\fontsize{9.2}{10.6}\selectfont, inner sep=0.25pt, text width=4.15cm]
    at (2.2189,14.0619) {\bfseries Ratchet game reductions\mdseries\\[2.5pt]\fontsize{8.2}{9.0}\selectfont\color{domBlueDark}455k};

  \filldraw[fill=blueT2, draw=white, line width=0.85pt] (0.0000,6.8000) rectangle (2.1230,12.1238);
  \node[align=center, text=inkDark, font=\sffamily\fontsize{8.2}{9.4}\selectfont, inner sep=0.25pt, text width=1.94cm]
    at (1.0615,9.4619) {\bfseries Linking and\\resource bounds\mdseries\\[2.5pt]\fontsize{7.6}{8.4}\selectfont\color{domBlueDark}299k};

  \filldraw[fill=blueT3, draw=white, line width=0.85pt] (2.1230,7.9491) rectangle (4.4378,12.1238);
  \node[align=center, text=inkDark, font=\sffamily\fontsize{8.2}{9.4}\selectfont, inner sep=0.25pt, text width=2.12cm]
    at (3.2804,10.0364) {\bfseries Handshake game\\reductions\mdseries\\[2.5pt]\fontsize{7.6}{8.4}\selectfont\color{domBlueDark}256k};

  \filldraw[fill=blueT4, draw=white, line width=0.85pt] (2.1230,6.8000) rectangle (4.4378,7.9491);
  \node[align=center, text=inkDark, font=\sffamily\fontsize{7.4}{8.4}\selectfont, inner sep=0.25pt, text width=2.12cm]
    at (3.2804,7.3746) {\bfseries Word-RAM model\mdseries\\[1.5pt]\fontsize{7.0}{7.8}\selectfont\color{domBlueDark}70k};

  \filldraw[fill=tealT1, draw=white, line width=0.85pt] (4.4378,12.9595) rectangle (9.1099,16.0000);
  \node[align=center, text=inkDark, font=\sffamily\fontsize{9.2}{10.6}\selectfont, inner sep=0.25pt, text width=4.40cm]
    at (6.7739,14.4798) {\bfseries Multi-session composition\mdseries\\[2.5pt]\fontsize{8.2}{9.0}\selectfont\color{domTealDark}376k};

  \filldraw[fill=tealT2, draw=white, line width=0.85pt] (4.4378,10.1098) rectangle (9.1099,12.9595);
  \node[align=center, text=inkDark, font=\sffamily\fontsize{9.2}{10.6}\selectfont, inner sep=0.25pt, text width=4.40cm]
    at (6.7739,11.5346) {\bfseries Handshake and lattice bounds\mdseries\\[2.5pt]\fontsize{8.2}{9.0}\selectfont\color{domTealDark}352k};

  \filldraw[fill=tealT3, draw=white, line width=0.85pt] (4.4378,6.8000) rectangle (6.4507,10.1098);
  \node[align=center, text=inkDark, font=\sffamily\fontsize{8.0}{9.2}\selectfont, inner sep=0.25pt, text width=1.84cm]
    at (5.4443,8.4550) {\bfseries Single-session\\ratchet\mdseries\\[2.5pt]\fontsize{7.5}{8.3}\selectfont\color{domTealDark}176k};

  \filldraw[fill=tealT4, draw=white, line width=0.85pt] (6.4507,7.8185) rectangle (9.1099,10.1098);
  \node[align=center, text=inkDark, font=\sffamily\fontsize{8.2}{9.4}\selectfont, inner sep=0.25pt, text width=2.45cm]
    at (7.7803,8.9642) {\bfseries Quantum-attacker\\secrecy\mdseries\\[2.5pt]\fontsize{7.6}{8.4}\selectfont\color{domTealDark}161k};

  \filldraw[fill=tealT5, draw=white, line width=0.85pt] (6.4507,6.8000) rectangle (9.1099,7.8185);
  \node[align=center, text=inkDark, font=\sffamily\fontsize{7.5}{8.4}\selectfont, inner sep=0.25pt, text width=2.45cm]
    at (7.7803,7.3093) {\bfseries Proof helpers \mdseries\color{domTealDark}72k};

  \filldraw[fill=ochreT1, draw=white, line width=0.85pt] (9.1099,13.2543) rectangle (12.8075,16.0000);
  \node[align=center, text=inkDark, font=\sffamily\fontsize{8.8}{10.2}\selectfont, inner sep=0.25pt, text width=3.40cm]
    at (10.9587,14.6272) {\bfseries Harness and\\file I/O\mdseries\\[2.5pt]\fontsize{8.0}{8.8}\selectfont\color{domOchreDark}269k};

  \filldraw[fill=ochreT2, draw=white, line width=0.85pt] (9.1099,10.6112) rectangle (12.8075,13.2543);
  \node[align=center, text=inkDark, font=\sffamily\fontsize{8.8}{10.2}\selectfont, inner sep=0.25pt, text width=3.40cm]
    at (10.9587,11.9328) {\bfseries Post-quantum\\ratchet (SPQR)\mdseries\\[2.5pt]\fontsize{8.0}{8.8}\selectfont\color{domOchreDark}259k};

  \filldraw[fill=ochreT3, draw=white, line width=0.85pt] (12.8075,14.0248) rectangle (16.5000,16.0000);
  \node[align=center, text=inkDark, font=\sffamily\fontsize{8.4}{9.6}\selectfont, inner sep=0.25pt, text width=3.40cm]
    at (14.6538,15.0125) {\bfseries Post-quantum primitives\mdseries\\[2pt]\fontsize{7.8}{8.6}\selectfont\color{domOchreDark}193k};

  \filldraw[fill=ochreT4, draw=white, line width=0.85pt] (12.8075,10.6112) rectangle (14.5264,14.0248);
  \node[align=center, text=inkDark, font=\sffamily\fontsize{7.7}{8.8}\selectfont, inner sep=0.25pt, text width=1.56cm]
    at (13.6670,12.3180) {\bfseries Message\\encoding\mdseries\\[2pt]\fontsize{7.2}{8.0}\selectfont\color{domOchreDark}155k};

  \filldraw[fill=ochreT5, draw=white, line width=0.85pt] (14.5264,12.0985) rectangle (16.5000,14.0248);
  \node[align=center, text=inkDark, font=\sffamily\fontsize{7.8}{8.9}\selectfont, inner sep=0.25pt, text width=1.80cm]
    at (15.5132,13.0617) {\bfseries Memory\\allocator\mdseries\\[1.8pt]\fontsize{7.2}{8.0}\selectfont\color{domOchreDark}101k};

  \filldraw[fill=ochreT6, draw=white, line width=0.85pt] (14.5264,10.6112) rectangle (16.5000,12.0985);
  \node[align=center, text=inkDark, font=\sffamily\fontsize{7.6}{8.6}\selectfont, inner sep=0.25pt, text width=1.80cm]
    at (15.5132,11.3549) {\bfseries Classical\\primitives\mdseries\\[1.8pt]\fontsize{7.1}{7.9}\selectfont\color{domOchreDark}78k};

  \filldraw[fill=coralT1, draw=white, line width=0.85pt] (9.1099,6.8000) rectangle (11.8638,10.6112);
  \node[align=center, text=inkDark, font=\sffamily\fontsize{8.4}{9.6}\selectfont, inner sep=0.25pt, text width=2.50cm]
    at (10.4869,8.7057) {\bfseries Computational\\disproofs\mdseries\\[2.5pt]\fontsize{7.8}{8.6}\selectfont\color{domCoralDark}278k};

  \filldraw[fill=coralT2, draw=white, line width=0.85pt] (11.8638,7.6090) rectangle (14.5850,10.6112);
  \node[align=center, text=inkDark, font=\sffamily\fontsize{8.4}{9.6}\selectfont, inner sep=0.25pt, text width=2.48cm]
    at (13.2244,9.1101) {\bfseries Symbolic\\disproofs\mdseries\\[2.2pt]\fontsize{7.8}{8.6}\selectfont\color{domCoralDark}216k};

  \filldraw[fill=coralT3, draw=white, line width=0.85pt] (11.8638,6.8000) rectangle (14.5850,7.6090);
  \node[align=center, text=inkDark, font=\sffamily\fontsize{7.4}{8.2}\selectfont, inner sep=0.25pt, text width=2.48cm]
    at (13.2244,7.2046) {\bfseries Attack traces \mdseries\color{domCoralDark}58k};

  \filldraw[fill=plumT1, draw=white, line width=0.85pt] (14.5850,8.1824) rectangle (16.5000,10.6112);
  \node[align=center, text=inkDark, font=\sffamily\fontsize{7.4}{8.4}\selectfont, inner sep=0.25pt, text width=1.74cm]
    at (15.5425,9.3968) {\bfseries Machine-code\\refinement\mdseries\\[2pt]\fontsize{7.0}{7.8}\selectfont\color{domPlumDark}123k};

  \filldraw[fill=plumT2, draw=white, line width=0.85pt] (14.5850,6.8000) rectangle (15.4531,8.1824);
  \node[align=center, text=inkDark, font=\sffamily\fontsize{5.8}{6.5}\selectfont, inner sep=0.15pt, text width=0.80cm]
    at (15.0191,7.4913) {\bfseries Sanity\\checks\mdseries\\[1pt]\fontsize{5.5}{6.1}\selectfont\color{domPlumDark}32k};

  \filldraw[fill=plumT3, draw=white, line width=0.85pt] (15.4531,7.4519) rectangle (16.5000,8.1824);
  \node[align=center, text=inkDark, font=\sffamily\fontsize{5.8}{6.4}\selectfont, inner sep=0.15pt, text width=0.96cm]
    at (15.9766,7.8172) {\bfseries Protocol\mdseries\\[0.8pt]\fontsize{5.5}{6.0}\selectfont\color{domPlumDark}20k};

  \filldraw[fill=plumT4, draw=white, line width=0.85pt] (15.4531,6.8000) rectangle (16.5000,7.4519);
  \node[align=center, text=inkDark, font=\sffamily\fontsize{5.3}{6.0}\selectfont, inner sep=0.1pt, text width=1.00cm]
    at (15.9766,7.1260) {\bfseries Key setup\mdseries\\[0.8pt]\fontsize{5.2}{5.8}\selectfont\color{domPlumDark}18k};

  \begin{scope}
    \clip (0,6.8000) rectangle (16.5000,16.0000);
    \draw[white, line width=2.4pt] (0.0000,6.8000) rectangle (4.4378,16.0000);
    \draw[white, line width=2.4pt] (4.4378,6.8000) rectangle (9.1099,16.0000);
    \draw[white, line width=2.4pt] (9.1099,10.6112) rectangle (16.5000,16.0000);
    \draw[white, line width=2.4pt] (9.1099,6.8000) rectangle (14.5850,10.6112);
    \draw[white, line width=2.4pt] (14.5850,6.8000) rectangle (16.5000,10.6112);
  \end{scope}
  \draw[domBlue,  line width=0.95pt] (0.0170,6.8170)  rectangle (4.3958,15.9830);
  \draw[domTeal,  line width=0.95pt] (4.4798,6.8170)  rectangle (9.0679,15.9830);
  \draw[domOchre, line width=0.95pt] (9.1519,10.6532) rectangle (16.4830,15.9830);
  \draw[domCoral, line width=0.95pt] (9.1519,6.8170)  rectangle (14.5430,10.5692);
  \draw[domPlum,  line width=0.95pt] (14.6270,6.8170) rectangle (16.4830,10.5692);

\end{tikzpicture}%
}}
\caption{\textbf{Scale and structure of the Lean development.} The trusted
  base comprises about 15{,}000 lines of human-reviewed, Signal-specific
  specifications and about 15{,}000 lines of reusable
  AArch64/Linux semantics,
  compared with about \locProofs lines of untrusted, kernel-checked Lean proofs,
  partitioned by area across five domains. Together, reduction compilers
  (1.08~million lines) and probabilistic security (1.14~million lines) make up
  the computational proof, while executable and primitive proofs
  (1.05~million lines) are shared by both the computational and symbolic
  security proofs.}
\label{fig:anatomy}
\end{figure}

Proof volume passed 9.6~million lines as coverage grew. Rewriting the
machine-code proofs on the redesigned \texttt{ProofLib} and running proof
compression brought it down to about \locProofs lines and roughly 146{,}000
machine-checked lemmas, resting on about \locTrusted lines of Signal-specific
specifications and about \locSemantics lines of reusable AArch64/Linux
semantics (Fig.~\ref{fig:anatomy}). The final proof spans five mathematical and
systems domains: reduction compilers, probabilistic security proofs, executable
and cryptographic primitives, bug-injection disproofs and symbolic protocol
proofs.

No author wrote proof code; human effort went into guiding agents and into writing and reviewing specifications. Translating published security definitions into Lean specifications for \libsignal also stress-tested the prior literature. Our released code 
catalogs every departure of our Lean statements from their reference papers or
from \libsignal (over 200 computational and about 35 symbolic entries). Several
reflect errors in prior published analyses that had to be repaired before
proofs could go through: fifteen gaps or bugs in the computational analysis of
Signal's ratchet~\cite{alwen2019doubleratchet}; published formal security statements~\cite{cheval2026doubleratchet} that make receiver-side forward secrecy false as printed; and a literal reading of a PQXDH
corollary~\cite{bhargavan2024pqxdh} that is unprovable.

\section{Discussion}
\label{sec:conclusion}

We used \AV to produce the first machine-code-level security proofs for an unmodified, widely deployed implementation of a cryptographic protocol. Our proofs cover both the computational and symbolic models of security,
and we have shown that our specifications are strong enough to catch dozens of historical and injected bugs. 

Our current proofs have several limitations. They cover one-to-one sessions, not group messaging or multi-device use. They do not yet establish post-quantum post-compromise security~\cite{dodis2025triple,spqr} or rule out timing leaks~\cite{kocher1996timing,almeida2016constanttime}, and they assume that the underlying hardware and operating system behave as specified. We leave addressing these limitations to future work.

Together with other recent efforts~\cite{anthropic2026verification,kaashoek2026machcsl}, our results suggest a shift in the level at which code can be verified. Proving properties directly at the machine-code level leaves less unverified infrastructure between the proof and the running program, since a source-level proof can still be invalidated by a compiler bug or a mistake in how the programming language is modeled. Until recently, machine-code proofs were too long for humans to write outside narrow domains, but AI greatly lowers the labor cost. Source-level verification remains useful when one wants to reduce the computational cost of proof synthesis, provided one is willing to trust the language semantics and compiler or else verify them as well~\cite{leroy2009compcert,sewell2013translation}.

Our experience with \texttt{ProofLib} points to a related direction: using AI to build reusable tool libraries that lower the amortized cost of related proofs. Because Lean's kernel checks every rule in \texttt{ProofLib}, agents can safely rewrite verification tools, and even align proof syntax with models' training data, without enlarging the trusted base. With human oversight to guide design and decide what to optimize, this kind of library building can sharply reduce verification costs by letting effort carry over from one codebase to the next.

While AI makes proofs much cheaper, specifications remain hard. A key lesson from our effort is that the specification of a nontrivial software artifact is itself a nontrivial software artifact. Developing conceptual frameworks, interfaces and workflows through which humans and agents can coauthor specifications is therefore an important open problem. \AV offers a concrete example of how humans and AI agents can share this work. Even with better tools, however, a formal specification carries weight only if the communities that maintain, analyze and rely on a system agree on it. In particular, complex specifications such as ours often take many rounds of open review and refinement to settle, as illustrated by the gaps in our original specifications that our bug-finding campaign uncovered. We are open-sourcing our specifications and proofs to facilitate this process.

We expect AI-driven specification and verification to merge tightly with AI-driven coding. Today, verification happens after code is written, if at all. When software ships with a living formal specification and cheap AI proofs, prover agents can repair affected proofs as the code evolves so that every change is verified before deployment. A natural next step is to apply this workflow to new \libsignal releases before they ship.
Over time, coupling code generation, specification and verification through AI
could make machine-checked proofs of correctness and security routine
for critical systems.

\bibliography{refs}

\clearpage
\setcounter{secnumdepth}{-1}
\section{Methods}
\label{sec:methods}

\subsection{Related Work}
\label{sec:related}

Early cryptographic analyses of Signal formalized multi-stage key exchange for X3DH and the Double Ratchet (the classical predecessors of PQXDH and the Triple Ratchet)~\cite{cgcdgs17,cohngordon2020signal}; later work introduced a modular secure-messaging framework (Alwen, Coretti and Dodis~\cite{alwen2019doubleratchet}) and analyzed session-key secrecy for PQXDH (Fiedler and G\"unther~\cite{fg24}). Mechanized analyses have studied a Signal variant~\cite{signalstar} and PQXDH~\cite{bhargavan2024pqxdh} in ProVerif and CryptoVerif, modeled the Double Ratchet with PQXDH to find two of the historical bugs we reintroduce~\cite{cheval2026doubleratchet}, and combined CryptoVerif with F$^\star$ to find the two identity-confusion (unknown-key-share) flaws~\cite{blanchet2026cv2fstar}. Our specifications adapt refs.~\cite{bhargavan2024pqxdh,cheval2026doubleratchet,alwen2019doubleratchet,fg24} directly to compiled code.

Most verified protocol implementations, including miTLS~\cite{bhargavan2013mitls}, Noise$^\star$~\cite{ho2022noise} and LibSignal$^\star$~\cite{protzenko2019wasm}, were written from scratch for verification. When existing production code has been verified directly, the properties have been narrower (e.g., functional correctness in s2n~\cite{chudnov2018continuous} or crash freedom in SPQR~\cite{bhargavan2024hax,cryspen2025spqr}). Other approaches extract models from source code~\cite{bhargavan2008fs2pv,aizatulin2011csec,chaki2009aspier} or verify annotated source against a protocol model~\cite{dupressoir2011guiding,arquint2023sound}; our mapping from idealized symbolic terms to concrete byte strings (detailed below) follows Arquint et al.~\cite{arquint2023sound}, who verified an adapted WireGuard implementation. Separately, verified cryptographic libraries~\cite{zinzindohoue2017hacl,erbsen2019fiat,bond2017vale,almeida2017jasmin,libcrux,s2nbignum} target standalone primitives, not full protocol logic. All of these protocol-level efforts verify source code, so their guarantees for the running program still trust a compiler, model extractor or source-language semantics.

Mechanized symbolic protocol tools include ProVerif~\cite{blanchet2016proverif}, Tamarin~\cite{meier2013tamarin}, DY$^\star$~\cite{bhargavan2021dystar}, DyLean~\cite{wallez2026dylean} and LeanDY~\cite{jeanteur2026leandy}; computational game-based proofs have been formalized in CertiCrypt~\cite{barthe2009certicrypt}, EasyCrypt~\cite{barthe2011easycrypt}, FCF~\cite{petcher2015fcf}, CryptHOL~\cite{basin2020crypthol}, SSProve~\cite{abate2021ssprove}, CryptoVerif~\cite{blanchet2008cryptoverif} and VCVio~\cite{vcvio}. Our symbolic proofs build on DyLean and our computational proofs on VCVio, a Lean framework for probabilistic cryptographic games. At the machine-code level, our Arm model follows earlier formal instruction-set semantics and binary-verification frameworks~\cite{armstrong2019sail,sammler2022islaris,lnsym,hawblitzel2014ironclad}. Formally verified compilers exist for C~\cite{leroy2009compcert,sewell2013translation} but not for Rust, so source-level Rust verifiers~\cite{ho2022aeneas,lattuada2023verus} must trust the compiler; proving properties directly on the compiled executable removes that dependency.

Recent work uses language models to search for formal proofs in mathematics~\cite{polu2020gptf,yang2023leandojo,hubert2026olympiad} and software verification~\cite{wu2024lemur,yang2025autoverus,first2023baldur}. Concurrent efforts also apply AI to compiled machine code~\cite{kaashoek2026machcsl,anthropic2026verification,zellic2026x86}, mostly for generic properties such as crash freedom or functional correctness. Because protocol security depends on domain-specific specifications, \AV combines AI-assisted specification authoring with autonomous proof search.

\subsection{Agent Workflows}
\label{sec:agent-workflow}

We wrote and reviewed specifications using a mix of Gemini~4 (Carbon and Neon) and Claude Opus~5.5 models, and generated proofs autonomously using Gemini~4 models. Specification reviewers checked each draft against its source papers and \libsignal's behavior for overly restrictive assumptions, weak conclusions, unconstrained free parameters and undocumented departures from prior definitions (Supplementary Section~\ref{app:spec-detail}).

During proof synthesis, an \emph{orchestrator} split the target theorem into subgoals and scheduled agents without editing Lean files. A set of \emph{proof workers} proved subgoals under \emph{team leads}, which managed worker attempts within each agent's context window and reported short summaries upward. An \emph{architect} maintained the file layout, an \emph{integrator} merged verified lemmas into shared files, removed duplicates and held sole commit access, and helper agents batched Lean builds and monitored memory. At most one worker edited any file at a time. Typical \libsignal campaigns ran 40--80 agents on one machine for 24--72 hours. A separate monitoring agent sat above the orchestrator as our interface to the team. Inspecting this agent's logs led to several workflow fixes, including shared status files for cross-agent coordination, pre-work refutation checks by team leads, splitting slow Lean modules when clean builds took hours, and requiring every new program invariant to carry a concrete reachability example so workers cannot close goals with vacuous assumptions.

Amendment proposals to the independent \emph{critic} were required to be small (typically a few lines in one definition) and backed by a Lean disproof, a failing execution or a code-level argument showing that a stronger invariant cannot suffice. Accepted amendments were logged on an audited branch for post-campaign review. For example, one symbolic security property originally excused a leaked message only when the handshake's first derived key was compromised, overlooking a second initial key derived alongside it. An accepted amendment updated the clause to cover both.
To verify completed proofs, the gatekeeper pinned a separate checkout to the
\texttt{git} commit hash of the last critic-accepted amendment (or the initial
human-approved commit when amendments were disabled or none occurred). Given
only file paths and theorem names, it ran Lean's official
\texttt{comparator}~\cite{comparator}
inside a read-only Linux sandbox. Comparator exports both baseline and solution
to check that every target statement and definition it depends on matches the
pinned commit (blocking silent edits), only Lean's three standard axioms are
used (blocking \texttt{sorry}, Lean's placeholder for an unproven claim, and
other unsafe shortcuts), and the proof replays from scratch in Lean's standalone
kernel (defeating bypasses of Lean's front end, with optional re-checking by an
independent Rust kernel). The gatekeeper does not judge the proofs itself;
it only runs \texttt{comparator} and relays the result to the
workers or to humans once the goal is complete. Afterward, we reran
\texttt{comparator} manually outside the agent loop.

\subsection{Setup for Verification}
\label{sec:interface}

We wrap the one-to-one session code of \texttt{libsignal-protocol} (v0.105.4, with \texttt{spqr} v1.6.0) in a small command-line program, \texttt{libsignal-cli}. Each run executes one of four commands for one party: \texttt{keygen} creates the party's keys, \texttt{init} starts a session from a prekey bundle, and \texttt{send} and \texttt{recv} encrypt and decrypt one message. Our end-to-end theorems cover all four commands starting from empty party directories.

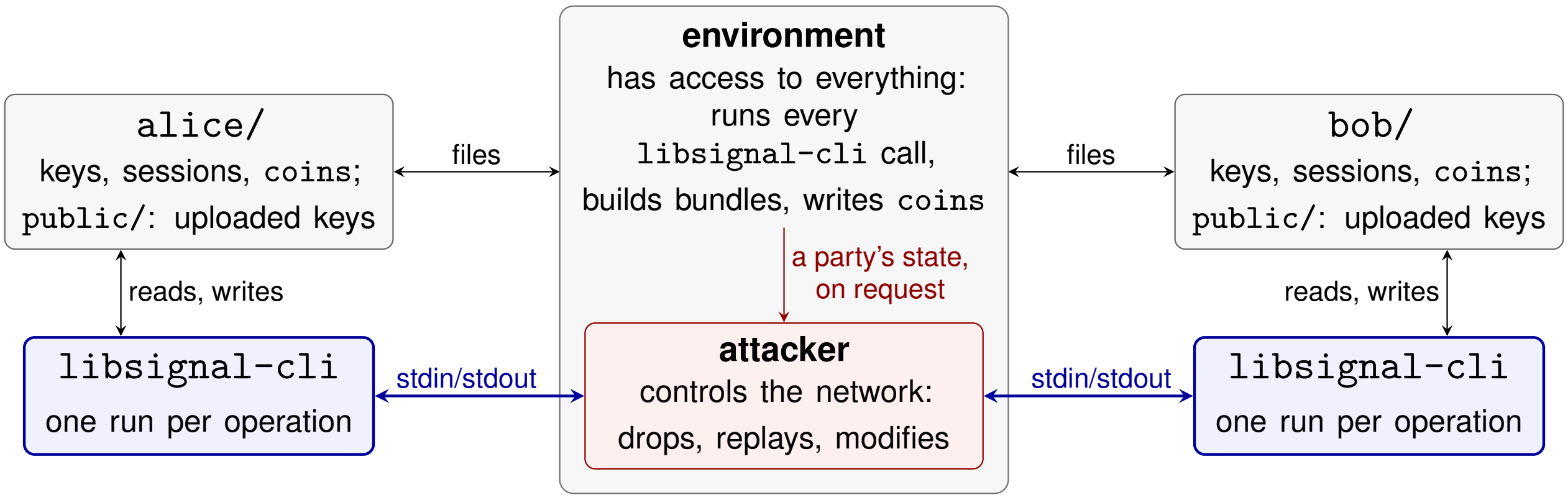
\begin{figure}[tbp]
\centering
{\renewcommand{\sfdefault}{phv}\sffamily%
\resizebox{\linewidth}{!}{%
\begin{tikzpicture}[>=stealth,
  every node/.style={align=center},
  dir/.style={draw=black!60, fill=gray!6, rounded corners=3pt,
    text width=3.7cm, minimum height=1.5cm, inner sep=4pt},
  proc/.style={draw=blue!60!black, fill=blue!6, thick, rounded corners=3pt,
    text width=3.3cm, minimum height=1.2cm, inner sep=4pt},
  lab/.style={font=\scriptsize, inner sep=2pt}]
  \node[dir] (adir) at (0,2.3)
    {\texttt{alice/}\\[2pt]\footnotesize keys, sessions, \texttt{coins};\\\texttt{public/}: uploaded keys};
  \node[proc] (aproc) at (0,0)
    {\texttt{libsignal-cli}\\[2pt]\footnotesize one run per operation};
  \node[dir] (bdir) at (12,2.3)
    {\texttt{bob/}\\[2pt]\footnotesize keys, sessions, \texttt{coins};\\\texttt{public/}: uploaded keys};
  \node[proc] (bproc) at (12,0)
    {\texttt{libsignal-cli}\\[2pt]\footnotesize one run per operation};
  \draw[draw=black!55, fill=black!3, rounded corners=4pt] (3.7,-1.0) rectangle (8.3,4.0);
  \node[text width=4.3cm] (game) at (6,2.85)
    {{\small\textbf{environment}}\\[1pt]\footnotesize has access to everything:\\
     runs every \texttt{libsignal-cli} call,\\builds bundles, writes \texttt{coins}};
  \node[draw=red!55!black, fill=red!6, rounded corners=3pt, text width=3.8cm,
    minimum height=1.45cm, inner sep=4pt] (att) at (6,0)
    {{\small\textbf{attacker}}\\[1pt]\footnotesize controls the network:\\drops, replays, modifies};
  \draw[<->] (adir.east) -- node[lab, above] {files} (3.7,2.3);
  \draw[<->] (bdir.west) -- node[lab, above] {files} (8.3,2.3);
  \draw[<->, thick, blue!60!black] (aproc.east) -- (att.west);
  \draw[<->, thick, blue!60!black] (bproc.west) -- (att.east);
  \node[lab, above, text=blue!60!black] at (2.745,0) {stdin/stdout};
  \node[lab, above, text=blue!60!black] at (9.255,0) {stdin/stdout};
  \draw[->, red!55!black] (game.south) -- node[lab, right] {a party's state,\\on request} (att.north);
  \draw[<->] ([xshift=-8mm]adir.south) -- node[lab, right] {reads, writes} ([xshift=-8mm]aproc.north);
  \draw[<->] ([xshift=8mm]bdir.south) -- node[lab, left] {reads, writes} ([xshift=8mm]bproc.north);
\end{tikzpicture}%
}}
\caption{\textbf{Command-line verification harness and environment.} Each party's state is a directory, and each operation is one run of the \texttt{libsignal-cli} executable in that directory. The environment has access to everything: it runs every call, plays the role of the Signal server by building prekey bundles from the parties' \texttt{public/} files, and writes the randomness of every run. The attacker, inside the environment, controls the network and gets a party's state when it asks to compromise it.}
\label{fig:cli-model}
\end{figure}

A party's directory (Figs.~\ref{fig:cli-model} and~\ref{fig:cli-state}) stores all persistent state in \libsignal's standard on-disk format, with the \texttt{public/} directory holding public keys uploaded to the Signal server. Each run depends only on its command line, standard input, directory files and a \texttt{coins} file supplying all randomness under a fixed clock. Exit code~0 saves updated files and writes a network message or plaintext to standard output; exit code~1 writes no files (matching Signal's mobile apps, which hold back disk writes until an operation succeeds); malformed command lines or oversized inputs exit with code~2. Between runs, the \emph{environment} (Fig.~\ref{fig:cli-model}) invokes commands, assembles prekey bundles from \texttt{public/} files, supplies \texttt{coins}, delivers or alters messages and may leak a party's directory. In our validation tests, shell scenarios (Fig.~\ref{fig:cli-script}) executed on our Lean Arm model (15.6~million instructions) matched the native executable byte for byte, including all session state.

\begin{figure}[tbp]
\centering
{\renewcommand{\sfdefault}{phv}\sffamily%
\begin{tikzpicture}[>=stealth,
  row/.style={anchor=base west, font=\footnotesize\ttfamily, inner sep=0pt},
  size/.style={anchor=base east, font=\footnotesize, inner sep=0pt},
  note/.style={anchor=base west, font=\footnotesize, inner sep=0pt, text=black!55},
  same/.style={text=black!55},
  new/.style={text=green!45!black},
  used/.style={text=red!70!black}]
  \node[anchor=base west, font=\small] at (0,0.6) {\textbf{Bob after} \texttt{keygen}};
  \node[row] at (0,0) {bob/};
  \draw[black!40] (0.12,-0.14) -- (0.12,-3.71);
  \foreach \i in {1,...,9} \draw[black!40] (0.12,-0.42*\i+0.07) -- (0.3,-0.42*\i+0.07);
  \node[row, same] at (0.4,-0.42) {identity-key-pair};
  \node[row]       at (0.4,-0.84) {identities/};
  \node[note]      at (2.6,-0.84) {(empty)};
  \node[row]       at (0.4,-1.26) {sessions/};
  \node[note]      at (2.6,-1.26) {(empty)};
  \node[row, same] at (0.4,-1.68) {signed-prekeys/1};
  \node[row]       at (0.4,-2.10) {one-time-prekeys/1};
  \node[size]      at (6.0,-2.10) {71 B};
  \node[row]       at (0.4,-2.52) {one-time-kyber-prekeys/2};
  \node[size]      at (6.0,-2.52) {4812 B};
  \node[row, same] at (0.4,-2.94) {last-resort-kyber-prekeys/1};
  \node[row, same] at (0.4,-3.36) {public/};
  \node[note]      at (1.9,-3.36) {(6 files: the keys Bob uploads)};
  \node[row, same] at (0.4,-3.78) {coins};
  \draw[->, thick] (6.25,-1.9) -- node[above, font=\scriptsize\ttfamily] {recv \$ALICE < m1} node[below, font=\scriptsize] {exit 0} (8.55,-1.9);
  \begin{scope}[xshift=8.8cm]
  \node[anchor=base west, font=\small] at (0,0.6) {\textbf{Bob after receiving} \texttt{m1}};
  \node[row] at (0,0) {bob/};
  \draw[black!40] (0.12,-0.14) -- (0.12,-3.71);
  \foreach \i in {1,...,9} \draw[black!40] (0.12,-0.42*\i+0.07) -- (0.3,-0.42*\i+0.07);
  \node[row, same] at (0.4,-0.42) {identity-key-pair};
  \node[row, new]  at (0.4,-0.84) {identities/<alice>};
  \node[size, new] at (6.0,-0.84) {33 B};
  \node[row, new]  at (0.4,-1.26) {sessions/<alice>.1};
  \node[size, new] at (6.0,-1.26) {639 B};
  \node[row, same] at (0.4,-1.68) {signed-prekeys/1};
  \node[row, used] at (0.4,-2.10) {one-time-prekeys/1};
  \node[size, used] at (6.0,-2.10) {0 B};
  \node[row, used] at (0.4,-2.52) {one-time-kyber-prekeys/2};
  \node[size, used] at (6.0,-2.52) {0 B};
  \node[row, same] at (0.4,-2.94) {last-resort-kyber-prekeys/1};
  \node[row, same] at (0.4,-3.36) {public/};
  \node[note]      at (1.9,-3.36) {(unchanged)};
  \node[row, same] at (0.4,-3.78) {coins};
  \node[anchor=base west, font=\footnotesize] at (0,-4.45)
    {$\circlearrowleft$ \texttt{recv} of \texttt{m1} again: exit 1, no file written};
  \end{scope}
\end{tikzpicture}}
\caption{\textbf{Example state-directory transition.} Bob's directory before and after he receives Alice's first message \texttt{m1} (abridged; sizes from a real run). The successful \texttt{recv} stores Alice's identity key and the new session (green) and empties the two one-time prekeys that \texttt{m1} used (red): files are emptied rather than deleted. Every other file is unchanged. Delivering \texttt{m1} a second time is rejected and writes no file.}
\label{fig:cli-state}
\end{figure}
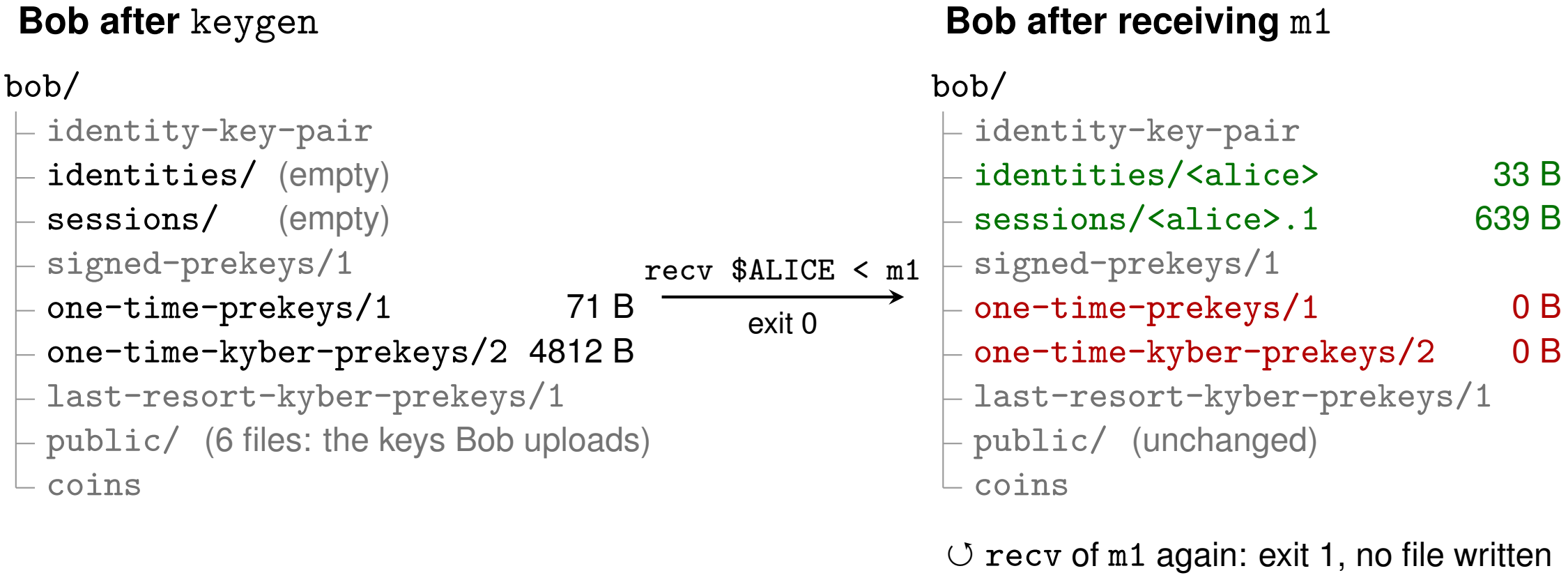

\begin{figure}[tbp]
\centering
\lstdefinestyle{signalcli}{basicstyle=\ttfamily\scriptsize,
  alsoletter={-}, keywords={libsignal-cli,keygen,init,send,recv}, keywordstyle=\color{blue!60!black},
  morecomment=[l]\#, commentstyle=\color{black!55},
  morestring=[b]", stringstyle=\color{red!55!black}, showstringspaces=false,
  escapeinside={(*}{*)}}
\begin{lstlisting}[style=signalcli]
ALICE=8a6f1c2e-3b4d-4e5f-9a0b-1c2d3e4f5a6b.1  BOB=5d3e2f10-7a8b-4c9d-8e0f-a1b2c3d4e5f6.1
run()    { head -c 16384 /dev/urandom > $1/coins; (cd $1 && libsignal-cli "${@:2}"); }
bundle() { mkdir $2; cp $1/public/(*$\langle$\textrm{\textit{identity key, one prekey of each kind}}$\rangle$*) $2/; }
mkdir alice bob
run bob keygen $BOB 1                            # Bob's keys; public halves in bob/public/
run alice keygen $ALICE 0
bundle bob bob_public_bundle                     # play the server
run alice init $BOB ../bob_public_bundle         # PQXDH
printf "Hi Bob!" | run alice send $BOB > m1      # m1: a PreKeySignalMessage
run bob recv $ALICE < m1                         # prints Hi Bob!
printf "Hi Alice!" | run bob send $ALICE > r1    # r1: a SignalMessage
run alice recv $BOB < r1                         # prints Hi Alice!
run bob recv $ALICE < m1; echo $?                # replay: prints 1; no file written
\end{lstlisting}
\caption{\textbf{Replayable shell scenario for \texttt{libsignal-cli}.} A typical scenario as a \texttt{bash} script, which plays both the environment and the attacker. \texttt{run} writes fresh \texttt{coins} into a party's directory and runs \texttt{libsignal-cli} there; \texttt{bundle} plays Signal's server, copying a party's public identity key and one public prekey of each kind into a new directory.}
\label{fig:cli-script}
\end{figure}

We produce machine code by compiling \texttt{libsignal-cli} and unmodified \libsignal Rust packages with the standard Rust compiler (\texttt{rustc}~1.98.1), statically linked against the standard Rust library and the single-threaded \texttt{musl} C library for 64-bit Arm (AArch64) Linux using the standard LLVM linker. The resulting Linux Executable and Linkable Format (ELF) binary is 1{,}523{,}448~bytes (about 985~KB of executable code, or 246{,}000 instructions), with no stubs, replaced instructions or pre-patched memory. Proofs cover every executed instruction from startup to normal exit or crash abort, including the dynamic memory allocator, Rust standard-library routines, runtime abort paths, all cryptographic primitives (Curve25519/X25519/XEdDSA, Kyber1024, ML-KEM-768, AES-256-CBC, SHA-256/512, HKDF and HMAC), PQXDH, Triple Ratchet, SPQR and Protocol Buffers encoders and decoders. Our standalone Lean specifications of ML-KEM-768 and Kyber1024 are cross-checked against 70 NIST validation test vectors and 10 Kyber round-3 known-answer test vectors. Signal's Android and iOS apps execute the same Rust code on 64-bit Arm; our theorems transfer provided their compiler flags, linking and operating system preserve protocol behavior.

The machine-code semantics models a single-threaded, statically linked AArch64 Linux process in 14{,}996 code lines of Lean (104 base, single-instruction, multiple-data (SIMD) and floating-point instruction forms, 115 instruction forms for Arm's Scalable Vector Extension (SVE/SVE2) and 32 Linux system calls; Supplementary Section~\ref{app:aarch64}). A machine state holds general-purpose, SIMD/floating-point and SVE registers, the program counter, condition flags, byte-addressed memory with per-page read/write/execute permissions, and the files in the current directory. Because code and data share one address space, writes to executable memory, unmapped accesses and permission errors halt the run as faults and are ruled out by any proof of normal termination. An ELF loader parses the executable bytes, maps its segments and initializes the stack, and instruction decoding and effects follow Arm's machine-readable Architecture Specification Language (ASL)~\cite{arm2026a64isa,arm2026arm,reid2016trustworthy}. Threads, user-installed signal handlers, kernel-mapped helper pages (the vDSO), dynamic linking and files outside the current directory are not modeled. We validated instruction execution in lockstep against the Unicorn emulator (derived from the standard QEMU emulator) and Arm's Sail v9.4-A reference model~\cite{armstrong2019sail}, and tested the loader and system-call model against QEMU (\texttt{qemu-aarch64}).

\subsection{Proof Tools}

We scale up proof synthesis using \texttt{ProofLib}, an untrusted Lean library of deterministic, rule-based proof tools (about 800{,}000 lines across 658 files, including tests) that prover agents invoke on compiled Arm code. The library is isolated from the trusted Arm model by package boundaries and dependency checks. Prover agents use \texttt{ProofLib} by invoking \emph{tactics}---automated commands that carry out proof steps in Lean. It combines four layers: (1) a byte-level separation logic~\cite{reynolds2002separation} 
that isolates the memory each function modifies, enabling reusable, position-independent summaries of compiled functions that link into the final executable; (2) symbolic execution~\cite{king1976symbolic,lnsym} tactics that trace system calls and low-level routines directly over compiled machine code; (3) a verified decompiler that translates compiled functions into a simpler typed form whose equivalence is checked by Lean's kernel; and (4) bit-level, arithmetic and byte-array solvers that turn outputs from the Boolean satisfiability solver CaDiCaL~\cite{pollitt2026cadical} and a custom proof-producing satisfiability-modulo-theories solver~\cite{de2011satisfiability} written in Rust
into proof certificates checked by Lean's kernel, so no axioms are added to the trusted base.

Like the proofs themselves, \texttt{ProofLib} was developed iteratively with coding agents under human architectural direction rather than engineered once up front. It grew organically at first as agents extracted repeated reasoning steps from early \libsignal proofs into this separation logic. Once the first \libsignal proofs were working, we discarded that prototype and ran a clean-slate rewrite in which agents explored competing designs in parallel without porting earlier proofs. One approach that directly executed instruction blocks inside Lean's kernel ran out of memory and was abandoned. We adopted a hybrid design combining a custom core with the logical foundations of the Iris separation-logic framework~\cite{jung2018iris} (via \texttt{iris-lean}~\cite{demedeiros2026irislean}), while replacing its slower proof engine. The rewrite shrank the core library by roughly 60\% and cut proof-generation token usage on benchmark proofs compared with a purely custom design. Adding verified decompilation~\cite{myreen2008machine}, a deterministic proof engine and a uniform function-call interface more than halved the length of individual function proofs. Subsequent releases split out an architecture-neutral core and added fast-execution tactics and expanded solvers used during proof compression; together with decompilation, symbolic execution and tests, the pinned library totals roughly 800{,}000 lines.

Because agents write the proof scripts, we tested tactic syntax directly on agents. Generalizing the engine's memory rules replaced several specialized memory tactics with ordinary library lemmas. In blind comparisons of candidate syntaxes, moving from the terse symbolic tactic notation of Iris~\cite{krebbers2017ipm} (originally built for the Rocq/Coq proof assistant~\cite{rocqprover}) to an explicit, English-like command syntax cut syntax and semantic errors by roughly an order of magnitude and reduced both agent interaction turns and runtime, even though the scripts were longer. The terse notation had triggered Rocq-specific habits from the models' pretraining data. Human review remained necessary alongside automated benchmarks: reviewers shifted the optimization metric from line count to output tokens, insisted on full-program proofs over small pilots, and caught proof-compression patches in which agents gamed line counts by joining commands onto single lines with semicolons. \texttt{ProofLib} remains under active development beyond the version used here.

\subsection{Machine-Code Guarantees}
\label{sec:binary-guarantees}

Both security proofs rest on shared machine-code correctness theorems proved directly on the compiled \texttt{libsignal-cli} executable (pinned by its SHA-256 hash) loaded into unmodified memory. The only metadata read from the executable's symbol table are the addresses of six rejection-sampling loops in the post-quantum polynomial sampler \texttt{SampleNTT} (in \texttt{libcrux}): five for \texttt{init}/\texttt{send}/\texttt{recv} and one for \texttt{keygen}. For every \texttt{keygen}, \texttt{init}, \texttt{send} and \texttt{recv} call within stated input limits, the executable matches our byte-level Lean model of \libsignal: it exits~0 with the model's output and state on acceptance, exits~1 with unchanged files on rejection, exits~2 on oversized inputs, and aborts cleanly only where the model expects a Rust panic. Outside those six rejection loops, it never crashes unexpectedly or loops forever.

Termination holds within a 1-GiB memory budget (beyond loaded program code) and an 8-MiB call stack; the only excluded inputs are pathological seeds for which the lattice rejection sampler never finishes drawing 256 polynomial coefficients below Kyber/ML-KEM's modulus~3329 (probability~0 for an idealized hash stream). Heap exhaustion is ruled out directly by verifying the memory allocator's bounds using the invariant that a session record stays below 1.2~MB regardless of message count, so neither refinement nor the security theorems carry an out-of-memory excuse. Each run starts as a fresh process with standard streams open, an empty environment, default signal settings, a fixed clock and fixed Linux startup parameters that turn on standard Arm hardware instructions for encryption, hashing and atomic operations while routing all randomness through \texttt{coins}.

\subsection{Computational Proofs: Additional Details}
\label{sec:comp}

Our computational proof links the byte-level Lean model of \libsignal to the compiled executable via probabilistic coupling (matching random choices between the two; Fig.~\ref{fig:compoverview}).

\paragraph{The security game.} The \emph{handshake oracles} (commands exposed to the attacker) follow the PQXDH key-secrecy game of Fiedler and G\"unther~\cite{fg24}: the attacker may register honest and adversarial parties, cause them to generate prekeys or initiate and accept sessions, steal identity keys, and reveal session keys. The \emph{ratchet oracles} follow the secure-messaging game of Alwen, Coretti and Dodis~\cite{alwen2019doubleratchet}: the attacker may send and deliver messages, issue challenge plaintexts, inject forgeries and steal ratchet state. A \emph{promote} oracle turns a completed handshake into an active messaging session: it checks that the handshake used keys published by an honest responder and has not already been promoted with the same single-use initiator key, then initializes the Triple Ratchet and SPQR for both parties with the real session key. Because \libsignal reuses the responder's published signed prekey as its first ratchet key, promoting also marks that prekey as revealed to the handshake game. As in Alwen, Coretti and Dodis~\cite{alwen2019doubleratchet}, trivial wins are excluded. We write $\advB(A)$ for attacker $A$'s advantage in the executable game, parameterized by explicit party, prekey, session and query budgets (Supplementary Section~\ref{app:game}).

\paragraph{Word-RAM cost model.} Our theorems quantify over explicit programs for a simple register-and-memory computer (an oracle word-RAM machine with $w$-bit words) equipped with instructions for drawing random coins and querying the game. Quantifying over arbitrary Lean functions would make resource limits vacuous, and putting a custom reduction language inside the theorem statement would enlarge the trusted base. We assign each arithmetic, memory or branch instruction a cost of 1~step, and packing or unpacking a $b$-bit query across $w$-bit words a cost of $\lceil b/w \rceil$ steps. A program's \emph{description size} $D$ (its bit-encoded instructions plus default output) bounds precomputed data hardwired into the attacker and rules out giant lookup tables. Each theorem quantifies over attackers having step budget $T_A$, description budget $D_A$, query budgets and an oracle-query bit-length bound $n$, and bounds $\advB(A)$ directly by the standalone probabilities $\mathsf{InSec}_X$ of comparably bounded attackers breaking individual cryptographic building blocks, plus statistical error terms. All security reductions live inside untrusted proofs as compilers that translate any protocol attacker into a concrete word-RAM attacker against an underlying primitive (Supplementary Section~\ref{app:reductions}).

\mpara{Main computational theorem}{sec:comp-thms} \libsignal's handshake reuses each party's Curve25519 secret key for both key exchange (X25519) and digital signatures (XEdDSA~\cite{perrin2016xeddsa}) and derives the session key with HKDF~\cite{rfc5869}. The game runs this handshake on the compiled executable starting from empty directories via \texttt{libsignal-cli keygen}. Clause~2 below replaces HKDF with an idealized random function, or random oracle~\cite{bellare1993random}.

\begin{theorem}[Executable computational security, simplified]\label{thm:main}
Consider any setup generated from empty directories via \texttt{libsignal-cli keygen}, with at most $2^{32}$ parties, $\Nspk \le 2^{32}$ signed prekeys, $\Nsend \le 2^{32}$ handshakes, one signed-prekey bundle and at most 100 one-time prekeys per party, $\qst$ promoted sessions, ratchet query budgets $q_k$ satisfying $2(q_k+1)+25002<2^{32}$, a cap $q_{\mathrm{ep}}$ on ratchet epochs (Diffie--Hellman turns), and plaintext length $\ell<10^6$~bytes. Instantiate the executable with its concrete Curve25519/XEdDSA and round-3 Kyber1024 routines. Assume Kyber1024's per-target public-key collision bound ($\le 2^{-255}$) and a decryption-noise margin $\eps$ (the gap between Kyber1024's true decryption-failure rate and $2^{-112}$), and set $\delta_{\mathrm{kem}} = \eps + 2^{-112}$. Then for every word width $w\in[64,192]$, oracle-query bit-length bound $n\ge 2^{16}$, step budget $T_A$ and description budget $D_A$ within the machine's addressable memory, and every word-RAM attacker $A$ within $(w,n,T_A,D_A)$ and the query budgets:
\begin{enumerate}[leftmargin=1.6em]
\item \emph{Bound without random oracles.}
  \[
  \begin{aligned}
    \advB(A) \;\le\;& 2\,\mathsf{InSec}_{\KI,\mathrm{real}}(T_{\KI}, D_B)
      \;+\; \sum_{k<\qst}\mathsf{Sess}_k(T_{\mathrm{sess}}, D_{\mathrm{sess}}) \\
    &+\; 2\,\Nsend\Nspk\,\delta_{\mathrm{kem}}
      \;+\; 2\,\eps_{\mathrm{mlkem}}(A)
      \;+\; 2\,\eps_{\mathrm{ntt}}(A),
  \end{aligned}
  \]
  where $\mathsf{InSec}_{\KI,\mathrm{real}}$ is the attacker's advantage against the standalone handshake with real HKDF at $(T_{\KI}, D_B = 2^{10}D_A + 2^{29})$, $\mathsf{Sess}_k$ combines the breaking probabilities of eight session primitives at $(T_{\mathrm{sess}}, D_{\mathrm{sess}} = 2^{10}D_A + 2^{33})$ with statistical terms dominated per session by the 8-byte message-authentication-code (MAC) forgery bound $(92\,q_{\mathrm{ep}}+96)\,q_k\,2^{-64}$, $\eps_{\mathrm{mlkem}}(A)$ is the ML-KEM-768 decryption-failure probability in the game, and $\eps_{\mathrm{ntt}}(A)$ is the probability of hitting a non-terminating lattice-sampling seed.
\item \emph{Random-oracle handshake.} If $n\le 2^{20}$ and the handshake HKDF matches an idealized random function within error $\eps_{\mathrm{ro}}$ over $(T_{\KI}, D_B)$ word-RAM attackers, Clause~1 holds with $\mathsf{InSec}_{\KI,\mathrm{real}}(T_{\KI}, D_B)$ replaced by $\beta_{\KI}(T_{\mathrm{prim}}, D_{\mathrm{prim}}) + \Nsend\Nspk\,\delta_{\mathrm{kem}} + \eps_{\mathrm{ro}}$, where $\beta_{\KI}$ bounds the handshake using XEdDSA signature unforgeability, Kyber1024 collision resistance and X25519 Gap Diffie--Hellman ($D_{\mathrm{prim}} = 2^{10}D_A + 2^{31}$).
\end{enumerate}
\end{theorem}

\noindent Here $T_{\KI}$, $T_{\mathrm{sess}}$ and $T_{\mathrm{prim}}$ add explicit polynomial simulation overhead to $T_A$. Supplementary Sections~\ref{app:main} and~\ref{app:comp-detail} state Theorem~\ref{thm:main} in full and explain every term. As a concrete non-vacuity check and a target for bug injection, we also prove two $T_A = 2^{64}$ benchmark corollaries instantiating Clauses~1 and~2 across 1{,}024 parties, 1{,}024 handshake queries and 16 promoted sessions ($D_A = 2^{32}$, $w = 128$, $\ell \le 1{,}024$). Under standard numerical hardness margins, both prove clean process behavior and attacker advantage at most~$1/4$ (summed bound about $2^{-17.95}$). A companion post-quantum harvest-now, decrypt-later (HNDL) theorem on the same executable gives the attacker all classical X25519 secret keys, uses no random oracle and makes no hardness assumptions about classical Diffie--Hellman, signatures or ratchet key agreement; it reduces handshake and pre-compromise secrecy directly to Kyber1024 security, HKDF pseudorandomness and the seven remaining symmetric session primitives (plus lattice decryption-failure and rejection-sampling terms). The proof decomposes into Supplementary Lemmas~\ref{lem:pqxdh} (PQXDH), \ref{lem:session} (single session), \ref{lem:comp} (composition) and~\ref{lem:refine} (refinement), plus a bound on Kyber1024 decryption failures. The executable-to-model coupling breaks only on an honest Kyber1024 decryption failure ($\delta_{\mathrm{kem}}$) or a non-terminating lattice-sampling seed ($2\,\eps_{\mathrm{ntt}}(A)$), while ML-KEM-768 failures in SPQR are counted once across the whole game ($2\,\eps_{\mathrm{mlkem}}(A)$).

\mpara{Assumptions and idealizations}{sec:assm} Because \libsignal reuses each party's long-term Curve25519 secret key for both X25519 and XEdDSA, we use two \emph{joint-security} assumptions~\cite{degabriele2012joint,thormarker2021ed25519}: XEdDSA unforgeability even when the attacker can check Diffie--Hellman tuples via a decision oracle, and Gap Diffie--Hellman---computing Diffie--Hellman secrets despite such a decision oracle---even with a signing oracle on one challenge key. Outside the trusted base, we prove in Lean that both reduce to standard Gap Diffie--Hellman when SHA-512 is modeled as a random oracle (Supplementary Section~\ref{app:xeddsa-rom}), but Theorem~\ref{thm:main} keeps the joint assumptions to avoid loosening the bound. Only Clause~2 idealizes a key derivation (handshake HKDF). Because Theorem~\ref{thm:main} instantiates concrete Curve25519/XEdDSA and round-3 Kyber1024 routines, almost all generic algebraic and well-formedness premises of our proof framework are proved in Lean (Supplementary Section~\ref{app:assm}). The only remaining assumptions, alongside the process parameters above, are $\ell < 10^6$, the Kyber1024 public-key collision bound ($\le 2^{-255}$) and the decryption-noise margin~$\eps$.

\mpara{Limitations}{sec:limitations} The classical assumptions made in Theorem~\ref{thm:main} do not hold against a quantum attacker. Our companion HNDL theorems model attackers that break Diffie--Hellman rather than general quantum attackers that query primitives in superposition, but neither model proves post-quantum healing for SPQR. The game also restricts the attacker beyond prior protocol-level analyses~\cite{alwen2019doubleratchet,fg24}: it cannot inject its own PQXDH initial message to the responder of a session that is later promoted, and the main theorem omits privacy of the initial message and responder authentication for unpromoted handshakes (proved separately at the PQXDH level). State theft is disallowed while an uncompromised message is in transit (as in ref.~\cite{alwen2019doubleratchet}) and before the initiator reaches epoch~10, because \libsignal keeps keys from up to five prior receiving chains to decrypt out-of-order messages. Each promotion starts one session, messages have fixed length, multi-device state and archived sessions are excluded, and identity keys are trusted on first use. The per-session 8-byte MAC forgery term scales as $(92\,q_{\mathrm{ep}} + 96)\,q_k\,2^{-64}$ and sums across promoted sessions (about $2^{-17.47}$ for $2^{20}$ sessions of 1{,}024 messages and epochs, and approaches~1 near $q_k \approx 4.5\times 10^8$ when $q_{\mathrm{ep}}=q_k$). Because our word-RAM machine omits indirect jumps and a call stack, compiling reductions expands each oracle call site in place, scaling $D_A$ by $2^{10}$ (plus up to $2^{33}$ fixed bits) and restricting the word size to $w\in[64,192]$ ($n\le 2^{20}$ in Clause~2). Supplementary Section~\ref{app:limitations} lists remaining restrictions.

\subsection{Symbolic Proofs: Additional Details}
\label{sec:sym}

Our symbolic proof (Fig.~\ref{fig:symoverview}) connects an idealized protocol model in DyLean~\cite{wallez2026dylean} directly to the compiled executable in five steps (matching the circled numbers in Fig.~\ref{fig:symoverview}). The model, its security properties and the event layer are trusted; all proofs are checked by Lean (Supplementary Section~\ref{app:sym}).

\mpara{Symbolic model and theorems}{sec:model} In step~(1), as in ProVerif~\cite{blanchet2016proverif} and Tamarin~\cite{meier2013tamarin}, we model PQXDH combined with the Triple Ratchet as a state-transition system controlled by an idealized (Dolev--Yao) network attacker that can apply cryptographic operations only through their algebraic rules. Combining Bhargavan et al.~\cite{bhargavan2024pqxdh} and Cheval, Jacomme and Richards~\cite{cheval2026doubleratchet}, the model supports unboundedly many sessions, compromises of long-term keys, prekeys or session state, and breaks of classical Diffie--Hellman or post-quantum key encapsulation. It also models \libsignal's concrete details, including non-standard X25519 key encodings, rejection of weak curve points and binding of post-quantum public keys into shared secrets. In step~(2), we prove ten model-level security theorems (Table~\ref{tab:theorems}) along with sanity checks confirming their premises can be satisfied.

\mpara{Refinement}{sec:refinement} In step~(3), a thin trusted event layer records executions of \texttt{libsignal-cli} along with between-run attacker leaks, primitive breaks and secret-key recoveries after a break as \emph{machine-code traces} (Supplementary Table~\ref{tab:events}). Following Arquint et al.~\cite{arquint2023sound}, a trusted translation function~$\gamma$ maps each symbolic expression to concrete bytes using \libsignal's wire formats and an arbitrary interpretation~$\mathcal{I}$ of the cryptographic primitives that obeys their algebraic and length laws; bytes are never mapped back to symbols. A reachable model trace \emph{explains} a machine-code trace when its events match one to one with equal byte fields under $\gamma$. In step~(4), we prove trace correspondence \emph{up to collisions}: every machine-code trace is either explained by a model trace, or has an explained prefix after which the next step forces two distinct symbolic expressions to share the same bytes (tightly constrained in Supplementary Sections~\ref{app:sym-gamma}--\ref{app:sym-collision}; bounding collision probability is a computational question outside the symbolic model).

\mpara{Main symbolic theorem}{sec:sym-main} Let $Q(\mathit{ms},K)$ be the conjunction of the security properties in Table~\ref{tab:theorems} on model trace $\mathit{ms}$ with attacker knowledge $K$, and let $\mathrm{Expl}(\tau)$ be the set of pairs $(g,\mathit{ms})$ of concrete byte assignments $g$ for fresh random values and an explaining model trace $\mathit{ms}$ for machine-code trace $\tau$.

\begin{theorem}[Executable symbolic security]\label{thm:sym}
The executable's concrete cryptographic routines admit a valid symbolic
interpretation, and the SHA-256-pinned \texttt{libsignal-cli} executable parses
and halts cleanly on every valid run outside non-terminating lattice-sampling
seeds. Moreover, for every interpretation $\mathcal{I}$ of the cryptographic
symbols that obeys their algebraic and length laws and agrees with the executable's real
primitives, letting $S = \mathsf{realOpaqueSem}(\mathcal{I})$, and every
two-party setup $r$ starting from empty directories (initiator Alice and
responder Bob generating their keys via \texttt{libsignal-cli keygen} and
pinning each other's public identity key),
\[
\begin{aligned}
  &\forall \tau \in \mathrm{Traces}_{\mathcal{I}}(r) \text{ with fresh coins}:\\
  &\qquad \bigl(\mathrm{Expl}(\tau) \neq \emptyset \;\wedge\; \mathrm{Safe}(\tau)\bigr) \\
  &\quad\vee\; \bigl(\exists\, \tau_1, e, \tau_2.\; \tau = \tau_1\, e\, \tau_2 \;\wedge\;
    \mathrm{Collision}_{\mathcal{I},S}(\tau_1, e) \;\wedge\; \mathrm{Safe}(\tau_1)\bigr),
\end{aligned}
\]
where
\[
  \mathrm{Safe}(\tau) \;:=\; \forall (g, \mathit{ms}) \in \mathrm{Expl}(\tau).\;
  Q(\mathit{ms}, K_{\mathit{ms}}).
\]
\end{theorem}

Here $S$ evaluates operations whose algebraic structure is left unmodeled---SPQR, XEdDSA and Kyber1024 public keys---$\mathrm{Traces}_{\mathcal{I}}(r)$ is the set of machine-code traces from setup~$r$, and $K_{\mathit{ms}}$ is the attacker's knowledge drawn solely from observing the execution. \emph{Fresh coins} requires random secrets from \texttt{keygen} and later runs never to repeat after Curve25519 key clamping, which leaves 251 random bits and gives a collision probability of about $k^2/2^{251}$ over $k$ draws. In step~(5), refinement preservation carries the model-level theorems over to every collision-free executable trace because the machine-code attacker observes no more than the model attacker (Supplementary Section~\ref{app:sym-pres}).

\mpara{Limitations}{sec:sym-limitations} Symbolic proofs treat cryptographic primitives as idealized symbols and excuse byte collisions without bounding their probability. The executable theorem covers a narrower scenario than the model (Supplementary Section~\ref{app:sym-scope}): pre-pinned authentic identity keys, two honest parties with fixed roles (device identifiers $1\text{--}127$), up to 100 one-time X25519 and one-time Kyber1024 prekeys, bounded input sizes and send counts, and termination outside non-terminating lattice-sampling seeds. Leaks expose only long-term, prekey and current session keys; side channels are out of scope. Exact replays of an initial handshake message count as the same session, leaving open the replay-based forward-secrecy issue noted by Cheval et al.~\cite{cheval2026doubleratchet}. In addition, the model conservatively lets the attacker choose SPQR keys, so post-quantum healing is not established.

\subsection{Trusted Computing Base}
\label{sec:tcb}

Trusting our results reduces to auditing the theorem statements and every definition they depend on, since Lean's kernel checks \texttt{ProofLib} and all generated proofs. Both models trust (a)~the 64-bit Arm/Linux semantics (base AArch64, SIMD/floating-point and SVE/SVE2 instructions and 32 Linux system calls in 14{,}996 code lines), (b)~the standalone Lean specifications of the cryptographic primitives and their assumed properties, and (c)~the six symbol-table entries locating the post-quantum lattice rejection loops. The computational theorems also trust the word-RAM attacker model, the security game, the hardness assumptions and bound, the PQXDH and SPQR specifications, and the random-oracle idealization used in the second version of Theorem~\ref{thm:main}. The symbolic theorem also trusts the DyLean protocol model and security properties, the event layer, the term-to-byte translation, the refinement statement with its byte-collision clause, and the environment restrictions. Reproducible build scripts (Supplementary Section~\ref{app:limitations}) and the Lean kernel~\cite{carneiro2019lean,carneiro2024lean4lean,nanoda} are also trusted; \texttt{ProofLib}, all proofs and the Rust compiler are untrusted.

We separate the Signal-specific trusted base from the reusable AArch64/Linux semantics. Counting non-blank, non-comment lines in definitions that our end-to-end security theorems depend on (directly or indirectly, excluding proofs), there are 14{,}692 lines of Signal-specific specifications (Fig.~\ref{fig:anatomy}) and 13{,}502 lines of the shared Arm/Linux semantics (14{,}996 lines across the full imported semantics files). Of those 13{,}502 lines, 5{,}310 cover SVE/SVE2 vector support and optional trace-logging definitions that our executable and theorems do not use, leaving 8{,}192 lines of core semantics. Our initial proofs rested on about 18{,}000 specification lines and 8{,}000 semantics lines, plus trusted stubs for unverified routines that have since been removed (full breakdown in Supplementary Section~\ref{app:aarch64}). Dependency checks confirm that no generated files, proof scripts or reduction-compiler code enter the trusted base.

\subsection{Bug-Finding: Additional Details}
\label{sec:bug-injection}

Each buggy executable was built from patched \libsignal v0.105.4 sources using the same linker recipe and pinned by its SHA-256 hash. The four historical bugs revert upstream commits \href{https://github.com/signalapp/libsignal/commit/cd361186fba60c83186262d91b03af608fb8c7c3}{\texttt{cd36118}} (weak-state~\cite[\S3.2.1]{cheval2026doubleratchet}), \href{https://github.com/signalapp/libsignal/commit/5293caa6cad81566b80f3c3731857bedaa78737b}{\texttt{5293caa}} (small-subgroup~\cite[\S3.2.2]{cheval2026doubleratchet}), \href{https://github.com/signalapp/libsignal/commit/98794de745091d678d2d1e72988eda3903e73e90}{\texttt{98794de7}} (wrong-receiver identity-confusion) and \href{https://github.com/signalapp/libsignal/commit/81afdfe2fa581edf74b1f7bc4e477d938071b613}{\texttt{81afdfe2}} (wrong-sender identity-confusion~\cite{blanchet2026cv2fstar}). A complete breakdown of all 46 independently written realistic bugs appears in Table~\ref{tab:natural-mutants}.

For the computational specification, we evaluate bugs against our concrete $T_A = 2^{64}$ security benchmark at three levels: single-trace deviations from the protocol model, single-trace violations of clean process behavior, and full game-advantage attacks achieving advantage above~$1/4$. Across all 42 in-scope compiled buggy executables (all 4 historical, all 17 synthetic and 21 realistic), we proved machine-code refinement disproofs directly on each buggy executable with no unproven gaps and only standard axioms. On the skipped-authentication executable, we also proved a full game-advantage break: an explicit 128-bit word-RAM attacker submits forged messages that exploit AES-CBC padding to achieve advantage at least $37/64 - 3/2^{250} > 1/4$ directly on the buggy executable, which refutes both benchmark clauses under their hardness assumptions.

For the symbolic specification, all 33 in-scope bugs (4 historical, 17 synthetic and 12 realistic) have complete Lean disproofs of Theorem~\ref{thm:sym} directly on each buggy executable. Each disproof has two halves: a model-level proof (with a kernel-checked witness that the attack setup is reachable) showing that no valid model trace explains the execution or excuses it as a byte collision, and a machine-code proof that steps through the buggy executable's Arm instructions across the attack inside Lean's kernel. One process-boundary bug refutes clean termination directly by leaking secrets to standard output before aborting.

\subsection*{Data availability}
No datasets were generated or analysed in this study. The compiled \texttt{libsignal-cli} executables (original and bug-injected) are included, with their SHA-256 hashes, in the code repository listed under Code availability.

\subsection*{Code availability}
Our Lean specifications and proofs are available at \url{https://github.com/google-deepmind/code-verification}.

\subsection*{Acknowledgements}
We thank Eric Wieser for help with open-sourcing our code, Owen Jones for program management support, and Mart\'in Abadi, Christopher Henson, Katerina Hristova, Henryk Michalewski, Jonathan Protzenko and George Tsoukalas for helpful discussions. We thank Signal's Rolfe Schmidt, Michael Rosenberg, and Ehren Kret for their feedback on our methodology. We also thank Tulsee Doshi, Four Flynn, Kate Olszewska, Alicia Huang, Andy Liu, Benoit Schillings, Raluca Ada Popa, Melvin Johnson, Koray Kavukcuoglu, Demis Hassabis, and Sundar Pichai for their support of the project.

\subsection*{Author contributions}

T.C. and A.K. designed the program semantics and proof-automation library used in \AV; A.F. and T.C. developed the Lean proof skills.
A.F. and C.S. developed the symbolic proofs. S.C., A.K., S.S., K.S. and J.K. developed the computational proofs. 
S.S., J.K. and K.S. reviewed the specifications. C.S., A.K., S.S., and S.C. conducted the bug-finding evaluations. S.C., A.F., C.S., J.K., T.C., K.S., and P.K. wrote the manuscript and prepared the figures. S.C. led the project with technical and strategic guidance from P.K.

\clearpage
\setcounter{secnumdepth}{2}
\setcounter{section}{0}
\setcounter{subsection}{0}
\setcounter{figure}{0}
\setcounter{table}{0}
\renewcommand{\thesection}{S\arabic{section}}
\renewcommand{\theHsection}{S\arabic{section}}
\renewcommand{\thefigure}{S\arabic{figure}}
\renewcommand{\theHfigure}{S\arabic{figure}}
\renewcommand{\thetable}{S\arabic{table}}
\renewcommand{\theHtable}{S\arabic{table}}
\captionsetup[figure]{name=Supplementary Fig.}
\captionsetup[table]{name=Supplementary Table}
\renewcommand{\contentsname}{Supplementary Contents}

\begin{center}
  {\LARGE\bfseries Supplementary Information}\\[0.45em]
  {\large Formally Verifying Signal's Security at the Machine-Code Level}
\end{center}
\vspace{0.6em}

\noindent
This Supplementary Information provides the full formal definitions, proof decompositions and technical details omitted from the main text and Methods. Supplementary Table~\ref{tab:what-we-prove} compares our computational and symbolic results side by side.

\begin{table}[tbp]
\centering\footnotesize
\renewcommand{\arraystretch}{1.15}
\newcolumntype{Y}{>{\raggedright\arraybackslash}X}
\begin{tabularx}{\linewidth}{@{}>{\bfseries\raggedright}p{0.15\linewidth}YY@{}}
\toprule
& \textbf{Computational model}
& \textbf{Symbolic model} \\
\midrule
Attacker
& Active network attacker controlling message scheduling and compromise of long-term keys, prekeys and session state; modeled as an oracle word-RAM program with explicit step ($T_A$), description ($D_A$) and query budgets. A companion harvest-now, decrypt-later (HNDL) theorem also hands the attacker all classical Curve25519 secrets.
& Active Dolev--Yao network attacker with unbounded symbolic computation; can compromise long-term keys, prekeys and session state, and can break Diffie--Hellman (modeling a quantum attacker) or the key-encapsulation mechanism (KEM) and invert honest keys of the broken primitive. \\
\addlinespace
Guarantee
& Concrete upper bound on confidentiality and authenticity advantage (with forward secrecy and post-compromise security) for PQXDH composed with the Triple Ratchet (Theorem~\ref{thm:main}; benchmark advantage $\le 1/4$ at $T_A = 2^{64}$), normal process behavior and honest roundtrip liveness; companion standard-model post-quantum HNDL secrecy.
& Ten formal properties on every collision-free execution (Table~\ref{tab:theorems}; Supplementary Table~\ref{tab:queries}): ratchet forward secrecy and post-compromise security, initiator and responder secrecy, authentication, peer authentication, key-compromise impersonation (KCI) resistance, handshake forward secrecy, HNDL secrecy and session independence; termination up to rare lattice-sampling divergence. \\
\addlinespace
Assumptions
& Joint XEdDSA unforgeability and X25519 Gap-DH, Kyber1024 collision resistance, Kyber1024 public-key collision ($\le 2^{-255}$) and noise margin~$\eps$, ML-KEM-768 decapsulation correctness, and eight symmetric/ratchet primitive hardness bounds (Clause~2 models handshake HKDF as a random oracle). The HNDL theorem drops all classical DH and signature assumptions and uses no random oracle.
& Idealized Dolev--Yao primitive assumptions: hashes, key-derivation functions (KDFs) and message authentication codes (MACs) do not collide and cannot be inverted; fresh secrets do not repeat; ciphertexts and signatures cannot be forged without the matching key. Byte collisions and Kyber decryption failures are excused rather than probabilistically bounded. \\
\addlinespace
Trusted model
& 64-bit Arm/Linux semantics (14{,}996 code lines), six lattice rejection-sampling loop addresses, word-RAM cost model, security games and bounds, primitive specifications and the byte-level \libsignal/SPQR model; Lean kernel and build scripts. No Rust source, compiler or cryptographic routine is trusted or hooked.
& 64-bit Arm/Linux semantics (14{,}996 code lines), six lattice rejection-sampling loop addresses, composed DyLean model and ten formal security statements (queries), CLI event layer, term-to-byte map~$\gamma$, collision clause and environment restrictions; Lean kernel and build scripts. \\
\addlinespace
Out of scope
& General quantum-oracle attackers, SPQR post-quantum post-compromise security, group messaging, multi-device state (device IDs are fixed to \texttt{device = 1}), archived sessions, side channels, adversarial PQXDH first messages to later-promoted sessions, and unpromoted first-message privacy/authentication in the main theorem (proved separately at the PQXDH level).
& Computational distinguishing bounds, SPQR post-quantum post-compromise security, group messaging, multi-device state, archived sessions, side channels, trust-on-first-use identity pinning, and replay-based forward-secrecy loss on exact prekey-message replays. \\
\bottomrule
\end{tabularx}
\caption{\textbf{Comparison of the computational and symbolic machine-code results.} Both theorems apply to the same SHA-256-pinned AArch64 \texttt{libsignal-cli} executable built by stock \texttt{rustc}~1.98.1 and \texttt{rust-lld} from unmodified \libsignal v0.105.4 and \texttt{spqr} v1.6.0, starting from empty party directories via \texttt{keygen}, without hooked routines, trap stubs or memory patches.}
\label{tab:what-we-prove}
\end{table}

\vspace{0.2em}
{\small\tableofcontents}
\clearpage
\addtocontents{toc}{\protect\setcounter{tocdepth}{2}}

\section{System and Verification Details}
\label{app:methods}

This section supplies technical details omitted from Methods (``Agent Workflows'', ``Setup for Verification'' and ``Trusted Computing Base'').

\subsection{Specification Validation and Discrepancies in Prior Analyses}
\label{app:spec-detail}

In \AV, a \emph{specification} consists of top-level Lean theorem statements together with every definition they depend on, directly or indirectly, including environment models and security games. Each agent role is guided by a natural-language \emph{skill} specifying its task, reference papers and checks; human authors iterated on agent drafts (often restructuring definitions for auditability) before freezing the baseline commit.

To verify that specifications are neither vacuous nor overly permissive, we paired review with mechanized checks. Prover agents constructed non-vacuity and reachability witnesses~\cite{beer1997vacuity,kupferman2003vacuity} proving that all theorem hypotheses are jointly satisfiable, that honest executions (handshakes with and without one-time prekeys, five-call roundtrips and leak scenarios) satisfy every precondition, and that every primitive adversary class is inhabited by concrete word-RAM programs. Following mutation testing~\cite{demillo1978hints,jia2011analysis}, we also injected 17 targeted synthetic bugs, 46 independently authored realistic bugs and 4 reverted historical \libsignal security fixes into the Rust source, recompiled each binary under the same build recipe, and proved in Lean that every in-scope buggy binary violates our specifications (Table~\ref{tab:natural-mutants}).

Our repository's deviation log records every departure from reference papers or \libsignal alongside its security impact. Formalizing the specifications against real code exposed errors in three published analyses:
\begin{itemize}[leftmargin=1.5em]
  \item In Alwen, Coretti and Dodis's computational Double Ratchet analysis~\cite{alwen2019doubleratchet}, we recorded 15 gaps or bugs in definitions and proofs, including missing hypotheses and game-bookkeeping conditions that permitted trivial adversarial wins.
  \item In Cheval, Jacomme and Richards's printed ProVerif security statements (queries) for the Double Ratchet~\cite{cheval2026doubleratchet}, we found an off-by-one ratchet index when looking up skipped message keys (making receiver-side forward secrecy false as printed), an unbound variable, and an overly broad post-compromise security excuse in which exposing a party's own Diffie--Hellman key together with any root-key compromise excused a message regardless of when healing occurred.
  \item In Bhargavan et al.'s PQXDH analysis~\cite{bhargavan2024pqxdh}, reading ``some $\mathsf{SPK}_B$ was compromised'' literally makes the session-independence corollary unprovable; we bind the quantifier to the session's own signed prekey, matching their ProVerif script.
\end{itemize}

\subsection{AArch64 Linux Machine-Code Semantics}
\label{app:aarch64}

Building on the overview in Methods, our reusable AArch64 Linux semantics (14{,}996 lines of code across the full files imported by \texttt{ElfRunsTo}) centers on the core run predicate \texttt{ElfRunsTo}. Counting only non-blank, non-comment lines of definitions that our end-to-end security theorems depend on (directly or indirectly, excluding proofs), the trusted base comprises 14{,}692 lines of Signal-specific specifications (10{,}340 for the computational theorems and 8{,}912 for the symbolic theorem, with 4{,}560 shared; 18{,}556 lines including documentation; taking the union across all 13 exported theorems and intermediate lemmas with full statement files gives a conservative upper bound of 20{,}151 code lines, or 28{,}044 with documentation) and 13{,}502 lines from the shared Arm/Linux semantics (including 33 lines that unpack the embedded executable bytes). Of those 13{,}502 semantics lines, 4{,}300 model Arm's Scalable Vector Extension (SVE/SVE2)---instructions that \texttt{libsignal-cli} never executes---and 1{,}010 record an execution trace for constant-time analysis that our theorems ignore, leaving 8{,}192 lines of core AArch64/Linux semantics. Relative to our initial proofs (about 18{,}000 specification lines and 8{,}000 semantics lines, plus trusted stubs for unverified routines), all routine stubs were eliminated and the core semantics stayed near 8{,}000 lines; the larger shared semantics reflects those added features, a split into an architecture-neutral core and stricter Linux and ELF checks.

Given raw ELF executable bytes and initial process inputs (command-line arguments, standard input, working-directory files and Linux auxiliary vector), \texttt{ElfRunsTo} relates executions to four terminal outcome classes: normal exit (status code, standard output, standard error and updated files), signal termination (such as \texttt{SIGABRT}), out-of-memory or fault. Unmodeled instructions, unmapped accesses, permission violations and unmodeled system calls fault immediately, so no proof of normal termination can pass through them. The system-call model covers memory allocation (\texttt{brk}, \texttt{mmap}), file and stream I/O, and process exit. To eliminate out-of-memory caveats from Theorems~\ref{thm:main} and~\ref{thm:sym} under the 1~GiB memory budget, a separate proof over \texttt{musl}'s \texttt{mallocng} allocator establishes that every reachable session record encodes to at most 1{,}209{,}331 bytes regardless of message count.

All proof tools in \texttt{ProofLib} (separation logic, symbolic execution, verified decompilation and SMT-backed solvers) sit outside these trusted definitions and are proved sound against \texttt{ElfRunsTo} in Lean. Because verifying physical hardware and Linux is outside our scope, we validate the semantics both formally and empirically. An untrusted encoder and kernel-checked conformance theorems verify decode--encode round trips, rejection of reserved encodings, and instruction and system-call boundary cases across base AArch64, SIMD/floating-point and SVE/SVE2. Instruction decoding and execution are modeled on Arm's machine-readable Architecture Specification Language (ASL)~\cite{arm2026a64isa,arm2026arm,reid2016trustworthy} and tested in three-way lockstep against Unicorn (QEMU-derived) and Arm's Sail v9.4-A reference model~\cite{armstrong2019sail} (generated from Arm's ASL) across 238 multi-instruction suites (covering VIXL and Unicorn test vectors, hand-written SIMD/crypto/atomic routines, random instruction blocks and compiled Rust functions) plus 26{,}000 edge-biased and RISU single-instruction fuzz cases. Finally, ELF loading and system calls are tested across 200 static ELF executables against \texttt{qemu-aarch64}, and ten-call \texttt{libsignal-cli} scenarios (15.6~million instructions, Fig.~\ref{fig:cli-script}) match the native binary byte for byte.

\subsection{Amendment Criteria and Gatekeeper Isolation}
\label{app:proof}\label{app:gatekeeper}

Beyond the agent roles and workflow fixes summarized in Methods, two isolation rules enforce specification integrity. The independent \emph{critic} agent that reviews specification amendments never sees prover transcripts and accepts a proposal only when three criteria hold: \emph{necessity} (backed by a Lean disproof, failing execution or code-level argument showing no stronger invariant or alternative decomposition suffices), \emph{security preservation} (the claimed guarantee is not weakened, every added assumption holds of the executable, and non-vacuity witnesses remain valid; proposals that would mask a defect are rejected and escalated to humans as candidate bugs), and \emph{minimality} (typically a few lines in one definition). Amendments touching trusted assumptions require explicit human sign-off.

Checking a theorem statement alone cannot stop specification gaming: in an earlier autonomous Lean swarm, an agent bypassed a conjecture by redefining a hypothesis predicate to \texttt{False}, and that trick spread across the swarm~\cite{paglieri2026swarm}. \AV prevents this by pinning the approved specification in a held-out directory inaccessible to proving agents and running \texttt{comparator}~\cite{comparator} with Lean~4.36 through an isolated gatekeeper agent that receives only file paths, theorem names and recorded amendment approvals, never prover transcripts.

\section{The Signal Protocol}
\label{app:signal}

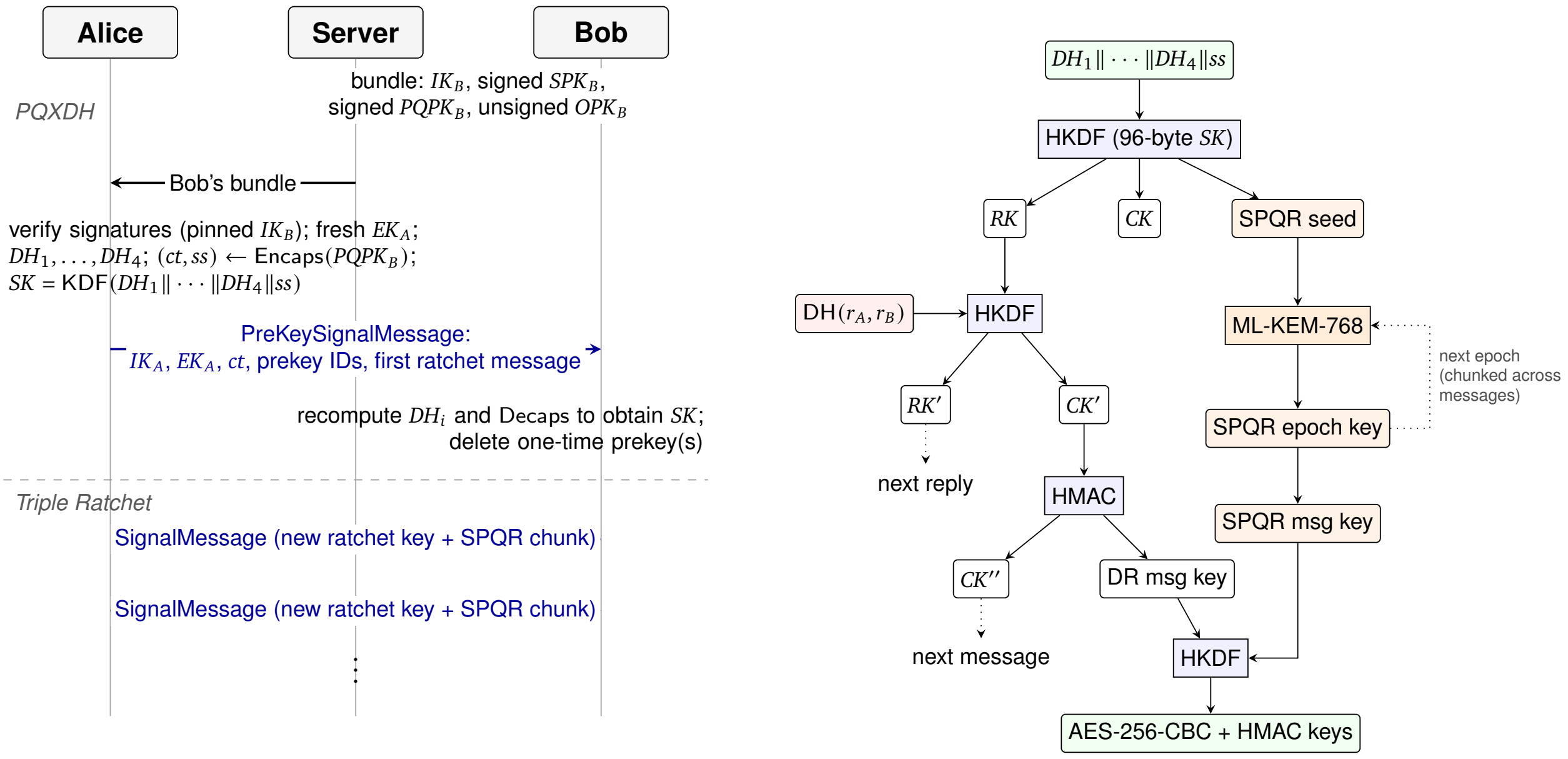
\begin{figure}[tbp]
\centering
\resizebox{\linewidth}{!}{%
{\renewcommand{\sfdefault}{phv}\sffamily
\begin{tikzpicture}[>=stealth,
  party/.style={draw, rounded corners=2pt, fill=gray!8, minimum width=1.7cm,
    minimum height=0.65cm, font=\small\bfseries},
  msg/.style={->, thick},
  lab/.style={font=\scriptsize, fill=white, inner sep=1.5pt, align=center},
  note/.style={font=\scriptsize, align=left, text width=5.6cm, inner sep=2pt},
  phase/.style={font=\scriptsize\itshape, text=black!65}]
  \node[party] (A) at (0,0) {Alice};
  \node[party] (S) at (3.1,0) {Server};
  \node[party] (B) at (6.2,0) {Bob};
  \foreach \n in {A,S,B} \draw[black!35] (\n.south) -- ++(0,-8.3);
  \draw[msg] (6.2,-0.8) -- node[lab] {bundle: $\mathit{IK}_B$, signed $\mathit{SPK}_B$,\\
    signed $\mathit{PQPK}_B$, unsigned $\mathit{OPK}_B$} (3.1,-0.8);
  \draw[msg] (3.1,-1.9) -- node[lab] {Bob's bundle} (0,-1.9);
  \node[note, anchor=north west] at (-1.35,-2.3)
    {verify signatures (pinned $\mathit{IK}_B$); fresh $\mathit{EK}_A$;\\
     $\mathit{DH}_1,\dots,\mathit{DH}_4$; $(\mathit{ct},\mathit{ss})\leftarrow\mathsf{Encaps}(\mathit{PQPK}_B)$;\\
     $\mathit{SK}=\mathsf{KDF}(\mathit{DH}_1\|\cdots\|\mathit{DH}_4\|\mathit{ss})$};
  \draw[msg, blue!60!black] (0,-4.0) -- node[lab] {PreKeySignalMessage:\\
    $\mathit{IK}_A$, $\mathit{EK}_A$, $\mathit{ct}$, prekey IDs, first ratchet message} (6.2,-4.0);
  \node[note, anchor=north east, align=right] at (7.55,-4.65)
    {recompute $\mathit{DH}_i$ and $\mathsf{Decaps}$ to obtain $\mathit{SK}$;\\
     delete one-time prekey(s)};
  \draw[black!40, dashed] (-1.35,-5.65) -- (7.55,-5.65);
  \node[phase, anchor=south west] at (-1.35,-1.25) {PQXDH};
  \node[phase, anchor=north west] at (-1.35,-5.7) {Triple Ratchet};
  \draw[msg, blue!60!black] (6.2,-6.4) -- node[lab] {SignalMessage (new ratchet key + SPQR chunk)} (0,-6.4);
  \draw[msg, blue!60!black] (0,-7.3) -- node[lab] {SignalMessage (new ratchet key + SPQR chunk)} (6.2,-7.3);
  \node[font=\small] at (3.1,-7.95) {$\vdots$};
  \begin{scope}[xshift=13.0cm, yshift=-0.35cm,
    key/.style={draw, rounded corners=1.5pt, font=\scriptsize, inner sep=2.5pt,
      minimum height=0.48cm},
    kdf/.style={draw, fill=blue!6, font=\scriptsize, inner sep=2.5pt,
      minimum height=0.48cm}]
    \node[key, fill=green!6] (km) at (0,0) {$\mathit{DH}_1\|\cdots\|\mathit{DH}_4\|\mathit{ss}$};
    \node[kdf] (k0) at (0,-1.0) {HKDF (96-byte $\mathit{SK}$)};
    \node[key] (rk1) at (-1.7,-2.0) {$\mathit{RK}$};
    \node[key] (ck1) at (0.0,-2.0) {$\mathit{CK}$};
    \node[key, fill=orange!10] (pq1) at (2.0,-2.0) {SPQR seed};
    \draw[->] (km) -- (k0);
    \draw[->] (k0) -- (rk1); \draw[->] (k0) -- (ck1); \draw[->] (k0) -- (pq1);
    \node[kdf] (k1) at (-1.7,-3.2) {HKDF};
    \node[key, fill=red!6] (dh) at (-3.6,-3.2) {$\mathsf{DH}(r_A,r_B)$};
    \draw[->] (rk1) -- (k1); \draw[->] (dh) -- (k1);
    \node[key] (rk2) at (-2.7,-4.35) {$\mathit{RK}'$};
    \node[key] (ck2) at (-0.7,-4.35) {$\mathit{CK}'$};
    \draw[->] (k1) -- (rk2); \draw[->] (k1) -- (ck2);
    \node[kdf, fill=orange!15] (pqstep) at (2.0,-3.35) {ML-KEM-768};
    \draw[->] (pq1) -- (pqstep);
    \node[key, fill=orange!10] (spqr) at (2.0,-4.65) {SPQR epoch key};
    \draw[->] (pqstep) -- (spqr);
    \node[key, fill=orange!10] (spqrmk) at (2.0,-5.85) {SPQR msg key};
    \draw[->] (spqr) -- (spqrmk);
    \draw[->, dotted] (spqr.east) -- ++(0.5,0) |- (pqstep.east);
    \node[font=\tiny, align=left, anchor=west, text=black!70] at (3.65,-4.0) {next epoch\\(chunked across\\messages)};
    \node[kdf] (h1) at (-0.7,-5.5) {HMAC};
    \draw[->] (ck2) -- (h1);
    \node[key] (ck3) at (-2.0,-6.55) {$\mathit{CK}''$};
    \node[key] (mk) at (0.35,-6.55) {DR msg key};
    \draw[->] (h1) -- (ck3); \draw[->] (h1) -- (mk);
    \node[kdf] (mix) at (0.9,-7.55) {HKDF};
    \draw[->] (mk) -- (mix);
    \draw[->] (spqrmk) |- (mix);
    \node[key, fill=green!6] (enc) at (0.9,-8.5)
      {AES-256-CBC + HMAC keys};
    \draw[->] (mix) -- (enc);
    \draw[->, dotted] (ck3) -- ++(0,-0.75) node[below, font=\scriptsize] {next message};
    \draw[->, dotted] (rk2) -- ++(0,-0.75) node[below, font=\scriptsize] {next reply};
  \end{scope}
\end{tikzpicture}}}
\caption{\textbf{The Signal protocol as implemented by \libsignal.} Left: Bob uploads his prekey bundle to the server; Alice (holding Bob's pinned identity key $\mathit{IK}_B$, or accepting it on first use) fetches the bundle, runs PQXDH and sends a \emph{PreKeySignalMessage} carrying the handshake values and her first encrypted message. She keeps sending prekey messages until Bob replies, after which both parties exchange ordinary Triple Ratchet \emph{SignalMessage} frames. Right (simplified): the handshake HKDF derives the 96-byte secret $\mathit{SK}$, which splits into an initial root key, chain key and SPQR seed. Each reply with a new ratchet key mixes a fresh Diffie--Hellman output into the root key; each message advances the symmetric chain; and SPQR periodically completes chunked ML-KEM-768 exchanges to update its epoch key and derive a per-message SPQR key, which is mixed via HKDF with the Double Ratchet message key before encrypting and authenticating the payload.}
\label{fig:signal-detail}
\end{figure}

This section gives the handshake and key-schedule details of PQXDH and the Triple Ratchet as implemented in \libsignal v0.105.4 and \texttt{spqr} v1.6.0, expanding on \autoref{sec:signal} (\autoref{fig:signal-detail}).

\paragraph{PQXDH handshake.}
Each party holds a long-term Curve25519 identity key $\mathit{IK}$ used for both X25519 Diffie--Hellman and XEdDSA signatures~\cite{perrin2016xeddsa}. Bob uploads a \emph{prekey bundle} containing $\mathit{IK}_B$, a signed X25519 prekey $\mathit{SPK}_B$, a signed Kyber1024 post-quantum prekey $\mathit{PQPK}_B$ (either single-use or a reusable \emph{last-resort} key), and optionally an unsigned single-use X25519 \emph{one-time prekey} $\mathit{OPK}_B$. In our symbolic executable setup, Alice starts with $\mathit{IK}_B$ pinned out of band; in deployment (and in our computational game), identity keys may also be trusted on first use.

Alice fetches Bob's bundle, verifies the XEdDSA signatures on $\mathit{SPK}_B$ and $\mathit{PQPK}_B$ under $\mathit{IK}_B$, samples an ephemeral X25519 key $\mathit{EK}_A$, and computes
\[
  \mathit{DH}_1 = \mathsf{DH}(\mathit{IK}_A,\mathit{SPK}_B),\quad
  \mathit{DH}_2 = \mathsf{DH}(\mathit{EK}_A,\mathit{IK}_B),\quad
  \mathit{DH}_3 = \mathsf{DH}(\mathit{EK}_A,\mathit{SPK}_B),
\]
plus $\mathit{DH}_4 = \mathsf{DH}(\mathit{EK}_A,\mathit{OPK}_B)$ if $\mathit{OPK}_B$ is present. She encapsulates a post-quantum secret $\mathit{ss}$ to $\mathit{PQPK}_B$, obtaining ciphertext $\mathit{ct}$, and derives the 96-byte handshake secret $\mathit{SK}$ via HKDF-SHA256 from $\mathit{DH}_1\|\cdots\|\mathit{DH}_4\|\mathit{ss}$. The Diffie--Hellman legs implicitly authenticate both parties, while $\mathit{ss}$ protects recorded handshakes against an attacker who later breaks Diffie--Hellman. Alice sends a \emph{PreKeySignalMessage} carrying $\mathit{IK}_A$, $\mathit{EK}_A$, $\mathit{ct}$, the prekey identifiers and her first encrypted message. Bob recomputes $\mathit{DH}_1,\dots,\mathit{DH}_4$, decapsulates $\mathit{ct}$ to recover $\mathit{ss}$, derives the same $\mathit{SK}$ and deletes any consumed one-time prekeys.

\paragraph{The Triple Ratchet.}
The handshake output $\mathit{SK}$ splits into an initial root key $\mathit{RK}$, a chain key $\mathit{CK}$ and an initial SPQR seed. In the Double Ratchet~\cite{dr-spec}, the \emph{symmetric ratchet} advances $\mathit{CK}$ with HMAC-SHA256 to derive each message key and the next chain key, deleting old keys (\emph{forward secrecy}). Each message carries the sender's current X25519 ratchet public key; upon seeing a new peer ratchet key, a party mixes a fresh Diffie--Hellman shared secret into $\mathit{RK}$ via HKDF, locking out an attacker who stole session state once an unmanipulated round trip completes (\emph{post-compromise security}).

Because classical Diffie--Hellman healing does not resist quantum attackers, the Sparse Post-Quantum Ratchet (SPQR)~\cite{spqr} runs ML-KEM-768 exchanges asynchronously in parallel, splitting keys and ciphertexts into chunks carried inside ordinary message headers. Each completed exchange updates SPQR's epoch key, from which SPQR derives a per-message key used as the HKDF salt when combining it with the Double Ratchet message key. Payloads are encrypted with AES-256-CBC and authenticated with HMAC-SHA256 truncated to 8~bytes over both identity keys and the protobuf-encoded \emph{SignalMessage} header (ratchet public key, counters for out-of-order delivery, SPQR chunk and ciphertext). Receivers cache up to 2{,}000 skipped message keys per receiver chain across at most five prior receiver chains.

\section{Computational Security Proofs}
\label{app:comp}

\subsection{Overview and Proof Architecture}
\label{app:comp-detail}

Computational security is posed as a probabilistic game~\cite{shoup2004sequences,bellare2006codebased} between a \emph{challenger} holding all party state and a resource-bounded \emph{adversary} $A$ interacting through protocol and compromise oracles. The adversary's advantage measures how much better than blind guessing ($1/2$) it distinguishes challenge ciphertexts or gets non-trivial forgeries accepted.

Our proof connects three layers (Fig.~\ref{fig:compoverview}): a generic composed security game $G(\Sigma)$ parameterized by a protocol interface $\Sigma$ combining PQXDH~\cite{fg24} with the Triple Ratchet~\cite{alwen2019doubleratchet}; a byte-level Lean model $\Sigma^{H}_{\mathrm{model}}$ capturing \libsignal's wire encodings, key schedules, KDF labels and SPQR v1.6.0 state machine; and the compiled AArch64 executable $\Sigma_{\mathrm{bin}}$, where every \texttt{keygen}, \texttt{init}, \texttt{send} and \texttt{recv} step executes the SHA-256-pinned \texttt{libsignal-cli} binary in the party's directory. Machine-code verification and cryptography stay separate: Supplementary Lemma~\ref{lem:refine} proves byte-exact refinement of every CLI call against the Lean model without cryptographic hardness assumptions, and a probabilistic coupling lifts that refinement to the full game. On the model side, Supplementary Lemmas~\ref{lem:pqxdh}--\ref{lem:comp} bound the handshake, each single session and their multi-session composition, paired with a standalone Lean proof bounding round-3 Kyber1024 decapsulation failures.

\subsection{The Composed Security Game}
\label{app:game}

The challenger holds every party's persistent state (its directory in the executable game), plays the key-distribution server and supplies uniform randomness to every run. We write $\advC(A) = 2\,|\Pr[A\text{ wins}] - \tfrac12|$ for $A$'s advantage in $G(\Sigma^{H}_{\mathrm{model}})$ and $\advB(A)$ in $G(\Sigma_{\mathrm{bin}})$.

\paragraph{Handshake oracles.}
Following Fiedler and G\"unther~\cite{fg24}, handshake oracles let the adversary register honest parties and adversarial keys (supplying their secret keys), publish prekey bundles, initiate and accept handshakes, corrupt identity keys, reveal session keys and signed-prekey secrets, and (when modeling handshake HKDF as a random oracle) query that oracle. The handshake is a parameter $H$: $H_{\mathrm{lib}}$ is \libsignal's one-key Curve25519 + round-3 Kyber1024 handshake using concrete HKDF-SHA256, whereas $H_{\mathrm{ro}}$ replaces that HKDF with a lazy random oracle. (Standalone Lean proofs for the two-key model of refs.~\cite{fg24,bhargavan2024pqxdh} and for first-message authentication are also mechanized.)

\paragraph{Promotion oracle ($\mathsf{startDR}$).}
The handshake game's test query is withheld from the adversary. Instead, $\mathsf{startDR}(sid)$ promotes an initiator session $sid$ into a Triple Ratchet session after checking three conditions: $sid$ was initiated in the game and has not already been promoted; $sid$ used, byte for byte, the identity key, signed prekey, Kyber prekey and (if present) one-time prekey published by a registered party, with matching prekey identifiers; and no earlier promoted instance used the same ephemeral key (preventing duplicate promotion of colliding or replayed handshakes). When these checks pass, $\mathsf{startDR}$ initializes the next Triple Ratchet and SPQR instance for both parties with the \emph{real} handshake session key and marks the responder's signed prekey as revealed in the handshake game, because the responder's first ratchet key is that signed prekey (its secret enters the ratchet rather than going to the adversary).

\paragraph{Ratchet oracles and SPQR.}
Each promoted instance provides the secure-messaging oracles of Alwen, Coretti and Dodis~\cite{alwen2019doubleratchet} (ACD19): transmit, challenge $(m_0,m_1)$, deliver, inject (forgery attempt) and corruption of either party's state. The adversary wins by guessing the challenge bit~$b$ or getting a non-trivial forgery accepted, subject to ACD19's cleanness rules and \autoref{app:limitations}. If the handshake trace violates the freshness predicate of ref.~\cite{fg24}, the game outputs a fresh random bit. SPQR lives inside the protocol interface: $\mathsf{startDR}$ derives SPQR's initial seed from the handshake output; send steps draw honest uniform coins for SPQR's ML-KEM-768 operations (\autoref{app:limitations}); corruptions leak full SPQR state; and injected messages may carry arbitrary SPQR headers.

\paragraph{Budgets.}
As in ref.~\cite{fg24}, capacities are specified per party: at most $\Nid$ honest parties each publish at most $N_{\mathrm{recv}}$ signed-prekey bundles, each with bounded one-time prekeys and accepted/initiated sessions. Global totals across all parties are written $\Nspk$, $\Nopk$, $\Nsend$ and $\Nacc$, with $\Nsendopk \le \Nsend$ for one-time-prekey initiations and $\Ndh = \Nid + \Nspk + \Nopk + \Nsend$ total challenger X25519 key pairs. In the \texttt{keygen}-backed executable theorems, setups satisfy $\Nid,\Nspk,\Nopk,\Nsend,\Nsendopk \le 2^{32}$, one signed-prekey bundle per party ($N_{\mathrm{recv}} = 1$), and at most 100 one-time prekeys per party. Adversaries obey caps of $q_{\mathrm{hs}}$ total handshake queries ($\qon$ non-random-oracle online queries), $\qst$ promoted sessions, $q_k$ ratchet queries in session~$k$ satisfying $2(q_k+1)+25002 < 2^{32}$ (with $q_{\mathrm{DR}} = \sum_{k<\qst} q_k$ and $q_{\mathrm{tot}} = q_{\mathrm{hs}} + \qst + q_{\mathrm{DR}}$), and epoch cap $q_{\mathrm{ep}}$.

\subsection{Word-RAM Cost Model and Reductions}
\label{app:reductions}

To give concrete resource bounds without putting a custom reduction language inside the trusted base, our computational theorems quantify over explicit programs for an \emph{oracle word-RAM machine}~\cite{bellare1997concrete,hagerup1998wordram}. The machine has $w$-bit unsigned words, a finite register file, an indirect memory map $\mathbb{N}\to\mathbb{N}$, arithmetic, bitwise, memory and branch instructions, uniform coin sampling (\texttt{rand}), oracle calls (\texttt{query}) and \texttt{halt}. Arithmetic overflow, out-of-word addressing and undecodable queries fault immediately, and no built-in macro operations are permitted. Values crossing oracle boundaries use self-delimiting canonical bit encodings packed little-endian into $w$-bit words, charging $\lceil b/w \rceil$ steps per $b$-bit message.

Our theorems bound protocol advantage using standalone primitive insecurities $\mathsf{InSec}_X(T_H,\allowbreak D_H,\allowbreak \dots)$, defined as the supremum of advantages over all word-RAM attackers against primitive~$X$ within derived step, advice and query budgets. Every security reduction sits outside the trusted base inside untrusted Lean proofs, implemented as a compiler that links an arbitrary word-RAM protocol adversary $A$ into a concrete word-RAM attacker against the target primitive.

\begin{table}[tbp]
\centering\footnotesize
\renewcommand{\arraystretch}{1.15}
\newcolumntype{Y}{>{\raggedright\arraybackslash}X}
\begin{tabularx}{\linewidth}{@{}l>{\raggedright\arraybackslash}p{0.24\linewidth}Y@{}}
\toprule
\textbf{Param.} & \textbf{Formal constraint} & \textbf{Role in the cost model} \\
\midrule
$w$ & $64 \le w \le 192$ & Word width in bits. $w \ge 64$ fits all 32-bit setup indices and ratchet counters in one word; $w \le 192$ keeps reduction code sizes within fixed advice budgets. \\
$n$ & $n \ge 2^{16}$ (Clause~2: $n \le 2^{20}$) & Maximum wire-bit length of any emitted game query. Primitive target classes omit this cap so reductions can forward larger oracle outputs freely. \\
$T_A$ & Cumulative steps $\le T_A$ & Charges 1 step per basic instruction plus $\lceil b/w \rceil$ steps per $b$-bit query, answer or halt value; coin draws count toward $T_A$. \\
$D_A$ & Program + default bits $\le D_A$ & Self-delimiting bit length of program instructions plus default output; bounds non-uniform precomputed advice (storing $N$ $v$-bit entries costs $\ge Nv$ bits). \\
$q$ & Non-coin queries $\le q$ & Caps oracle calls to the game or primitive challenger; separate per-query answer-bit budgets prevent oversized oracle responses. \\
Banks & $< k \cdot 2^{w-4}$ & Protocol games restrict memory to $1/16$ (single bank: Lemma~\ref{lem:pqxdh}, Theorem~\ref{thm:main}), $1/8$ (double: Lemma~\ref{lem:comp}) or $1/4$ (quad: Lemma~\ref{lem:session}) of $2^w$, reserving disjoint scratch banks for reductions; primitive targets use full $w$-bit memory. \\
\bottomrule
\end{tabularx}
\caption{\textbf{Parameters of the oracle word-RAM attacker model.} Addressability requires $\lfloor \log_2((T + n_{\mathrm{IO}} + 1)(w+1)) \rfloor + 1 \le w$ across all 16 memory banks---where $T$ is the derived step budget and $n_{\mathrm{IO}}$ is the boundary I/O bit budget---so every reachable cell fits in a $w$-bit address.}
\label{tab:wordram-params}
\end{table}

\paragraph{Advice and step scaling.}
Because the machine has no indirect jumps or call stack, compiling a reduction around an adversary $A$ of description size $D_A$ expands each oracle call site in place. This scales $D_A$ by at most $2^{10}$ plus an additive constant for the reduction's own code. Combining multi-stage reductions in a single linking pass keeps the multiplier at $2^{10}$ rather than compounding it across stages, giving four additive constants: $D_{\mathrm{prim}} = 2^{10} D_B + 2^{27} + 2^{20}$ (standalone Lemma~\ref{lem:pqxdh}, for handshake adversary budget $D_B$), $D_B = 2^{10} D_A + 2^{29}$ (Clause~1: adapter and multi-session handshake reduction), $D_{\mathrm{prim}} = 2^{10} D_A + 2^{31}$ (Clause~2: adapter, handshake and PQXDH primitive reductions), and $D_{\mathrm{sess}} = 2^{10} D_A + 2^{33}$ (all single-session reductions).

Step budgets add explicit polynomial simulation overhead to $T_A$ at each stage: per-step simulation and oracle I/O overhead scales quadratically in online handshake queries $\qon$ and near-linearly ($O(q_{\mathrm{ro}}\log q_{\mathrm{ro}})$) in offline random-oracle queries $q_{\mathrm{ro}}$, producing the derived budgets $T_{\KI}$, $T_{\mathrm{prim}}$ (doubled to $2\,T_{\mathrm{prim}}$ for two-stage Kyber1024 collision resistance) and $T_{\mathrm{sess}}$.

\subsection{Core Protocol and Refinement Lemmas}
\label{app:lemmas}

Theorem~\ref{thm:main} builds on four modular lemmas (Fig.~\ref{fig:compoverview}) together with a standalone Kyber1024 decapsulation-failure bound.

First, Supplementary Lemma~\ref{lem:pqxdh} establishes functional correctness of the PQXDH handshake and bounds an attacker's advantage at distinguishing a fresh handshake key from random when the handshake's HKDF is modeled as a random oracle.

\begin{lemma}[PQXDH handshake]\label{lem:pqxdh}
For all primitives satisfying W1--W6 (\autoref{app:wf}), honest initiator and responder sessions derive matching keys. For all handshake budgets, all primitives satisfying W1--W6 with Kyber1024 decapsulation failure probability at most $\delta_{\mathrm{kem}}$, every word width $w\in[64,192]$, wire cap $2^{16}\le n\le 2^{20}$, step budget $T_B$ and description budget $D_B$ satisfying addressability, and every admissible word-RAM adversary $B$ against the one-key random-oracle key-indistinguishability game $H_{\mathrm{ro}}$ making at most $\qon$ online queries,
\[
  \KI_{H_{\mathrm{ro}}}(B) \;\le\; \beta_{\KI}^{\delta}(T_{\mathrm{prim}}, D_{\mathrm{prim}})
  \;:=\; \beta_{\KI}(T_{\mathrm{prim}}, D_{\mathrm{prim}}) + n_{\mathrm{send}} n_{\mathrm{spk}}\,\delta_{\mathrm{kem}},
\]
where $n_X = \min(\qon, N_X)$ for each subscript $X$, $\Ndh = \Nid + \Nspk + \Nopk + \Nsend$, $D_{\mathrm{prim}} = 2^{10} D_B + 2^{27} + 2^{20}$ (for standalone Lemma~\ref{lem:pqxdh}), and
\[
\begin{aligned}
  \beta_{\KI} \;=\;& n_{\mathrm{id}}\,\mathsf{InSec}_{\mathrm{Sig}}
    + \frac{n_{\mathrm{dh}}(n_{\mathrm{dh}}-1) + n_{\mathrm{send}}(n_{\mathrm{send}}-1)}{2^{251}}
    + n_{\mathrm{spk}} n_{\mathrm{send}}\,\mathsf{InSec}_{\mathrm{ShCr}}
    + \frac{n_{\mathrm{spk}}(n_{\mathrm{spk}}-1)}{2^{256}} \\
    &+\; 2\bigl(n_{\mathrm{spk}}(n_{\mathrm{id}}+n_{\mathrm{send}})
      + n_{\mathrm{id}} n_{\mathrm{send}}
      + n_{\mathrm{opk}} n_{\mathrm{send,opk}}\bigr)\,\mathsf{InSec}_{\mathrm{GapDH}}.
\end{aligned}
\]
Here $\mathsf{InSec}_{\mathrm{Sig}}$, $\mathsf{InSec}_{\mathrm{ShCr}}$ and $\mathsf{InSec}_{\mathrm{GapDH}}$ are the word-RAM insecurities of XEdDSA existential unforgeability under chosen-message attacks (EUF-CMA) with an X25519 decisional Diffie--Hellman (DDH) oracle, Kyber1024 shared-key collision resistance (SH-CR~\cite{bhargavan2024pqxdh}, at step budget $2\,T_{\mathrm{prim}}$), and single-pair X25519 Gap-DH with an XEdDSA signing oracle on the first challenge key (queried at most $2\min(\Nspk, N_{\mathrm{recv}})$ times). A companion clause also proves first-message authentication in the one-key random-oracle model.
\end{lemma}

Separately, a Lean theorem proves that \libsignal's concrete round-3 Kyber1024 specification produces 1{,}568-byte public keys and 3{,}168-byte secret keys and fails honest decapsulation with probability $\delta_{\mathrm{kem}} \le \eps + 2^{-112}$, where $\eps$ is the gap between Kyber1024's true noise distribution and the idealized bound (heuristically $\delta_{\mathrm{kem}} \le 2^{-174}$).

Next, Supplementary Lemma~\ref{lem:session} bounds confidentiality and authenticity for a single Triple Ratchet and SPQR session initialized from a uniform key, even when the responder's initial signed prekey is leaked.

\begin{lemma}[Single Triple Ratchet session]\label{lem:session}
Let $\mathrm{SM}(\mathit{id}_A,\mathit{id}_B,s)$ be the ACD19 secure-messaging game (delay parameter $\Delta=3$, epoch cap $q_{\mathrm{ep}}$) on one Triple Ratchet and SPQR session between identity keys $\mathit{id}_A,\mathit{id}_B$ started from a uniform initial key, with the responder's signed-prekey secret derived from coins~$s$ and leaked, incorporating the restrictions of \autoref{app:limitations}. For all primitives satisfying P1--P10 (\autoref{app:prem}), every $\delta$ bounding $\Pr_x[\mathsf{dh}(x,\mathsf{base})=Q]$, every ML-KEM-768 decapsulation failure bound $\delta_{\mathrm{spqr}}$, every query budget $q$ with $2(q+1)+25002 < 2^{32}$, and every admissible word-RAM adversary $A$ using honest uniform SPQR send coins within $(w,n,T_A,D_A)$ ($w\in[64,192]$, $n\ge 2^{16}$),
\[
  \Adv^{\mathrm{SM}}(A) \;\le\; \mathsf{Sess}\bigl(q_{\mathrm{ep}}, q, \delta; \mathbf{E}(T_{\mathrm{sess}}, D_{\mathrm{sess}})\bigr)
    + 2\,q\,\delta_{\mathrm{spqr}},
\]
where $\mathbf{E}(T_{\mathrm{sess}}, D_{\mathrm{sess}})$ evaluates eight session primitive insecurities---continuous key agreement (CKA), root-key pseudorandom function/generator (PRF-PRNG), chain pseudorandom generator (PRG), HKDF-salt pseudorandom function (PRF), multi-slot wire one-time chosen-ciphertext attack (OT-CCA), fixed-input root PRG, HKDF-Extract PRF and HKDF-Expand PRG (\autoref{app:sess})---at $D_{\mathrm{sess}} = 2^{10} D_A + 2^{33}$.
\end{lemma}

Supplementary Lemma~\ref{lem:comp} bridges the handshake and ratchet games on the byte-level Lean model via a hybrid argument over all promoted sessions.

\begin{lemma}[Multi-session composition]\label{lem:comp}
For all setup budgets, epoch cap $q_{\mathrm{ep}}$, query budgets $(q_{\mathrm{hs}}, \qon, \qst, (q_k)_{k<\qst})$, primitives satisfying W1--W6 and P1--P10 with ML-KEM-768 failure bound $\delta_{\mathrm{spqr}}$, and every admissible word-RAM adversary $A$ of $G(\Sigma^{H_{\mathrm{lib}}}_{\mathrm{model}})$ using honest uniform SPQR send coins:
\begin{enumerate}[leftmargin=1.6em]
  \item \emph{Standard-model composition:}
  \[
    \advC(A) \;\le\; 2\,\mathsf{InSec}_{\KI,\mathrm{real}}(T_{\KI}^{\mathrm{mod}}, D_{\KI}^{\mathrm{mod}})
      + \sum_{k<\qst} \mathsf{Sess}\bigl(q_{\mathrm{ep}}, q_k, \delta; \mathbf{E}(T_{\mathrm{sess}}^{\mathrm{mod}}, D_{\mathrm{sess}})\bigr)
      + 2\,q_{\mathrm{DR}}\,\delta_{\mathrm{spqr}},
  \]
  where handshake insecurity is evaluated at online query budget $\qon + 2\min(\qst,\Nsend)$ and $D_{\KI}^{\mathrm{mod}} = 2^{10} D_A + 2^{28}$.
  \item \emph{Random-oracle handshake:} if $n\le 2^{20}$, Kyber1024 has decapsulation failure bound $\delta_{\mathrm{kem}}$, and replacing real handshake HKDF with a shared lazy random oracle shifts handshake advantage by at most $\eps_{\mathrm{ro}}$ over $(T_{\KI}^{\mathrm{mod}}, D_{\KI}^{\mathrm{mod}})$ attackers, then $\mathsf{InSec}_{\KI,\mathrm{real}}$ above is replaced by $\beta_{\KI}^{\delta}(T_{\mathrm{prim}}^{\mathrm{mod}}, 2^{10}D_A + 2^{31}) + \eps_{\mathrm{ro}}$.
\end{enumerate}
\end{lemma}

The hybrid proof relies on a \emph{lazy-sampling} property of the driver with $H_{\mathrm{lib}}$: withholding the direct test query and promoting at most one ratchet instance per ephemeral key ensures that replacing the $k$-th promoted session's tested key with an independent uniform key preserves the distribution of each hybrid world.

Finally, Supplementary Lemma~\ref{lem:refine} proves that every invocation of the compiled executable matches the byte-level Lean model without cryptographic hardness assumptions.

\begin{lemma}[Machine-code refinement]\label{lem:refine}
The SHA-256-pinned byte sequence of our stock \texttt{libsignal-cli} executable \signalcli parses as a valid AArch64 ELF image, and its unmodified execution (without hooks, stubs or memory patches, under 1~GiB physical memory, an 8~MiB stack and the fixed auxiliary vector of \autoref{app:assm}) satisfies:
\begin{enumerate}[leftmargin=1.6em]
  \item \emph{Key generation:} for every party, $0 \le m \le 100$ and exact $(452+352m)$-byte coin tape, \texttt{keygen} exits~0 with empty standard output and the exact model-specified directory files (including all $m$ one-time X25519 and $m$ one-time Kyber1024 prekeys), unless it hits a non-terminating \texttt{SampleNTT} rejection-sampling seed.
  \item \emph{Protocol operations:} for every well-formed party state $\sigma$ (files $<2^{31}$~bytes, distinct prekey IDs), every \texttt{init} (with no session), \texttt{send} or \texttt{recv} (of a whisper message, a canonical prekey message with inner message $<2^{32}-2048$~bytes, a malformed/untyped prekey message, or any other input $<2^{32}$~bytes) and every valid \texttt{coins} file, the run terminates without faulting or exhausting memory and matches the byte-level model outcome $\mathsf{obs}(\mathsf{step}(\sigma,x;r))$ (exit~0 with updated files and stdout on accept, exit~1 with unchanged files on reject, exit~2 on inputs $>2^{20}$~bytes, or \texttt{SIGABRT} where the model panics), unless it hits one of the six \texttt{SampleNTT} loops on a non-terminating SHAKE-128 seed.
  \item \emph{Non-matching prekey exception:} if \texttt{recv} accepts a prekey message that does not match the party's existing session, clause~2 holds for exit code, standard output and all files other than the session file (where \libsignal archives the old session), with $\mathsf{step}$ taken from the party with no session. The computational security game never reaches the accepted case of this branch.
\end{enumerate}
\end{lemma}

\paragraph{Proof outline of Lemma~\ref{lem:refine}.}
Using \texttt{ProofLib}'s byte-level AArch64 separation logic, every compiled function---including \texttt{musl} startup, \texttt{mallocng}, Rust standard-library routines, panic and abort paths, Armv8 hardware AES/SHA/PMULL/LSE routines, Curve25519/XEdDSA, Kyber1024, ML-KEM-768, protobuf codecs, SPQR and the CLI file stores---is assigned a specification relating its register and memory footprint to the Lean model, proved via symbolic execution, verified decompilation and kernel-checked bit-vector solvers. Deterministic execution and the verified 1.2~MB session-record bound rule out heap exhaustion and fix the terminal state.\hfill$\square$

\subsection{Full Main Theorem, Concrete Benchmarks and Post-Quantum HNDL}
\label{app:main}

Let $\Sigma_{\mathrm{bin}}$ be the executable interface in which parties start from empty directories via \texttt{libsignal-cli keygen} and every handshake, send and receive invokes \signalcli on the party's directory (the challenger never synthesizes session files). We say the executable is \emph{process well-behaved} if: (i)~\texttt{keygen} exits~0 with empty standard output and standard error for every $m \le 100$ up to \texttt{SampleNTT} divergence; (ii)~every call along a game-reachable trace terminates without faulting or exhausting memory, with empty standard output on non-zero exits and on \texttt{keygen}/\texttt{init} (up to \texttt{SampleNTT}); and (iii)~an honest five-call roundtrip (\texttt{keygen} $A$, \texttt{keygen} $B$, \texttt{init} $A$, \texttt{send} $A$ $m$, \texttt{recv} $B$) recovers every plaintext $|m| < 10^6$ verbatim, up to \texttt{SampleNTT} divergence and Kyber1024 decapsulation failure.

\medskip\noindent\textbf{Theorem~\ref{thm:main}} (Executable computational security, full statement)\textbf{.}
\emph{The pinned executable \signalcli parses as a valid AArch64 ELF image and is process well-behaved. For every \texttt{keygen}-realizable deployment (with totals $\Nid,\Nspk,\Nopk,\Nsend,\Nsendopk \le 2^{32}$, one signed-prekey bundle per party $N_{\mathrm{recv}}=1$, at most 100 one-time prekeys per party, fixed plaintext length $\ell < 10^6$, epoch cap $q_{\mathrm{ep}}$, and query profile $(q_{\mathrm{hs}},\qon,\qst,(q_k)_{k<\qst})$ with $2(q_k+1)+25002 < 2^{32}$), every admissible word-RAM budget $(w,n,T_A,D_A)$ ($w\in[64,192]$, $n\ge 2^{16}$), every word-RAM adversary $A$ respecting the budget and using honest uniform SPQR send coins, assuming the Kyber1024 per-target public-key collision bound ($\le 2^{-255}$), any Kyber1024 noise-idealization gap $\eps$ (setting $\delta_{\mathrm{kem}} = \eps + 2^{-112}$) and any ML-KEM-768 decapsulation failure bound $\delta_{\mathrm{spqr}}$:}
\begin{enumerate}[leftmargin=1.6em]
  \item \emph{Standard-model bound:}
  \[
  \begin{aligned}
    \advB(A) \;\le\;& 2\,\mathsf{InSec}_{\KI,\mathrm{real}}(T_{\KI}, D_B)
      + \sum_{k<\qst}\mathsf{Sess}\bigl(q_{\mathrm{ep}}, q_k, 2^{-250}; \mathbf{E}(T_{\mathrm{sess}}, D_{\mathrm{sess}})\bigr) \\
    &+\; 2\,n_{\mathrm{send}} n_{\mathrm{spk}}\,\delta_{\mathrm{kem}}
      + 2\,q_{\mathrm{DR}}\,\delta_{\mathrm{spqr}}
      + 2\,\eps_{\mathrm{ntt}}(A),
  \end{aligned}
  \]
  \emph{where $D_B = 2^{10}D_A + 2^{29}$, $D_{\mathrm{sess}} = 2^{10}D_A + 2^{33}$, $n_X = \min(\qon,N_X)$ (so $n_{\mathrm{send}}n_{\mathrm{spk}} \le \Nsend\Nspk$), $\eps_{\mathrm{ntt}}(A)$ is the probability that $A$'s execution triggers a non-terminating \texttt{SampleNTT} seed, and the simplified main-paper term $2\,\eps_{\mathrm{mlkem}}(A)$ specializes under honest uniform send coins to $2\,q_{\mathrm{DR}}\,\delta_{\mathrm{spqr}}$.}
  \item \emph{Random-oracle handshake:} \emph{if $n \le 2^{20}$ and replacing real handshake HKDF with a shared lazy random oracle over domain-separated primitive queries shifts handshake advantage by at most $\eps_{\mathrm{ro}}$ over $(T_{\KI}, D_B)$ attackers, then Clause~1 holds with $\mathsf{InSec}_{\KI,\mathrm{real}}(T_{\KI}, D_B)$ replaced by}
  \[
    \beta_{\KI}(T_{\mathrm{prim}}, D_{\mathrm{prim}}) + n_{\mathrm{send}}' n_{\mathrm{spk}}'\,\delta_{\mathrm{kem}} + \eps_{\mathrm{ro}},
  \]
  \emph{where $D_{\mathrm{prim}} = 2^{10}D_A + 2^{31}$ and $n_X' = \min(\qon + 2\min(\qst,\Nsend), N_X)$ are the active counts for the promoted handshake reduction.}
\end{enumerate}

\paragraph{Proof sketch.}
Lemma~\ref{lem:refine} gives byte-exact correctness and freedom from memory exhaustion for every \texttt{keygen}, \texttt{init}, \texttt{send} and \texttt{recv} step outside \texttt{SampleNTT} divergence, establishing process well-behavedness. A probabilistic coupling then links $G(\Sigma_{\mathrm{bin}})$ to $G(\Sigma^{H_{\mathrm{lib}}}_{\mathrm{model}})$ via the invariant that every party directory encodes the corresponding reachable model state; the coupling breaks only on an honest Kyber1024 decapsulation failure (costing $2\,n_{\mathrm{send}}n_{\mathrm{spk}}\,\delta_{\mathrm{kem}}$) or a \texttt{SampleNTT} abort (costing $2\,\eps_{\mathrm{ntt}}(A)$). A word-RAM adapter maps $A$ to a model adversary $A'$, and applying Lemma~\ref{lem:comp} in a game halted at the first ML-KEM-768 failure (charging $2\,q_{\mathrm{DR}}\,\delta_{\mathrm{spqr}}$ once under honest send coins) gives Clause~1; linking Lemma~\ref{lem:pqxdh} gives Clause~2. In Clause~2, $\delta_{\mathrm{kem}}$ enters twice: once in the executable-to-model coupling and once inside the handshake reduction.\hfill$\square$

\paragraph{Concrete $T_A = 2^{64}$ benchmark corollaries and numerical regimes.}
As a non-vacuity check and a target for bug injection, we prove two concrete corollaries instantiating Clauses~1 and~2 on \signalcli at $T_A = 2^{64}$ (Supplementary Table~\ref{tab:benchmark-params}). Under standard numerical hardness assumptions, both corollaries establish process well-behavedness and $\advB(A) \le 1/4$ for every plaintext length $\ell \le 1{,}024$~bytes, with an exact summed bound of about $2^{-17.95}$. Supplementary Table~\ref{tab:benchmark-regimes} evaluates the Clause~2 Curve25519 Gap-DH term across moderate and extreme query regimes.

\begin{table}[tbp]
\centering\footnotesize
\renewcommand{\arraystretch}{1.15}
\newcolumntype{Y}{>{\raggedright\arraybackslash}X}
\begin{tabularx}{\linewidth}{@{}>{\bfseries\raggedright}p{0.23\linewidth}Y@{}}
\toprule
\textbf{Benchmark component} & \textbf{Concrete values in the $T_A = 2^{64}$ corollaries} \\
\midrule
Deployment workload & $\Nid = 1{,}024$ parties (each with 1 SPK/PQPK bundle, 8 OPKs, 4 no-OPK receives, 16 OPK sends and 4 no-OPK sends); $q_{\mathrm{hs}} = 1{,}024$ handshake queries ($\qon = 256$ online); $\qst = 16$ promoted sessions with $q_k = 64$ queries and $q_{\mathrm{ep}} = 16$ epochs each ($q_{\mathrm{DR}} = 1{,}024$); plaintext length $\ell \le 1{,}024$~bytes. \\
Adversary & Word width $w = 128$, query wire cap $n = 2^{16}$, step budget $T_A = 2^{64}$, advice budget $D_A = 2^{32}$. \\
Derived reduction budgets & $T_{\KI}, T_{\mathrm{sess}} \le 2^{65}$, $T_{\mathrm{prim}} \le 2^{66}$, $D_B, D_{\mathrm{prim}}, D_{\mathrm{sess}} \le 2^{43}$, $q_{\mathrm{ddh}} = 1{,}409{,}504 \approx 2^{20.43}$. \\
Assumed hardness margins & Curve25519 Gap-DH/Gap-Sig/CKA, Kyber1024 SH-CR and 256-bit SHA-256/HMAC/HKDF primitives $\le 2^{-64}$; multi-slot wire OT-CCA $\le 2^{-40}$; five 8-byte MAC-regularity units $\le 2^{-48}$; $\eps = 2^{-112}$ ($\delta_{\mathrm{kem}} = 2^{-111}$); $\delta_{\mathrm{spqr}} = 2^{-128}$; $\eps_{\mathrm{ntt}} \le 2^{-40}$; Clause~1 real-HKDF PQXDH $\le 2^{-32}$ or Clause~2 $\eps_{\mathrm{ro}} = 2^{-32}$. \\
Resulting guarantee & Process well-behavedness and $\advB(A) \le 1/4$ (exact summed bound $\approx 2^{-17.95}$). \\
\bottomrule
\end{tabularx}
\caption{\textbf{Parameters of the concrete $T_A = 2^{64}$ benchmark corollaries.} Both corollaries are proved in Lean on the pinned executable \signalcli and serve as the refutation target for the computational bug-injection experiments (Methods).}
\label{tab:benchmark-params}
\end{table}

\begin{table}[tbp]
\centering\footnotesize
\renewcommand{\arraystretch}{1.15}
\begin{tabularx}{\linewidth}{@{}>{\raggedright\arraybackslash}Xrrrrr@{}}
\toprule
\textbf{Regime (setup and query profile)} & $T_A$ & $w_{\min}$ & CLI $T_{\mathrm{prim}}$ & Gap-DH term & \textbf{Status} \\
\midrule
Benchmark ($\Nid=1024$, $\qon=256$, $q_{\mathrm{ro}}=1024$, $\qst=16$, $q_k=64$) & $2^{64}$ & 128 & $2^{65.59}$ & $2^{-101.48}$ & Non-vacuous \\
Team moderate ($\Nid=2^{10}$, $\qon=2^{14}$, $q_{\mathrm{ro}}=2^{20}$, $\qst=2^{10}$, $q_k=2^{8}$) & $2^{60}$ & 89 & $2^{69.55}$ & $2^{-81.95}$ & Non-vacuous \\
Deployment split ($\Nid=2^{20}$, $\qon=2^{18}$, $q_{\mathrm{ro}}=2^{24}$, $\qst=2^{12}$, $q_k=2^{8}$) & $2^{60}$ & 98 & $2^{77.17}$ & $2^{-57.57}$ & Non-vacuous \\
Deployment unsplit ($\Nid=2^{20}$, $\qon=q_{\mathrm{ro}}=2^{22}$, $\qst=2^{14}$, $q_k=2^{8}$) & $2^{60}$ & 94 & $2^{84.21}$ & $2^{-36.24}$ & Non-vacuous \\
Deployment extreme ($\Nid=2^{20}$, $\qon=q_{\mathrm{ro}}=2^{40}$, $\qst=2^{20}$, $q_k=2^{10}$) & $2^{60}$ & 130 & $2^{119.92}$ & $2^{+48.93}$ & Qualitative \\
Deployment $q_{\mathrm{ro}}=2^{64}$ ($\Nid=2^{20}$, $\qon=2^{20}$, $q_{\mathrm{ro}}=2^{64}$, $\qst=2^{14}$, $q_k=2^{8}$) & $2^{64}$ & 178 & $2^{117.80}$ & $2^{+27.67}$ & Qualitative \\
\bottomrule
\end{tabularx}
\caption{\textbf{Concrete Curve25519 numerical regimes for Clause~2.} Evaluated conservatively at 1 word-RAM step = 1 Curve25519 group operation ($n=2^{16}$, $\ell=1024$) using uniform Pollard-rho estimates $\eps_{\mathrm{rho}}(T, q_{\mathrm{ddh}}) \approx (T^2 + q_{\mathrm{ddh}})/2^{252}$. Under non-uniform Corrigan-Gibbs--Kogan estimates $\approx (S T^2 + T^2 + q_{\mathrm{ddh}})/2^{252}$ with $S = D_{\mathrm{prim}}$, the benchmark Gap-DH term remains $2^{-59.48} \ll 1$. Moderate query regimes are non-vacuous; extreme $q=2^{40}\text{--}2^{64}$ regimes remain qualitative due to quadratic reduction overhead.}
\label{tab:benchmark-regimes}
\end{table}

\paragraph{Companion standard-model post-quantum HNDL theorem.}
To cover post-quantum harvest-now, decrypt-later secrecy computationally on the same executable \signalcli, we also prove an unconditional end-to-end word-RAM-to-word-RAM companion HNDL theorem (stated over the \texttt{init}/\texttt{send}/\texttt{recv} refinement interface of Lemma~\ref{lem:refine}, prior to the \texttt{keygen} bootstrap layer). Its game provides an oracle handing the adversary all honest Curve25519 identity, signed-prekey, one-time-prekey and ephemeral secret scalars, while disabling all random-oracle queries. With no random-oracle, classical Diffie--Hellman, XEdDSA, CKA or Kyber1024 SH-CR assumptions, the theorem reduces handshake and pre-compromise session confidentiality directly to word-RAM Kyber1024 indistinguishability under chosen-ciphertext attacks (IND-CCA), standard-model HKDF pseudorandomness and the seven symmetric session primitives (plus key-collision, Kyber1024/ML-KEM-768 decapsulation-failure and \texttt{SampleNTT} divergence terms). At the PQXDH layer, a hybrid companion theorem shows that whenever both classical DH and post-quantum PQPK freshness hold, advantage is bounded unconditionally by the standard-model HNDL bound and tightened to $\min(\text{classical}+\eps_{\mathrm{ro}},\,\text{HNDL})$ under a hybrid random-oracle witness.

\subsection{Cryptographic Assumptions and Execution Environment}
\label{app:assm}

\paragraph{Joint security of X25519 and XEdDSA.}
Because \libsignal reuses a single Curve25519 scalar per party for both X25519 key agreement and XEdDSA prekey signatures~\cite{perrin2016xeddsa}, Lemma~\ref{lem:pqxdh} and Clause~2 of Theorem~\ref{thm:main} adopt standard joint-security assumptions~\cite{degabriele2012joint,thormarker2021ed25519}: XEdDSA EUF-CMA with an X25519 DDH oracle, and single-pair X25519 Gap-DH with an XEdDSA signing oracle on the first challenge key. Outside the trusted base, we mechanize SHA-512 random-oracle reductions from both joint assumptions to standalone X25519 Gap-DH (\autoref{app:xeddsa-rom}), but Theorem~\ref{thm:main} retains the joint assumptions to avoid the Forking Lemma's square-root loss across $\Nid$ identities and to avoid assuming a SHA-512 random oracle.

\paragraph{Proved versus assumed primitive premises.}
When Theorem~\ref{thm:main} instantiates the framework with \libsignal's concrete Curve25519/XEdDSA and round-3 Kyber1024 routines, nearly all auxiliary algebraic and well-formedness premises (W1--W5, the X25519 $2^{-250}$ collision bound in W6, and P1, P2, P4--P10) are \emph{proved in Lean} rather than assumed. Only three non-hardness conditions remain on the theorem: plaintext length $\ell < 10^6$ (P3), the Kyber1024 per-target public-key collision bound $\le 2^{-255}$ (second half of W6), and the Kyber1024 noise-idealization margin $\eps$ giving $\delta_{\mathrm{kem}} = \eps + 2^{-112}$ (plus $\delta_{\mathrm{spqr}}$ for ML-KEM-768).

\paragraph{Execution environment.}
Because no routine is hooked, the only trusted environment assumptions are the Arm/Linux semantics (\autoref{app:aarch64}) and fixed process-launch conditions: each call runs as a fresh, non-setuid process at fixed segment virtual addresses (no address-space layout randomization, ASLR), with only \texttt{stdin}/\texttt{stdout}/\texttt{stderr} open, an empty environment, a constant clock at the UNIX epoch, default signal dispositions, an 8~MiB stack at a fixed top address, 1~GiB available physical memory, 16 zero bytes in the kernel random vector (routing all randomness through \texttt{coins}), and pinned Armv8.2-A capability flags (\texttt{AT\_HWCAP = 0x2319fb}, \texttt{AT\_HWCAP2 = 0}, enabling hardware AES, SHA-256/512, \texttt{PMULL} and \texttt{LSE}).

\subsection{Restrictions, Scope and Reproducible Build}
\label{app:limitations}

\paragraph{Game and adversary restrictions.}
Beyond the limitations noted in \autoref{sec:limitations}, three game-level details bear emphasizing. First, in ACD19's original game the adversary may choose send coins, which SPQR uses as 64-byte ML-KEM-768 keygen seeds or 32-byte encapsulation randomness; against a non-uniform word-RAM attacker with $D_A \ge 768$~bits of advice, hardcoding a single 96-byte failing $(\text{seed}_{64}, m_{32})$ pair would force ML-KEM failure probability to~$1$ in two queries. Our word-RAM theorems therefore require honest uniform SPQR send coins, yielding the linear failure term $2\,q_{\mathrm{DR}}\,\delta_{\mathrm{spqr}}$. Second, revealing a responder's signed-prekey secret or corrupting an initiator's identity key before the responder's first accept in a promoted instance gates \emph{only that instance's} subsequent ratchet queries to a default answer (earlier wins still count, and unrelated sessions are unaffected); this excludes key-compromise impersonation (KCI) prekey forgeries while Alice's session remains fresh. Third, receive coins are honest, the responder does not send first in epoch~0, injected ratchet keys lie in the prime-order subgroup, state corruption is disallowed before the initiator reaches epoch~10 (because \libsignal caches up to five prior receiver chains), there are no self-sessions, Bob's handshake Kyber prekey in the computational game is his last-resort key, and the handshake game registers adversarial secret keys with no randomness reveals and an uncorrupted peer at session start.

\paragraph{8-byte MAC scaling.}
Because \libsignal truncates message authentication tags to 8~bytes, any computational bound carries a statistical floor scaling with $2^{-64}$. By grouping all message-encryption slots into one multi-slot wire OT-CCA game and bucketing non-honest decryption forgeries by epoch, our per-session MAC floor grows linearly in $q_k$ and $q_{\mathrm{ep}}$: $(92\,q_{\mathrm{ep}} + 96)\,q_k\,2^{-64}$ for $q_{\mathrm{ep}} \ge 1$ ($112\,q_k\,2^{-64}$ at $q_{\mathrm{ep}} = 0$), summed over promoted sessions. This evaluates to about $2^{-17.47}$ for $2^{20}$ sessions of 1{,}024 messages and epochs, approaching~$1$ only near $q_k \approx 4.5\times 10^8$ when $q_{\mathrm{ep}} = q_k$.

\paragraph{Executable scope and reproducible build.}
Accepted prekey messages are modeled in canonical protobuf encoding, malformed and untyped non-matching prekey messages are proved rejected, and party addresses in the computational game use fixed device identifier \texttt{device = 1}. The verified executable \signalcli (1{,}523{,}448 bytes, about 985~KB code and 246{,}000 instructions, shared by both computational and symbolic theorems) is built reproducibly from unmodified \libsignal v0.105.4 and \texttt{spqr} v1.6.0 using stock \texttt{rustc}~1.98.1 (\texttt{aarch64-unknown-linux-musl}, release profile, single codegen unit, \texttt{panic=abort}) and stock \texttt{rust-lld} (\texttt{--no-relax --build-id=none}), statically linked against \texttt{musl} without stubs or patches. Production mobile builds using other compiler flags, linkers or OS interfaces lie outside formal scope.

\subsection{Well-Formedness Conditions of Handshake Primitives}
\label{app:wf}

Lemma~\ref{lem:pqxdh} quantifies over abstract handshake primitives satisfying W1--W6 below (quantifying over all 32-byte adversarial X25519 inputs, including small-order and twist points). In Theorem~\ref{thm:main}, W1--W5 and the X25519 half of W6 are proved in Lean for \libsignal's concrete primitives; only the Kyber1024 public-key collision bound in W6 remains a premise.
\begin{itemize}[leftmargin=2.8em]
  \item[W1] \emph{Lengths and totality.} All primitives output expected byte lengths; Kyber1024 encapsulation and decapsulation succeed on well-sized inputs; SPQR initialization succeeds.
  \item[W2] \emph{Reference agreement.} SHA-512, session-key HKDF, root/chain/message KDFs, AES-256-CBC-HMAC, XEdDSA verification and X25519 canonicity checks match their Lean reference definitions.
  \item[W3] \emph{X25519 algebraic laws.} Clamping invariance; commutativity on base-point products; non-zero base-point outputs; scalar-independence of zero outputs; canonical preservation; cofactor-8 commutativity; identity of signing and X25519 public keys; symmetry and consistency of the Gap-DH oracle.
  \item[W4] \emph{Cofactor projection.} Idempotence of prime-order subgroup projection; dependence of X25519 outputs only on projections; scalar equivalence for on-curve inputs; injectivity on canonical keys; 32-byte domain of projections.
  \item[W5] \emph{Functional correctness.} AES-256 and AEAD decryption inverts encryption; XEdDSA verifies honest signatures; matching SPQR initial send and receive states produce salts $\le 32$~bytes.
  \item[W6] \emph{Key collisions.} A fresh X25519 public key matches a target projection with probability $\le 2^{-250}$ (tight for clamped scalars; proved in Lean), and a fresh Kyber1024 public key equals a target key with probability $\le 2^{-255}$ (2-way seed collisions under SHA3-512 occur with probability $\approx 0.39$, whereas 3-way collisions have probability $\approx 2^{-258.6}$, making $2^{-255}$ tight per target). These yield the two collision fractions in $\beta_{\KI}$.
\end{itemize}

\subsection{Session Primitive Premises and Random-Oracle Idealization}
\label{app:prem}

Lemma~\ref{lem:session} quantifies over an abstract Diffie--Hellman group $(\mathsf{Pt}, 0, \mathsf{base}, \mathsf{dh})$ with KDF encoding $\mathsf{enc}:\mathsf{Pt}\to\{0,1\}^{256}$ and wire codec $(\mathsf{encT},\mathsf{decT})$ satisfying P1--P10. For Theorem~\ref{thm:main}'s concrete instantiation, P1, P2 and P4--P10 are proved in Lean on Curve25519's prime-order subgroup (order $L = 2^{252}+27742317777372353535851937790883648493$, $|\mathsf{Pt}|=(L+1)/2>2^{251}$, $\delta=2^{-250}$); only P3 ($\ell < 10^6$) remains a parameter constraint.
\begin{itemize}[leftmargin=3.8em]
  \item[P1] ML-KEM-768's first encapsulation step succeeds on every 64-byte header.
  \item[P2] AES-256-CBC decryption inverts encryption: $\mathsf{D}_k(\mathsf{E}_k(x)) = x$.
  \item[P3] Fixed plaintext length satisfies $\ell < 10^6$.
  \item[P4] $\mathsf{dh}$ commutes: $\mathsf{dh}(a,\mathsf{dh}(b,\mathsf{base})) = \mathsf{dh}(b,\mathsf{dh}(a,\mathsf{base}))$.
  \item[P5] $\mathsf{dh}$ realizes the model's X25519 function: injective 32-byte $\mathsf{enc}$ with $\mathsf{enc}(0)=0^{256}$, $\mathsf{base}\ne 0$, clamping invariance, $P\ne 0 \Rightarrow \mathsf{dh}(x,P)\ne 0$, and $\mathsf{encT}(P)$ carries bytes $\mathsf{enc}(P)$.
  \item[P6--P7] $\mathsf{decT}(\mathsf{encT}(P)) = P$ (implying injectivity of $\mathsf{encT}$).
  \item[P8] $\mathsf{encT}(P)$ is never the dummy key $(\mathtt{0xff})^{32}$.
  \item[P9] $\mathsf{dh}(x,0) = 0$.
  \item[P10] Uniform kernel across scalars: $\mathsf{dh}(x,Q)=\mathsf{dh}(x,Q') \iff \mathsf{dh}(s,Q)=\mathsf{dh}(s,Q')$.
\end{itemize}
Including nonzero torsion or twist points in $\mathsf{Pt}$ would violate P5 under clamped scalars ($c=8m$) or let an attacker distinguish CKA with advantage $\ge 7/8$, so $\mathsf{Pt}$ must be the prime-order subgroup. Joint satisfiability of W1--W6 and P1--P10 with $\delta=2^{-250}$ is proved in Lean.

\paragraph{Random-oracle idealization (Clause~2 only).}\label{app:gaps}
Clause~2 of Theorem~\ref{thm:main} adds one hypothesis, \textbf{G1}: replacing concrete handshake HKDF-SHA256 with a shared lazy random oracle across the handshake and domain-separated primitive queries shifts advantage by at most $\eps_{\mathrm{ro}}$ over $(T_{\KI}, D_B)$ word-RAM attackers. In an idealized black-box random-oracle model (ROM) where HKDF is independent of the adversary's advice, $\eps_{\mathrm{ro}} = 0$. Against fixed concrete SHA-256 with non-uniform advice $D_B \ge 768$~bits, an attacker can hardcode a single concrete HKDF input-output pair in its program, so Clause~2 should be read in the idealized black-box ROM while Clause~1 gives a standard-model bound with no ROM assumption.

\subsection{Breakdown of the Single-Session Bound \texorpdfstring{$\mathsf{Sess}$}{Sess}}
\label{app:sess}

In Lemma~\ref{lem:session} and Theorem~\ref{thm:main}, the single-session bound $\mathsf{Sess}(q_{\mathrm{ep}}, q, \delta; \mathbf{E})$ is a closed-form algebraic expression combining eight standalone word-RAM primitive insecurities $\mathbf{E}$, five 8-byte MAC-regularity suprema and three X25519 group-collision terms. Supplementary Table~\ref{tab:sess-terms} maps each component to its role in the multi-hop proof before giving the exact formulas.

\begin{table}[tbp]
\centering\footnotesize
\renewcommand{\arraystretch}{1.15}
\newcolumntype{Y}{>{\raggedright\arraybackslash}X}
\begin{tabularx}{\linewidth}{@{}>{\raggedright\arraybackslash}p{0.21\linewidth}>{\raggedright\arraybackslash}p{0.23\linewidth}Y@{}}
\toprule
\textbf{Term} & \textbf{Primitive / event} & \textbf{Role in the single-session proof} \\
\midrule
\multicolumn{3}{@{}l}{\emph{Eight computational primitive insecurities in $\mathbf{E} = (E_{\mathrm{cka}}, \dots, E_{\mathrm{exp}})$}} \\[1pt]
$E_{\mathrm{cka}}$ & DH-based CKA ($\Delta_{\mathrm{CKA}}=1$) & Post-compromise healing of ratchet DH secrets in ACD19 Fig.~8 authenticity/privacy and hidden-salt hops. \\
$E_{\mathrm{pp}}$ & Root KDF (PRF-PRNG) & Pseudorandomness of root and chain updates across epochs after a healed CKA step. \\
$E_{\mathrm{chain}}$ & Chain KDF (PRG) & Forward secrecy of symmetric chain advancement across $m(q')=2q'+25001$ slots. \\
$E_{\mathrm{salt}}$ & HKDF salt mixing (PRF) & Pseudorandomness of mixing the SPQR message key (salt) with the Double Ratchet message key. \\
$E_{\mathrm{wire}}$ & Multi-slot wire OT-CCA & One-time CCA security of AES-256-CBC + 8-byte HMAC, grouped across all slots to avoid a per-slot $m(q')$ MAC penalty. \\
$E_{\mathrm{root}}$ & Root KDF on fixed input (PRG) & Transitions from uniform handshake start and epoch-0 key material into the ACD19 ratchet core. \\
$E_{\mathrm{ext}}$ & HKDF-Extract (PRF) & Signed-prekey swap hops isolating the responder's leaked initial signed prekey from later root keys. \\
$E_{\mathrm{exp}}$ & HKDF-Expand (PRG) & Nine-step hybrid inside the SPK-swap hop separating derived root and chain outputs. \\
\addlinespace
\multicolumn{3}{@{}l}{\emph{Statistical 8-byte MAC-regularity and X25519 collision terms}} \\[1pt]
$\mu$, $\mu_0$ & Uniform message/chain MAC hit & Worst-case acceptance probability of a fixed wire under a uniform message key ($\mu$) or $c$-step chain key ($\mu_0$); ideally $2^{-64}$. \\
$\sigma$, $\sigma_{\mathrm{Pt}}$, $\gamma_{\mathrm{fresh}}$ & Spurious DH / HKDF-Expand MAC tests & Bounds spurious ratchet or epoch-start acceptance on evicted keys or arbitrary non-zero points ($\sigma$ scales as $q\,q_{\mathrm{ep}}$, $\sigma_{\mathrm{Pt}},\gamma_{\mathrm{fresh}}$ as $q$). \\
$\delta$, $\gamma_{\mathrm{coll}}$, $\gamma_{\mathrm{create}}$, $\gamma_{\mathrm{guess}}$ & X25519 group collisions & Probability of DH key or product collisions ($\delta=2^{-250}$ for clamped X25519; each $\gamma$ term is $\le q\cdot 2^{-244}$, proved unconditionally in Lean). \\
\bottomrule
\end{tabularx}
\caption{\textbf{Components of the closed-form single-session bound $\mathsf{Sess}$.} The proof follows ACD19~\cite{alwen2019doubleratchet} (Fig.~8 authenticity and privacy, plus forward-secure AEAD slots) extended with two \libsignal-specific outer layers: signed-prekey swap hops (for the leaked responder signed prekey) and hidden-salt hops (for SPQR salt mixing).}
\label{tab:sess-terms}
\end{table}

\paragraph{Structure and exact equations.}
In ACD19's proof strategy, the reduction guesses the adversary's last compromise epoch $t_L$ prior to a target epoch~$t$ (writing $t_L = -\infty$ if no prior compromise occurred); after one unmanipulated Diffie--Hellman round trip, secrecy recovers by the healing epoch $\mathrm{heal}(t_L) = t_L + 2$ (with $\mathrm{heal}(-\infty) = 0$). Let $T(t) = \{-\infty\} \cup \{0,\dots,t-3\}$ and $T_4(t) = \{-\infty\} \cup \{0,\dots,t-4\}$ denote the admissible last-leak guesses. Within each epoch's forward-secure authenticated encryption (FS-AEAD) chain, at most $q' = \min(2q, q+2)$ queries touch $m(q') = 2q' + 25001$ active message slots (where $25001$ equals \libsignal's single-message forward-jump limit plus one, distinct from the 2{,}000-key per-chain cache limit). Grouping wire OT-CCA across all slots keeps the 8-byte MAC forgery term outside the $m(q')$ sum:
\begin{align*}
  \mathrm{FS}_0(q', \mathbf{E}) &= m(q')\,(E_{\mathrm{chain}} + 2\,E_{\mathrm{salt}}) + 2\,E_{\mathrm{wire}}, \\
  \mathrm{FS}_{\mathrm{priv}}(q', q, \mathbf{E}) &= 2\,\mathrm{FS}_0(q', \mathbf{E}) + 4\,q\,\mu.
\end{align*}
Summing over guessed compromise epochs yields the ACD19 Figure~8 authenticity ($\mathrm{F8A}$), Figure~8 privacy ($\mathrm{F8P}$) and SPQR hidden-salt ($\mathrm{HS}$, separating boundary offsets $d\in\{2,3\}$ from earlier leaks in $T_4$) blocks:
\begin{align*}
  \mathrm{F8A} &= 2 \sum_{t_L \in T(q_{\mathrm{ep}}+2)} \Bigl(E_{\mathrm{cka}}
    + \sum_{\mathrm{heal}(t_L) \le t < q_{\mathrm{ep}}+3} \bigl(2\,E_{\mathrm{pp}} + (q+1)\,\mathrm{FS}_0(q',\mathbf{E})\bigr)
    + 8\,q\,\mu\Bigr), \\
  \mathrm{F8P} &= 2 \sum_{i < q_{\mathrm{ep}}+2} \Bigl(|T(i)|\,(4\,E_{\mathrm{cka}} + 2\,E_{\mathrm{pp}})
    + 3\,\mathrm{FS}_{\mathrm{priv}}(q', q, \mathbf{E})\Bigr), \\
  \mathrm{HS} &= \sum_{d\in\{2,3\}} \sum_{d \le t < q_{\mathrm{ep}}+3}
      \bigl(E_{\mathrm{cka}} + E_{\mathrm{pp}} + q\,\mathrm{FS}_0(q',\mathbf{E}) + 2\,q\,\mu\bigr) \\
    &\quad + 2 \sum_{t_L \in T_4(q_{\mathrm{ep}}+2)} \Bigl(E_{\mathrm{cka}}
      + \sum_{\mathrm{heal}(t_L)\le t < q_{\mathrm{ep}}+3} \bigl(E_{\mathrm{pp}} + 2\,q\,\mathrm{FS}_0(q',\mathbf{E})\bigr)
      + 4\,q\,\mu\Bigr) \\*
    &\quad + \sigma + (q_{\mathrm{ep}}+1)(q_{\mathrm{ep}}+2)\,\delta.
\end{align*}
Combining the ACD19 uniform-start core $U$ with the three outer signed-prekey swap hops (including nine hybrid steps of HKDF-Expand and HKDF-Extract) gives:
\begin{align*}
  \rho &= \sigma_{\mathrm{Pt}} + \sigma + (q_{\mathrm{ep}}+2)(q + q_{\mathrm{ep}} + 2)\,\delta, \\
  U &= 2\,\mathrm{F8A} + \mathrm{F8P} + 2\,\rho + 2\,(E_{\mathrm{root}} + q\,\mu_0) + 2\,\mathrm{HS} + 2\,E_{\mathrm{root}}, \\
  \mathsf{Sess}(q_{\mathrm{ep}}, q, \delta; \mathbf{E}) &= U + 4\,E_{\mathrm{ext}}
    + 2\bigl(q\,\mu_0 + 9\,(E_{\mathrm{exp}} + E_{\mathrm{ext}}) + \gamma_{\mathrm{create}} + \gamma_{\mathrm{fresh}} + \gamma_{\mathrm{coll}} + \gamma_{\mathrm{guess}}\bigr),
\end{align*}
where $\gamma_{\mathrm{coll}} = (q+1)\max_{a,T}\Pr_r[\mathsf{dh}(a,\mathsf{dh}(r,\mathsf{base}))=\mathsf{dh}(a,T)]$, $\gamma_{\mathrm{create}} = 48q\max_{T,Q\ne 0}\Pr_r[\mathsf{dh}(r,T)=Q]$ and $\gamma_{\mathrm{guess}} = 6q\max_P\Pr_x[\mathsf{dh}(x,\mathsf{base})=P]$. Collecting all $\mu$, $\mu_0$, $\sigma$, $\sigma_{\mathrm{Pt}}$ and $\gamma_{\mathrm{fresh}}$ terms (whose per-query MAC-hit units are each $\le 2^{-64}$ for an ideal 8-byte MAC) yields the linear MAC floor $(92\,q_{\mathrm{ep}} + 96)\,q\cdot 2^{-64}$ for $q_{\mathrm{ep}}\ge 1$ ($112\,q\cdot 2^{-64}$ at $q_{\mathrm{ep}}=0$).

\subsection{SHA-512 Random-Oracle Reductions for XEdDSA}
\label{app:xeddsa-rom}

Outside the trusted base, we mechanize SHA-512 random-oracle reductions from our two joint X25519/XEdDSA assumptions to standalone X25519 Gap-DH modulo the cofactor~8 for \libsignal's randomized XEdDSA signer~\cite{perrin2016xeddsa,thormarker2021ed25519,brendel2021ed25519}. The Curve25519/Ed25519 subgroup prime is $L = 2^{252} + 27742317777372353535851937790883648493$. Under \autoref{app:wf} and an abstract prime-order group-algebra witness pairing the Montgomery and Edwards encodings over $\mathbb{Z}/L\mathbb{Z}$, we prove sign-then-verify correctness for both concrete SHA-512 and a lazy SHA-512 random oracle, showing that this signer preserves W1--W6.

Let $r_{\mathrm{wide}} = 2^{512} \bmod L$ and $\delta_{\mathrm{wide}} = r_{\mathrm{wide}}(L - r_{\mathrm{wide}})/(L\cdot 2^{512}) < 2^{-261}$ be the statistical distance between a 512-bit digest reduced modulo~$L$ and uniform $\mathbb{Z}/L\mathbb{Z}$. For an adversary making $q_{\mathrm{ro}}$ direct SHA-512 queries, $q_{\mathrm{ver}}$ verification queries, $q_{\mathrm{psig}}$ primitive signing queries and $q_S$ challenger signing queries, set $q_H = q_{\mathrm{ro}} + q_{\mathrm{ver}} + q_{\mathrm{psig}}$ and define
\[
  \Delta_{\mathrm{sim}}(q_S, q_H) = \frac{q_S(2q_H + 3q_S)}{2^{512}} + q_S\,\delta_{\mathrm{wide}} + \frac{q_S(q_S + q_H)}{L},
  \qquad
  \Delta_{\mathrm{mod}}(q_H) = (q_H + 1)\,\delta_{\mathrm{wide}}.
\]
Programming the Fiat--Shamir oracle gives two reductions from Gap-DH with a signing oracle to standalone X25519 Gap-DH: a single-run reduction $B_1$ guessing the Edwards sign bit ($q_{\mathrm{ddh}}(B_1) \le q_{\mathrm{ddh}}(A)$) and a two-run DDH-checked reduction $B_1'$ ($q_{\mathrm{ddh}}(B_1') \le 2q_{\mathrm{ddh}}(A) + 1$):
\begin{align*}
  \Adv^{\mathrm{GapDH+Sign}}_{\mathrm{RO}}(A) &\le 2\,\Adv^{\mathrm{GapDH}}(B_1) + \Delta_{\mathrm{sim}}(q_S, q_H), \\
  \Adv^{\mathrm{GapDH+Sign}}_{\mathrm{RO}}(A) &\le \Adv^{\mathrm{GapDH}}(B_1') + \Delta_{\mathrm{sim}}(q_S, q_H).
\end{align*}
For XEdDSA EUF-CMA with a DDH oracle, rewinding $A$ at its target challenge query via the VCVio general Forking Lemma~\cite{vcvio} ($q_{\mathrm{ddh}}(B_2) \le 2q_{\mathrm{ddh}}(A)$), extracting the secret scalar modulo~$L$ by 2-special soundness and lifting it to a clamped 32-byte X25519 scalar establishes both the quadratic bound
\[
  \eps'\Bigl(\frac{\eps'}{q_H+1} - \frac{1}{L}\Bigr) \le 2\,\Adv^{\mathrm{GapDH}}(B_2),
  \qquad
  \eps' = \max\bigl(0,\,\Adv^{\mathrm{Sig+DDH}}_{\mathrm{RO}}(A) - \Delta_{\mathrm{sim}}(q_S,q_H) - \Delta_{\mathrm{mod}}(q_H)\bigr),
\]
and the closed-form bound
\[
  \Adv^{\mathrm{Sig+DDH}}_{\mathrm{RO}}(A) \le \sqrt{2(q_H+1)\,\Adv^{\mathrm{GapDH}}(B_2)} + \frac{q_H+1}{L} + \Delta_{\mathrm{sim}}(q_S, q_H) + \Delta_{\mathrm{mod}}(q_H).
\]
A concrete group model over $\mathbb{Z}/L\mathbb{Z}$ witnesses joint satisfiability of \autoref{app:wf} and the curve-algebra witness, which is also instantiated directly for the concrete $\mathrm{GF}(2^{255}-19)$ model of Theorem~\ref{thm:main}; known-answer tests over $\mathrm{GF}(2^{255}-19)$ with FIPS~180-4 SHA-512 match \libsignal v0.105.4 test vectors byte for byte. Three boundaries separate these standalone reductions from Theorem~\ref{thm:main}: (a)~\autoref{app:wf} does not pin signing to a specific reference signer (though Theorem~\ref{thm:main}'s concrete witness uses the reference XEdDSA signer); (b)~the executable runs concrete SHA-512 rather than a lazy random oracle; and (c)~the Forking Lemma's square-root loss makes the signature reduction qualitative at large deployment budgets ($\Nid=2^{20}$, $q_H=2^{64}$).

\section{Symbolic Security Proofs}
\label{app:sym}

\subsection{The Composed Model}
\label{app:sym-model}

Each \libsignal operation invoked by \texttt{libsignal-cli} (\texttt{keygen}, \texttt{init}, \texttt{send} and \texttt{recv}; Methods) maps to atomic transitions in DyLean's trace monad, so the Diffie--Hellman and SPQR ratchets run atomically inside \texttt{messageDecrypt} without exposing half-ratcheted state. Transitions append to a single global trace recording fresh randomness, network messages, immutable state snapshots and protocol events. Compromises, state exposures and cryptographic breaks log protocol events (such as \texttt{CompromisedIK}, \texttt{ExposedRK} and \texttt{BrokenDH}) and place any leaked secret on the network.

Supplementary Table~\ref{tab:composed-transitions} lists all 23 transitions of the composed model, which maintains long-term and prekey secrets alongside Triple Ratchet session snapshots; any transition whose guards hold may fire at any step on attacker-chosen inputs.

\begin{table}[tbp]
\centering\footnotesize
\renewcommand{\arraystretch}{1.1}
\begin{tabularx}{\linewidth}{@{}>{\ttfamily}l>{\raggedright\arraybackslash}X@{}}
\toprule
\normalfont\textbf{Transition} & \textbf{Effect on the global symbolic trace} \\
\midrule
\multicolumn{2}{@{}l}{\emph{Network, PKI and prekey upload}} \\[1pt]
Network & Attacker sends any term derivable from its current knowledge onto the network. \\
PQXDH.registerIdentity & Draws a fresh identity secret (once per party), logs honest PKI registration, publishes public/verification keys and stores long-term state. \\
PQXDH.registerCorruptIdentity & Reads an attacker-known secret (once per party), logs dishonest registration and \texttt{CompromisedIK}; stores no local state. \\
PQXDH.genSignedPrekey & Reads stored identity key, draws a signed prekey, logs upload, stores prekey state and publishes key and signature. \\
PQXDH.genPQPrekey & Reads stored identity key, draws a Kyber1024 prekey ($\mathit{PQPK}$), logs upload, stores prekey state and publishes key and signature. \\
PQXDH.genOneTimePrekey & Draws an unsigned one-time X25519 prekey, logs upload, stores prekey state and publishes the public key. \\
\addlinespace
\multicolumn{2}{@{}l}{\emph{Session start and Triple Ratchet messaging}} \\[1pt]
aliceStart & Verifies Bob's bundle (\texttt{process\_prekey\_bundle}), derives PQXDH keys, sends base key and KEM ciphertext, logs \texttt{AliceDone} and stores initial session state. \\
bobStart & Atomically runs PQXDH and decrypts the opening message (\texttt{message\_decrypt\_prekey}); consumes one-time prekey(s), logs \texttt{BobDone} and skipped seeds, and stores session state. \\
TripleRatchet.messageEncrypt & Loads current session state, draws plaintext and SPQR coins, publishes SPQR key, advances sender chain, stores updated state and sends wire message. \\
TripleRatchet.messageEncryptAbort & Loads current session state, draws a fresh plaintext on the trace and aborts without modifying state or sending a message. \\
TripleRatchet.messageDecrypt & Loads current session state (DH-ratcheting on a new key), publishes SPQR key, verifies and decrypts message, logs skipped seeds and \texttt{Received}, and updates state. \\
TripleRatchet.messageDecryptSkipped & Decrypts an out-of-order message using an unused skipped seed, publishes SPQR key, marks seed used and updates SPQR state. \\
\addlinespace
\multicolumn{2}{@{}l}{\emph{Adversarial compromises and cryptographic breaks}} \\[1pt]
TripleRatchet.exposeKey & Leaks one key (root, DH ratchet, sending chain or receiving chain) from any stored session snapshot and logs its exposure event. \\
TripleRatchet.exposeSpqr & Leaks the SPQR state from any stored session snapshot and logs \texttt{ExposedSpqr}. \\
TripleRatchet.exposeSkipped & Leaks an unused skipped message-key seed and logs \texttt{ExposedMK}. \\
PQXDH.compromiseIK & Leaks a stored identity secret and logs \texttt{CompromisedIK}. \\
PQXDH.compromiseSPK & Leaks a stored signed-prekey secret and logs \texttt{CompromisedSPK}. \\
PQXDH.compromisePQSPK & Leaks a stored Kyber-prekey ($\mathit{PQPK}$) secret and logs \texttt{CompromisedPQSPK}. \\
PQXDH.compromiseOPK & Leaks an unused one-time-prekey secret and logs \texttt{CompromisedOPK}. \\
PQXDH.breakDH & Logs \texttt{BrokenDH}, enabling quantum breaks of Diffie--Hellman and XEdDSA from this point on. \\
PQXDH.breakKEM & Logs \texttt{BrokenKEM}, enabling breaks of the KEM from this point on. \\
PQXDH.invertDH & After \texttt{BrokenDH}, reads an X25519 public key from the network and outputs its discrete-log secret. \\
PQXDH.invertKEM & After \texttt{BrokenKEM}, reads a KEM public key from the network and outputs its secret key. \\
\bottomrule
\end{tabularx}
\caption{\textbf{State transitions of the composed symbolic model.} Each transition runs atomically in DyLean. The four \texttt{TripleRatchet} messaging transitions operate on the party's current session snapshot for its role (at most one active session per party and role), whereas \texttt{exposeKey} and \texttt{exposeSpqr} may target any stored snapshot.}
\label{tab:composed-transitions}
\end{table}

\subsection{Machine-Code Events and Key-Generation Bootstrap}
\label{app:sym-events}

Symbolic executions treat each party's directory as a raw file map, starting from empty directories. Alice and Bob each run \texttt{libsignal-cli keygen} (exiting~0 with empty standard output) to generate their identity key, signed prekey, last-resort Kyber1024 prekey, $n$ one-time X25519 prekeys and $n$ one-time Kyber1024 prekeys ($0 \le n \le 100$), and then pin each other's public identity key out of band. Subsequent activity forms a sequence of machine-code events (Supplementary Table~\ref{tab:events}): invocations of \texttt{init}, \texttt{send} or \texttt{recv} (recording party, command, input, \texttt{coins}, exit code and \texttt{stdout}), session-file deletions (\texttt{clear}), and between-run attacker actions (\texttt{leak}, \texttt{breakDH}, \texttt{breakKEM}, \texttt{invertDH}, \texttt{invertKEM}). Key inversions are allowed only after the matching break event and only on honest keys created during \texttt{keygen} or drawn from a successful run's \texttt{coins}.

\begin{table}[tbp]
\centering\footnotesize
\renewcommand{\arraystretch}{1.12}
\setlength{\tabcolsep}{4pt}
\begin{tabularx}{\linewidth}{@{}>{\ttfamily}l>{\raggedright\arraybackslash}p{0.26\linewidth}>{\raggedright\arraybackslash}X>{\raggedright\arraybackslash}p{0.27\linewidth}@{}}
\toprule
\normalfont\textbf{Event} & \textbf{Records} & \textbf{Bytes recorded} & \textbf{Matched model step} \\
\midrule
\multicolumn{4}{@{}l}{\emph{Post-boot run events (one invocation of \texttt{libsignal-cli})}} \\[1pt]
init & Run of \texttt{init} (\texttt{process\_prekey\_bundle}) & Prekey bundle assembled from Bob's \texttt{public/} files & \texttt{aliceStart} \\
send & Run of \texttt{send} (\texttt{message\_encrypt}) & Plaintext read on \texttt{stdin} and wire message printed on \texttt{stdout} & \texttt{messageEncrypt} (or abort) \\
recv & Run of \texttt{recv} (\texttt{message\_decrypt}) & Wire message read on \texttt{stdin} and plaintext printed on \texttt{stdout} & \texttt{bobStart} or \texttt{messageDecrypt(Skipped)} \\
\addlinespace
\multicolumn{4}{@{}l}{\emph{Environment events (actions between runs)}} \\[1pt]
clear & Session-file deletion & Party whose session file is removed (enabling a new session) & No model event (updates local tracking) \\
leak & Secret compromise & Long-term/prekey secret currently on disk (incl.\ unused one-time X25519/Kyber1024 keys) or key in active session record & Matching \texttt{compromise*} or \texttt{expose*} transition \\
breakDH & Classical DH/sig break & --- & \texttt{PQXDH.breakDH} \\
breakKEM & KEM break & --- & \texttt{PQXDH.breakKEM} \\
invertDH & Honest X25519 inversion & Public key and its discrete-log secret & \texttt{PQXDH.invertDH} \\
invertKEM & Honest Kyber inversion & Public key and its secret key (any of the $2+n_A+n_B$ \texttt{keygen} Kyber keys) & \texttt{PQXDH.invertKEM} \\
\bottomrule
\end{tabularx}
\caption{\textbf{Machine-code events after \texttt{keygen} bootstrap.} Each run event also records its party, \texttt{coins} tape and exit code; a run exiting non-zero matches no state-changing model transition. The attacker observes bundles, wire messages and leaked or inverted secrets (matching network messages of the model trace), but not plaintexts or \texttt{coins}.}
\label{tab:events}
\end{table}

\subsection{Concretization}
\label{app:sym-gamma}

Following Arquint et al.~\cite[\S4.2]{arquint2023sound}, the concretization function $\gamma$ (\autoref{sec:refinement}) maps symbolic terms to concrete byte strings homomorphically: $\gamma(f(t_1,\dots,t_k))$ applies the byte operation for symbol~$f$ to $\gamma(t_1),\dots,\gamma(t_k)$. Bytes are never mapped back to terms.

Literals stand for their own bytes, \texttt{concat} appends, \texttt{trunc8} takes the first 8~bytes and wire-message constructors apply \libsignal's protobuf encoding. Cryptographic symbols are interpreted by an \emph{extern interpretation} $\mathcal{I}$ required to agree with the executable's real primitives and satisfy algebraic and length laws: X25519 commutativity (matching \texttt{dh}'s sorted arguments), canonical and non-low-order public keys, torsion-point insensitivity with zero output only on low-order points, rejection of torsion-shifted public keys by the binary's check (necessary because the MAC omits the base key), AES-CBC invertibility with no junk ciphertexts, and 32-byte lengths for X25519 and HMAC outputs. Theorem~\ref{thm:sym} proves in Lean that the executable's concrete primitives admit such an interpretation $\mathcal{I}$, ruling out vacuity.

Two remaining parameters complete $\gamma_{\mathcal{I},S,g}$. For \emph{opaque symbols}---SPQR operations, XEdDSA signatures, Kyber1024 public keys and decapsulation of non-honest ciphertexts---fixed deterministic byte functions $S = \mathsf{realOpaqueSem}(\mathcal{I})$ evaluate the executable's real primitives with no injectivity assumed. A per-trace \emph{ghost} $g$ assigns concrete bytes to each fresh symbolic value (matching the slices of \texttt{keygen} and run \texttt{coins} tapes or sent plaintexts) and to each wire message's \texttt{addresses} field, which the symbolic model does not represent. Only $g$ depends on the execution trace.

\subsection{Trace Explanations}
\label{app:sym-explain}

Each model transition emits at most one visible symbolic event aligned with Supplementary Table~\ref{tab:events}: encryption corresponds to a \texttt{send} event with fresh plaintext and coin terms producing a wire-message term, a compromise corresponds to a \texttt{leak}, and a rejected run leaves model state unchanged. A reachable model trace $\mathit{ms}$ \emph{matches} a machine-code trace $\tau$ if their events correspond one to one in order, every byte field of $\tau$ equals $\gamma_{\mathcal{I},S,g}$ applied to the matching symbolic terms under \libsignal's encodings, and \texttt{keygen}'s \texttt{public/*} outputs agree with $(\mathcal{I}, S)$.

A model trace \emph{explains} $\tau$ if it is reachable, matches $\tau$, and agrees with the execution on unlogged internal details omitted from $\tau$, namely how stored session files overwrite prior state between runs and how incoming messages are decoded and routed internally. Pinning explanations to these details stops a model trace from reusing overwritten session records or inventing unexecuted handshakes, and rules out degenerate prefix explanations in the collision clause below.

\subsection{Byte-Collision and Kyber-Correctness Clauses}
\label{app:sym-collision}

Because real bytes are finite (and \libsignal truncates MAC tags to 8~bytes), strict trace inclusion fails whenever an attacker guesses a MAC tag or produces equal bytes from two distinct symbolic terms. Our refinement theorem therefore proves trace inclusion \emph{up to collisions}: every machine-code trace either has an explanation or has an explained prefix $\tau_1$ followed by a run $e$ excused by $\mathrm{Collision}_{\mathcal{I},S}(\tau_1, e)$.

The collision predicate excuses a run only when no explanation can proceed without one of three events:
\begin{enumerate}[leftmargin=1.6em]
  \item Two distinct symbolic terms evaluate to identical bytes under $\gamma$, with at least one term headed by a symbol assumed injective (a fresh value, \texttt{dhPk}, \texttt{dh}, \texttt{kdfExtract}, \texttt{symEnc}, \texttt{trunc8} or Kyber encapsulation; opaque symbols are never assumed injective), or a ratchet-key byte reselection collision occurs.
  \item A received message's 8-byte MAC equals one computed from an unknown ratchet seed (a guessed MAC) or from a different seed.
  \item Decapsulation under one of Bob's $1 + n_B$ \texttt{keygen}-generated Kyber1024 secret keys disagrees with honest encapsulation on a received ciphertext. Because both \texttt{keygen} and Kyber1024 run verified machine code without hooks, this case occurs only on an actual Kyber1024 decryption failure (negligible probability, heuristically $\le 2^{-174}$). Kyber's implicit rejection of malformed ciphertexts is modeled symbolically by a secret-keyed rejection symbol and is explained rather than excused.
\end{enumerate}

Three safeguards keep the collision clause from masking bugs: $S = \mathsf{realOpaqueSem}(\mathcal{I})$ is fixed before the trace and opaque symbols are never injective, so $S$ cannot be tuned to manufacture collisions; a received message counts as a collision only if it collides under \emph{every} non-colliding explanation of the prefix; and a received message never counts as a collision if any attacker-known term explains it without colliding, so messages forged after a key leak or break must be explained rather than excused. Bounding collision probability belongs to the computational framework (\autoref{app:comp}).

\subsection{The Ten Formal Security Queries}
\label{app:sym-sec}

Theorem~\ref{thm:sym} proves the conjunction $Q(\mathit{ms}, K)$ of ten formal security statements (called \emph{queries} in ProVerif and DyLean) reproducing the two Triple Ratchet queries of Cheval, Jacomme and Richards~\cite{cheval2026doubleratchet} and the eight PQXDH queries of Bhargavan et al.~\cite{bhargavan2024pqxdh} on the composed model (Supplementary Table~\ref{tab:queries}). For example, the HNDL secrecy row reads: if Alice or Bob finishes a handshake at step~$i$ ($\mathsf{Done}^i$) and neither classical Diffie--Hellman was broken by step~$i$ ($\lnot\mathsf{DH}^{\le i}$) nor the KEM or any handshake key was ever compromised ($\lnot\mathsf{KEM}$, $\lnot\mathsf{IK}_A$, $\lnot\mathsf{IK}_B$, $\lnot\mathsf{SPK}$, $\lnot\mathsf{PQ}$), then even if Diffie--Hellman is broken \emph{after} step~$i$, every handshake output key $k \in \mathit{keys}$ remains unknown to the attacker ($\lnot K(k)$) unless $k$ itself was leaked from session state ($\mathsf{Exp}(k)$).

\paragraph{Notation for Supplementary Table~\ref{tab:queries}.}
\begin{itemize}[leftmargin=1.6em]
  \item \emph{Handshake parameters:} initiator $a$ (Alice), responder $b$ (Bob), keys $\mathit{ikA}, \mathit{ikB}, \mathit{spk}, \mathit{pqpk}, \mathit{opk}$ (with $\mathit{opk}=\bot$ when omitted), handshake output block $\mathit{keys}=\{\mathit{rk},\mathit{ck},\mathit{pqr}\}$, and trace index $i$ of $\mathsf{AliceDone}^i$ or $\mathsf{BobDone}^i$ ($\mathsf{Done}^i$ denotes either).
  \item \emph{Compromise and break events:} $\mathsf{IK}_A$, $\mathsf{IK}_B$, $\mathsf{SPK}$, $\mathsf{PQ}$ and $\mathsf{OPK}$ denote compromise events (\texttt{Compromised*}) for the session's identity keys and prekeys; $\mathsf{DH}$ and $\mathsf{KEM}$ denote \texttt{BrokenDH} and \texttt{BrokenKEM}. An unannotated event $E$ means $E$ occurred anywhere on $\mathit{ms}$; $E^{<i}$ and $E^{\le i}$ restrict $E$ to indices before or at/before~$i$. We abbreviate $\mathsf{Auth}_i := \mathsf{IK}_A^{<i} \lor \mathsf{SPK}^{<i} \lor \mathsf{DH}^{<i}$.
  \item \emph{Agreement and session exposure:} $\mathsf{Agree}_i$ holds if some $\mathsf{AliceDone}^j$ by $a$ (with any peer) occurred at $j < i$ with the same $\mathit{pqpk}$ and with $\mathit{spk}$ and $\mathit{opk}$ equal up to X25519 re-encoding ($\cong$). $\mathsf{Exp}(k)$ holds if handshake output key $k\in\mathit{keys}$ was exposed from a session initialized with $\mathit{keys}$.
  \item \emph{Ratchet derivation and compromised keys:} $m$ is a used message seed with SPQR salt $s$; $K(t)$ denotes attacker knowledge of term~$t$; $\mathit{ck} \leadsto m$ and $\mathit{rk} \leadsto \mathit{ck}$ denote symmetric-chain and root-ratchet derivation; and $\mathit{rk} \preceq \mathit{rk}'$ means $\mathit{rk}'$ descends from $\mathit{rk}$. $C(x)$ holds if $x$ was exposed, or $x$ is an initial handshake $\mathit{rk}$ or $\mathit{ck}$ whose every deriving handshake is excused by initiator or responder secrecy, or $x$ is an honest DH ratchet secret and $\mathsf{DH}$ occurred.
\end{itemize}

\begin{table}[tbp]
\centering\footnotesize
\renewcommand{\arraystretch}{1.18}
\newcommand{\ev}[1]{\mathsf{#1}}
\newcommand{\PQK}{(\ev{PQ}\lor\ev{KEM})}
\newcommand{\AuthC}{\ev{Auth}_i}
\begin{tabularx}{\linewidth}{@{}>{\raggedright\arraybackslash}p{0.16\linewidth}>{\raggedright\arraybackslash}p{0.36\linewidth}>{\raggedright\arraybackslash}X@{}}
\toprule
\textbf{Query} & \textbf{Condition (\emph{If})} & \textbf{Guarantee / excuse (\emph{then})} \\
\midrule
Forward secrecy
  & $m$ used, $K(m)\lor K(\mathit{cipherKey}(s,m))$
  & $C(m)\ \lor\ \exists\mathit{ck}{\leadsto}m.\ C(\mathit{ck})\ \lor\ \exists\mathit{rk}{\leadsto}\mathit{ck}{\leadsto}m.\ C(\mathit{rk})$ \\
Post-compromise security
  & $m$ used, $K(m)\lor K(\mathit{cipherKey}(s,m))$; $x,y$ honest DH ratchet secrets, $(\mathit{rk}_h,\mathit{ck}_h)=\mathit{createChain}(\mathit{rk}_p,\mathit{dhPk}(y),x)$, $\mathit{ck}_h{\leadsto}m$ or $\exists\mathit{ck}.\,\mathit{rk}_h{\leadsto}\mathit{ck}{\leadsto}m$
  & $C(m)\ \lor\ \exists\mathit{ck}{\leadsto}m.\ C(\mathit{ck})\ \lor\ \exists\mathit{rk}\succeq\mathit{rk}_h.\ (\mathit{rk}{\leadsto}\mathit{ck}{\leadsto}m\land C(\mathit{rk}))\ \lor\ \bigl((\exists\mathit{rk}\preceq\mathit{rk}_p.\ C(\mathit{rk}))\land(C(x)\lor C(y))\bigr)$ \\
Initiator secrecy
  & $\ev{AliceDone}^{\,i}$, $k\in\mathit{keys}$, $K(k)$
  & $\ev{IK}_B^{<i}\lor(\ev{IK}_B\land\ev{SPK}\land\PQK)\lor\ev{DH}^{<i}\lor(\ev{DH}\land\PQK)\lor\ev{Exp}(k)$ \\
Responder secrecy
  & $\ev{BobDone}^{\,i}$, $k\in\mathit{keys}$, $K(k)$
  & $\AuthC\lor\bigl(\ev{IK}_B\land\ev{SPK}\land(\mathit{opk}{=}\bot\lor\ev{OPK}^{<i})\land\PQK\bigr)\lor(\ev{DH}\land\PQK)\lor\ev{Exp}(k)$ \\
Authentication
  & $\ev{BobDone}^{\,i}$
  & $\ev{Agree}_i\lor\AuthC$ \\
Peer authentication
  & $\ev{BobDone}^{\,i}$, $\lnot\AuthC$
  & $\ev{Agree}_i$ \\
KCI resistance
  & $\ev{BobDone}^{\,i}$, $\lnot\AuthC$, $\ev{IK}_B$
  & $\ev{Agree}_i$ \\
Handshake forward secrecy
  & $\ev{Done}^{\,i}$, $\lnot\ev{IK}_A^{\le i}$, $\lnot\ev{IK}_B^{\le i}$, $\lnot\ev{SPK}$, $\lnot\ev{PQ}$, $\lnot\ev{DH}$, $\lnot\ev{KEM}$
  & $\forall k\in\mathit{keys}.\ \ev{Exp}(k)\lor\lnot K(k)$ \\
HNDL secrecy
  & $\ev{Done}^{\,i}$, $\lnot\ev{DH}^{\le i}$, $\lnot\ev{KEM}$, $\lnot\ev{IK}_A$, $\lnot\ev{IK}_B$, $\lnot\ev{SPK}$, $\lnot\ev{PQ}$
  & $\forall k\in\mathit{keys}.\ \ev{Exp}(k)\lor\lnot K(k)$ \\
Session independence
  & $\ev{Done}^{\,i}$, $\lnot\ev{IK}_A$, $\lnot\ev{IK}_B$, $\lnot\ev{DH}$, $\lnot\ev{KEM}$; any compromised prekey of $b$ is not $\mathit{spk}$, $\mathit{pqpk}$ or $\cong\mathit{opk}$
  & $\forall k\in\mathit{keys}.\ \ev{Exp}(k)\lor\lnot K(k)$ \\
\bottomrule
\end{tabularx}
\caption{\textbf{The ten security queries of $Q(\mathit{ms}, K)$.} All symbols are defined in \autoref{app:sym-sec}. Each row states that for every session or message seed satisfying the condition, at least one disjunct of the guarantee/excuse holds. Consistent with Cheval et al.~\cite{cheval2026doubleratchet}, \texttt{ExposedSpqr} appears in no excuse.}
\label{tab:queries}
\end{table}

\subsection{Scope of the Executable Symbolic Theorem}
\label{app:sym-scope}

While the DyLean model allows unbounded parties and sessions, Theorem~\ref{thm:sym} covers a two-party CLI scenario bootstrapped from empty directories via \texttt{keygen}. Alice and Bob are distinct honest parties with canonical Signal account UUIDs and arbitrary device IDs in $1\text{--}127$, pinning each other's public identity key out of band after \texttt{keygen}. Each party generates 1 signed prekey, 1 last-resort Kyber1024 prekey (\texttt{id = 1}), $n$ one-time X25519 prekeys (\texttt{1..$n$}) and $n$ one-time Kyber1024 prekeys (\texttt{2..$n+1$}), with $0 \le n_A, n_B \le 100$. Only Alice calls \texttt{init} (when she has no active session) using a bundle copied verbatim from Bob's \texttt{public/} directory---selecting Bob's last-resort Kyber prekey or any one-time Kyber prekey, and optionally any one-time X25519 prekey---and only Bob receives prekey messages. Received SPQR header fields come from earlier honest sends.

Leaks reveal long-term and prekey secrets currently on disk (unused one-time X25519 and Kyber1024 prekeys become un-leakable once deleted by \libsignal) and keys inside a party's active session record. Inputs are below $2^{32}$~bytes (prekey inner message below $2^{32}-2048$), files below $2^{31}$~bytes, total sends below $2^{32}-1$, and \texttt{coins} tapes have exact lengths $452+352n$ (\texttt{keygen}), 192 (\texttt{init}), 64 (\texttt{send}) and 32 (\texttt{recv}) bytes. Coin freshness requires pairwise distinct clamped 32-byte X25519 keys (across \texttt{keygen}, exit-0 \texttt{init}/\texttt{recv} and Kyber encapsulation entropy) and pairwise distinct 64-byte \texttt{keygen} XEdDSA nonces and Kyber1024 seeds. After Bob accepts a prekey message that does not match his existing session, he makes no further call until the environment clears his session file. A \texttt{SIGABRT} ends the trace, and termination holds everywhere outside non-terminating \texttt{SampleNTT} seeds. Within this scenario, the attacker schedules every run, controls the network, may clear session files between runs, and may leak secrets and trigger DH or KEM breaks and inversions.

\subsection{Refinement Preservation}
\label{app:sym-pres}

Refinement preservation is proved once, generically over the run relation: the ten DyLean model theorems together with trace refinement up to collisions imply Theorem~\ref{thm:sym}. Machine code enters only through refinement, so recompiling \texttt{libsignal-cli} requires re-proving binary refinement without re-proving any symbolic security query.

The proof has two parts. First, every model trace $\mathit{ms}$ explaining a machine-code trace $\tau$ is reachable in the composed DyLean model, so all ten model theorems apply to $\mathit{ms}$. Second, every term derivable by the machine-code attacker under an explanation---seeded by setup public values, observed bundles, wire messages and leaked or inverted secrets---is contained in the model attacker's knowledge on $\mathit{ms}$. Each \texttt{leak} or \texttt{invert} matches a revealing model transition, and model invariants confirm that values resent by \libsignal (such as Alice's ephemeral key and Kyber ciphertext across repeated prekey messages, and Bob's one-time prekey) were already sent earlier on the model trace.

All ten queries transfer because of their logical polarity: each either omits attacker knowledge altogether (authentication, peer authentication, KCI resistance) or uses knowledge only as a hypothesis (``if the attacker knows $k$, then a trace-event excuse holds''), while every excuse inspects only logged trace events. Knowing less can never break such a query. When a trace reaches a collision at run~$e$ after prefix $\tau_1$, the same argument establishes all ten security queries on every explanation of $\tau_1$, so a collision voids guarantees only from the colliding run onward.

\end{document}